\documentclass[runningheads]{llncs}
\usepackage[a4paper,left=3cm,right=3cm]{geometry}
\usepackage[T1]{fontenc}
\DeclareUnicodeCharacter{2006}{ }
\usepackage{graphicx}
\usepackage{amsfonts}
\usepackage{amsmath}
\usepackage{algorithm}
\usepackage{algpseudocode}
\usepackage{censor,caption}
\usepackage{multirow}
\usepackage{graphicx,verbatim}
\usepackage{color}
\usepackage{booktabs}
\usepackage{array}
\usepackage{longtable}
\usepackage{tabularx}
\usepackage{threeparttable}
\usepackage{caption}
\usepackage{xurl}
\usepackage{amssymb}
\usepackage{xcolor}
\usepackage[colorlinks=true,linkcolor=blue,citecolor=blue,urlcolor=blue]{hyperref}
\ExplSyntaxOn
\cs_new_protected:Npn \tandem_doi:n #1
  {
    \regex_match:nnTF { \A https?:// } {#1}
      { \exp_args:Nx \href {\tl_to_str:n {#1}} {\nolinkurl{#1}} }
      { \exp_args:Nx \href {\tl_to_str:n {https://doi.org/#1}} {\nolinkurl{https://doi.org/#1}} }
  }
\AtBeginDocument{\cs_set_eq:NN \doi \tandem_doi:n}
\ExplSyntaxOff
\begin{document}
\title{AI readers of medical images share more misses with each other than with human readers}

\author{
Soroosh Tayebi Arasteh\inst{1,2}$^{\ast}$ \and
Sven Nebelung\inst{1,2} \and
Daniel Truhn\inst{1,2}
}
\institute{
Lab for AI in Medicine, RWTH Aachen University, Aachen, Germany \and
Department of Diagnostic and Interventional Radiology, University Hospital RWTH Aachen, Aachen, Germany
}

\maketitle
{\footnotesize
\noindent$^{\ast}$Correspondence to:
Soroosh Tayebi Arasteh (\email{soroosh.arasteh@rwth-aachen.de})
}

\begin{abstract}
Two clinicians can independently interpret the same medical image to reduce the risk of missing an abnormality. Screening trials now test artificial intelligence (AI) as one reader. Replacing both clinicians requires knowing whether two AI systems miss the same abnormalities. However, to our knowledge, no medical imaging study has compared shared misses between AI pairs and human--AI pairs. In this study, we used more than 280{,}000 images from 8 modalities and 34 datasets. We compared 45 AI readers with the existing expert annotations of 7 of these datasets, in chest radiography, head computed tomography, and prostate pathology. We measured shared misses and the proportion of a reader's misses detected by its partner. At matched false positive rates, radiologist-level AI readers caught nearly as many of an annotator's misses as another annotator (median difference at least $-0.046$ in every dataset). After an AI reader, however, an annotator caught more misses than another AI reader from a different developer or model family in 6 of the 7 datasets (significantly in 3). Two AI readers from different developers or model families shared more misses beyond chance than an AI reader and an annotator in all 7 datasets (significantly in 6). Among 79 controlled chest radiograph models, pairs trained on images from one source shared more misses beyond chance. So one AI system could replace a human reader more readily than a second AI system could replace the other. Researchers could use shared misses to select complementary human and AI readers for clinical evaluation.
\end{abstract}

\section*{Introduction}

European guidelines recommend that two radiologists interpret each screening mammogram~\cite{Perry2008European}. This practice, called double reading, detects more cancers than single reading~\cite{Taylor2008Computer}. Screening programs now test artificial intelligence (AI) systems as readers. In a randomized trial in Sweden and a prospective study in Germany, AI-supported screening of mammograms detected more cancers than standard double reading without AI~\cite{Gommers2026MASAI,Eisemann2025PRAIM}. In a prospective Swedish study, one radiologist with an AI system was non-inferior to two radiologists~\cite{Dembrower2023ScreenTrustCAD}. Retrospective studies in the United Kingdom found that an AI system as the second reader was non-inferior to a second radiologist~\cite{McKinney2020International,Warren2026Arbitration}.

Replacing both human readers with AI requires knowing how often two AI systems miss the same abnormalities. The more of the same positive cases the two systems miss, the less the second system adds to detection. Many decision makers rely on the same algorithm or on models that share components such as training data, a practice called algorithmic monoculture~\cite{Kleinberg2021Monoculture,Bommasani2022Picking}. Models trained on the same data make errors for the same individuals more often than models trained on different data~\cite{Bommasani2022Picking}. Deployed commercial systems make errors for the same users more often than expected from their error rates~\cite{Toups2023Ecosystem}. Two convolutional networks make incorrect predictions on the same images more consistently than a network and a human do~\cite{Geirhos2020Beyond}. In image classification, the confidence scores of a human and a network were less correlated than those of two humans or of two networks~\cite{Steyvers2022Bayesian}. In text-based clinical vignettes, physicians and large language models made different errors~\cite{Zoller2025HumanAI}. So combinations of physicians and models diagnosed more accurately than physicians or models alone. The errors of large language models are correlated across developers~\cite{Kim2025Correlated,farajiamiri2026retrieval} and become more similar as their accuracy increases~\cite{Goel2025Great}. In medical imaging, several widely used chest radiograph models share training data such as MIMIC-CXR~\cite{Johnson2019MIMICCXR,Cohen2022TorchXRayVision,Tiu2022CheXzero,PerezGarcia2025RadDino}.

Studies in mammography screening have compared several algorithms on the same examinations~\cite{Salim2020External,Schaffter2020Evaluation,Martiniussen2025Performance}. They have also combined an algorithm with radiologists~\cite{Salim2020External,Schaffter2020Evaluation} or counted the interval cancers identified by either or both of two algorithms~\cite{Martiniussen2025Performance}. The authors of a recent chest radiograph dataset compared how often radiologists and AI systems disagree~\cite{Sharma2026CheXthought}. However, to our knowledge, no study in medical imaging has measured whether two AI readers miss more of the same positive cases than an AI reader and a radiologist or two radiologists reading the same cases.

\begin{figure*}[!tbp]
\centering
\includegraphics[width=\textwidth]{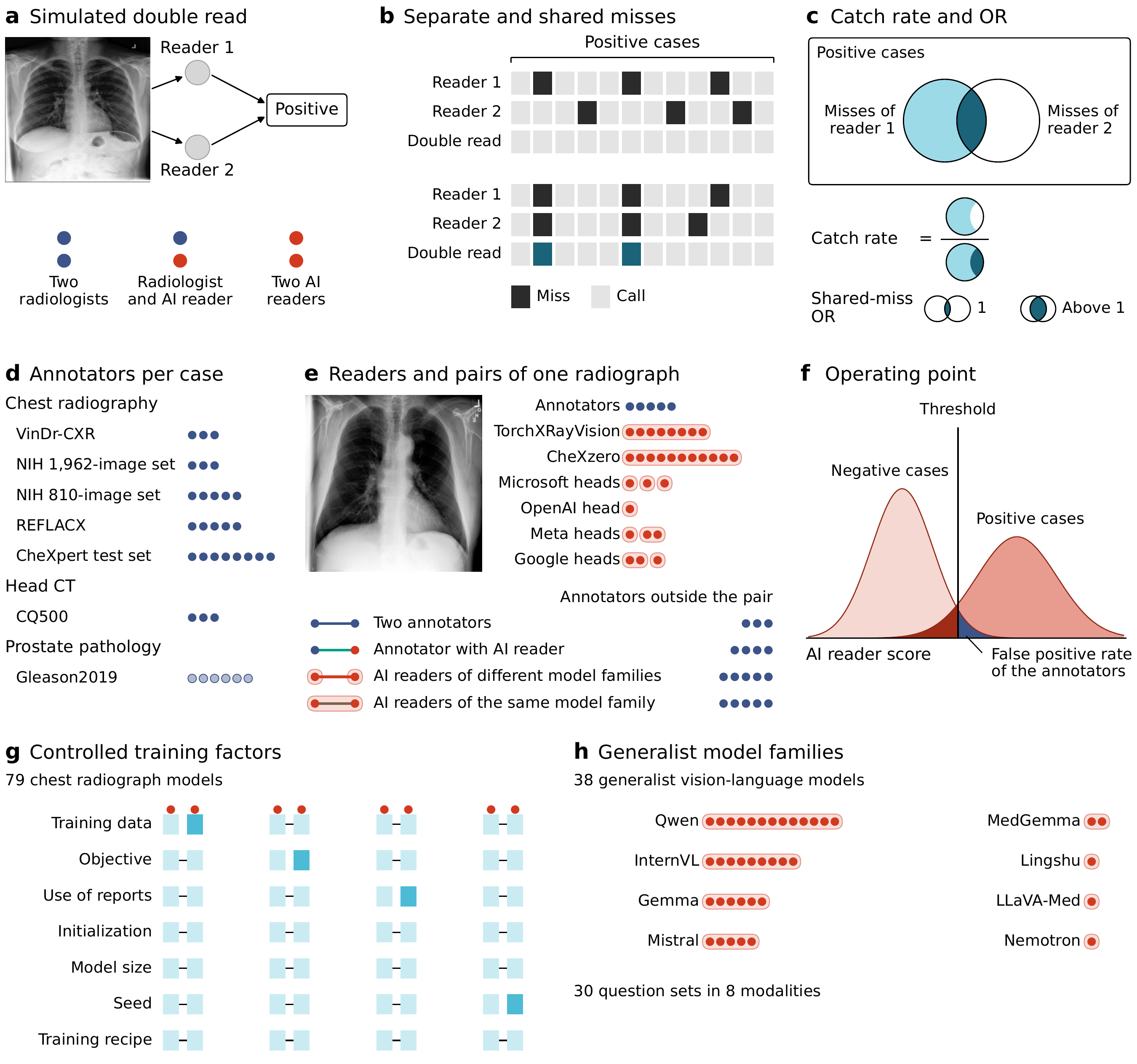}
\caption{Double reading and the study design. (\textbf{a}) The simulated double read is positive when either reader calls the case positive. Each reader can be human or artificial intelligence (AI). (\textbf{b}) So the double read misses only the positive cases missed by both readers (teal). (\textbf{c}) The catch rate is the share of the first reader's misses called by the second reader (cyan). A pair's shared-miss odds ratio (OR) is 1 when its readers miss independently. (\textbf{d}) The human readers were the annotators of 7 public datasets from Vietnam, the United States, India, and Canada~\cite{Nguyen2022VinDrCXR,majkowska2020chest,Nabulsi2021Normal,lanfredi2022reflacx,Irvin2019Chexpert,chilamkurthy2018cq500,nir2018automatic}. A light dot marks a pathologist who did not annotate every core. (\textbf{e}) Every radiograph of the NIH 810-image set was read by 5 annotators and 29 of the 45 AI readers. Each pair was evaluated on the majority of three annotators outside it. (\textbf{f}) AI readers were thresholded at the annotators' false positive rate (navy) on cases outside the evaluation fold. Dark red marks their misses. (\textbf{g}) The 79 chest radiograph models include pairs that differ in one training factor (darker squares). (\textbf{h}) Among 38 generalist vision-language models from 8 families, pairs were compared within and across families. Navy marks annotators, red marks AI readers, and a hull marks a model family. The radiographs (\textbf{a} and \textbf{e}) are from NIH ChestX-ray14~\cite{Wang2017ChestXray8}. CT, computed tomography.}
\label{fig:overview}
\end{figure*}

In this study, we compared human and AI second readers on the same cases, after a human first reader and after an AI first reader (Fig.~\ref{fig:overview}). We measured the catch rate, i.e., the share of the first reader's misses detected by the second reader. We also measured the shared-miss odds ratio (OR), which is 1 when two readers miss independently and increases as their misses coincide more often. We compared 45 AI readers with the expert annotators of 7 public datasets in chest radiography, head computed tomography (CT), and prostate pathology, using their existing annotations. Each pair was evaluated on the annotations of experts outside the pair. Two AI readers are of the same model family when one developer built them from one model series. Table~\ref{tab:glossary} defines the terms of the study. To examine how training factors relate to shared misses, we trained 79 chest radiograph models, including pairs of models that differ in one training factor. We also analyzed 38 generalist vision-language models in 8 imaging modalities. Across all analyses, we used 280{,}101 images from 34 public datasets. The images of the datasets that release patient identifiers came from 78{,}363 patients.

\begin{table}[!tbp]
\centering
\caption{Glossary of the terms of the paper. AI, artificial intelligence; AUROC, area under the receiver operating characteristic curve; CI, confidence interval; FDR, false discovery rate.}
\label{tab:glossary}
\footnotesize
\setlength{\tabcolsep}{4pt}
\begin{tabularx}{\textwidth}{@{}>{\raggedright\arraybackslash}p{0.235\textwidth}>{\raggedright\arraybackslash}X@{}}
\toprule
\textbf{Term} & \textbf{Definition} \\
\midrule
\multicolumn{2}{@{}l}{\textbf{Readers, pairs, and references}} \\
Annotator & A radiologist or pathologist who labeled the cases of a public dataset, i.e., a human reader of this study \\
AI reader & A model with a score per case and finding, called positive above its threshold \\
Model family & The AI readers built by one developer from one model series, such as the 10 CheXzero checkpoints or DINOv3 ViT-B and ViT-L \\
Pair types & Two annotators, an annotator with an AI reader, two AI readers of different model families, and two AI readers of the same model family \\
Reference & The annotators held out of a pair or a group, whose call or majority decides whether a case is positive \\
Miss & A negative call on a case that is positive by the reference, i.e., a false negative \\
\midrule
\multicolumn{2}{@{}l}{\textbf{Measures}} \\
Shared-miss odds ratio (OR) & The OR of the misses of two readers over the reference-positive cases, which is 1 when they miss independently \\
OR of shared false positives & The OR of the false positives of two readers on the reference-negative cases. It is 1 when their false positives occur independently \\
Catch rate & The share of the first reader's misses called by the second reader \\
Pair sensitivity & The share of positive cases called by at least one reader of a pair \\
Pair false positive rate (FPR) & The share of negative cases called by at least one reader of a pair \\
\midrule
\multicolumn{2}{@{}l}{\textbf{Operating points and reader levels}} \\
Specificity-matched point & The lowest candidate threshold whose weighted calibration FPR is at most the pooled annotator FPR \\
Sensitivity-matched point & The largest finite score of a reference-positive case, or $-\infty$, attaining at least the pooled annotator calibration sensitivity \\
Radiologist-level reader & An AI reader with a mean AUROC of at least 0.750 on its calibration folds in a finding, whose FPR at the annotators' sensitivity is at most twice their FPR \\
\midrule
\multicolumn{2}{@{}l}{\textbf{Comparisons}} \\
Catch-rate difference after an AI first reader & The difference in catch rate between an annotator and an AI reader of another model family as second readers \\
Catch-rate difference after a human first reader & The difference in catch rate between an AI reader and a second annotator as second readers. Non-inferiority requires a lower confidence bound above $-0.050$ \\
\midrule
\multicolumn{2}{@{}l}{\textbf{Reporting conventions}} \\
Metrics & Mean $\pm$ standard deviation [95\% CI] over 1{,}000 bootstrap resamples \\
Statistical measures & Single values with $p$ values, corrected with the FDR within each family of tests \\
\bottomrule
\end{tabularx}
\end{table}

As second readers after an annotator, radiologist-level AI readers caught nearly as many misses as a second annotator and significantly fewer only on VinDr-CXR. As the second reader after an AI reader, an annotator caught more of the misses than an AI reader of another model family in most sets. In every set, two AI readers of different model families had a higher shared-miss OR than an AI reader paired with an annotator. In double reading, two AI readers also detected fewer positive cases than two annotators in most sets. In the controlled models, pairs trained on images from the same source had a higher shared-miss OR. Supplementary Table~\ref{stab:summary} summarizes the findings. Measuring the shared misses of readers on public datasets with the individual reads of several annotators could help to choose which readers to combine before double reading with two AI systems is tested in screening.

\section*{Results}

We briefly define our metrics. In clinical terms, a ``miss'' is a negative call on a case that is positive by the reference, i.e., a false negative in statistical terms. A second reader ``catches'' a miss of the first reader when it calls the missed case positive. Catch rates, other proportions, and their differences are reported as mean $\pm$ standard deviation [95\% confidence interval (CI)] from the bootstrap. ORs, other statistical measures, and medians of shares over findings are reported as single values. The tests of shared misses beyond independence are one-sided, and all other $p$ values are two-sided. They are corrected with the Benjamini-Hochberg false discovery rate (FDR) within each family of tests and written $p_{\mathrm{FDR}}$. A result with $p_{\mathrm{FDR}} < 0.05$ is called significant.

\subsection*{Human and AI readers of seven public datasets}

We measured how often two readers miss the same case on 7 public datasets with individual annotations from several readers (Supplementary Table~\ref{stab:sets}). In chest radiography, the sets are VinDr-CXR~\cite{Nguyen2022VinDrCXR}, two sets of NIH ChestX-ray14~\cite{Wang2017ChestXray8} with expert labels, of 1{,}962 images~\cite{majkowska2020chest} and of 810 images~\cite{Nabulsi2021Normal}, REFLACX~\cite{lanfredi2022reflacx} with images of MIMIC-CXR~\cite{Johnson2019MIMICCXR}, and the CheXpert test set~\cite{Irvin2019Chexpert}. In head CT, the set is CQ500~\cite{chilamkurthy2018cq500}, and in prostate pathology, it is Gleason2019~\cite{nir2018automatic}. The 45 AI readers are public chest radiograph models, heads on frozen image encoders, models of the CheXpert leaderboard, head CT readers trained for this study, and heads on pathology foundation models (Table~\ref{tab:panel}). On the available cases of each finding, we compared four types of pairs: (i) two annotators, (ii) an annotator with an AI reader, (iii) two AI readers of different model families, and (iv) two AI readers of the same model family.

\begin{table}[!tbp]
\centering
\caption{The AI readers of the seven sets with human pairs. The Trained on column lists the training data of the reader or of its classifier. Two AI readers are of the same model family when one developer built them from one model series. A head is a logistic regression on the frozen features of one image encoder. The developer of a chest radiography or pathology head is the developer of its encoder. The chest radiography heads were fitted on the 15{,}000 VinDr-CXR images in image folds. Each VinDr-CXR image was read by heads fitted without its fold. The other chest sets are external sets for these heads. CheXzero is used zero-shot. Its ensemble over 10 checkpoints is one of its 11 readers. VinDr-CXR is among the training data of the TorchXRayVision model at $512 \times 512$ pixels. The leaderboard models read the CheXpert test set only. RSNA 2019, the brain computed tomography (CT) hemorrhage challenge dataset of the Radiological Society of North America.}
\label{tab:panel}
\footnotesize
\setlength{\tabcolsep}{3pt}
\begin{tabularx}{\textwidth}{@{}>{\raggedright\arraybackslash}Xrrll@{}}
\toprule
\textbf{Readers} & \textbf{Number} & \textbf{Families} & \textbf{Developer} & \textbf{Trained on} \\
\midrule
\multicolumn{5}{@{}l}{\textbf{Chest radiography}} \\
TorchXRayVision models~\cite{Cohen2022TorchXRayVision} & 8 & 1 & TorchXRayVision & Public chest datasets \\
CheXzero checkpoints and their ensemble~\cite{Tiu2022CheXzero} & 11 & 1 & Rajpurkar Lab & MIMIC-CXR \\
Heads on BiomedCLIP~\cite{zhang2025biomedclip}, BioViL-T~\cite{Bannur2023BiovilT}, and RAD-DINO~\cite{PerezGarcia2025RadDino} & 3 & 3 & Microsoft & VinDr-CXR \\
Head on CLIP ViT-L~\cite{Radford2021CLIP} & 1 & 1 & OpenAI & VinDr-CXR \\
Heads on DINOv2 ViT-L~\cite{Oquab2024DINOv2} and on DINOv3 ViT-B and ViT-L~\cite{Simeoni2025DINOv3} & 3 & 2 & Meta & VinDr-CXR \\
Heads on MedSigLIP, the MedGemma vision encoder~\cite{Sellergren2025MedGemma}, and SigLIP 2 ViT-L~\cite{Tschannen2025SigLIP2} & 3 & 2 & Google & VinDr-CXR \\
CheXpert leaderboard models~\cite{Irvin2019Chexpert} & 7 & 4 & Leaderboard teams & CheXpert \\
\midrule
\multicolumn{5}{@{}l}{\textbf{Head CT}} \\
CT-A, DenseNet-121~\cite{Huang2017DenseNet} with two seeds & 2 & 1 & This study & RSNA 2019~\cite{flanders2020rsna} \\
CT-B, head on DINOv3 ViT-B & 1 & 1 & This study & RSNA 2019 \\
CT-C, head on CT-FM~\cite{Pai2025CTFM} & 1 & 1 & This study & RSNA 2019 \\
CT-D, ConvNeXt-Tiny~\cite{Liu2022ConvNeXt} & 1 & 1 & This study & RSNA 2019 \\
\midrule
\multicolumn{5}{@{}l}{\textbf{Prostate pathology}} \\
Heads on UNI2-h~\cite{Chen2024Uni} and CONCH~\cite{Lu2024Conch} & 2 & 2 & Mahmood Lab & SICAPv2~\cite{SilvaRodriguez2020SICAPv2} \\
Head on Virchow2~\cite{Zimmermann2024Virchow2} & 1 & 1 & Paige & SICAPv2 \\
Head on Phikon-v2~\cite{Filiot2024PhikonV2} & 1 & 1 & Owkin & SICAPv2 \\
\bottomrule
\end{tabularx}
\end{table}

Pairs of annotators missed the same cases more often than expected under independence. The shared-miss OR of the annotator pairs was above 1 in 47 of the 49 findings analyzed ($p_{\mathrm{FDR}} < 0.05$ in 45 of the 49, Supplementary Fig.~\ref{sfig:operating}a and Supplementary Table~\ref{stab:findings}). After the cases were stratified by the number of other annotators who called them positive, the OR was lower in all 17 findings of the NIH 810-image set, REFLACX, and the CheXpert test set and still above 1 in every finding ($p_{\mathrm{FDR}} < 0.05$ in 16 of the 17, Supplementary Fig.~\ref{sfig:operating}b).

For each finding, every AI reader was thresholded at the pooled false positive rate (FPR) of the dataset's annotators, i.e., the specificity-matched operating point. The median FPR of the annotators over findings was 0.013 on VinDr-CXR and at least 0.052 on every other set (Supplementary Fig.~\ref{sfig:operating}c). At this FPR, the median sensitivity on VinDr-CXR was 0.234 for the AI readers and 0.510 for the annotators (Supplementary Fig.~\ref{sfig:operating}d). An AI reader was included in the comparisons of a finding only when its area under the receiver operating characteristic curve (AUROC) on the calibration cases, averaged over the five folds, was at least 0.750 (Supplementary Fig.~\ref{sfig:operating}e). An AI reader was radiologist-level in a finding when its FPR at the annotators' sensitivity was at most twice the annotators' FPR (Supplementary Fig.~\ref{sfig:operating}f and Supplementary Table~\ref{stab:levels}). The radiologist-level readers form the primary subset of every comparison of pair types.

\subsection*{The second reader after an annotator}

\begin{figure*}[!tbp]
\centering
\includegraphics[width=\textwidth]{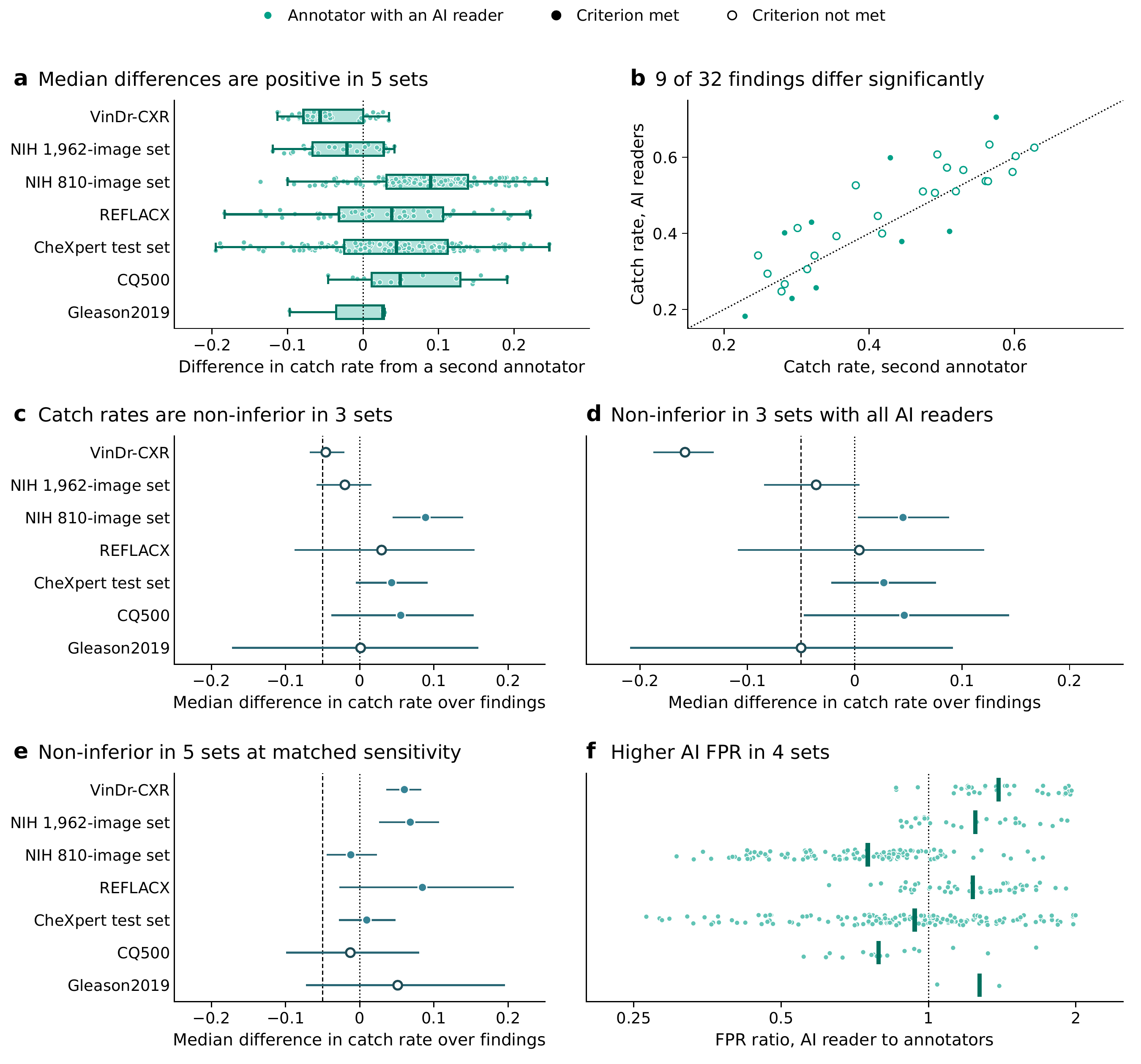}
\caption{Second readers after an annotator on 7 sets with human pairs. Panels \textbf{a}--\textbf{d} use the specificity-matched point. Two-sided bootstrap tests (\textbf{b}) use false discovery rate (FDR) correction within set and comparison. Filled markers indicate $p_{\mathrm{FDR}}<0.05$ (\textbf{b}) or a lower 95\% confidence interval (CI) bound above the non-inferiority margin of $-0.050$ (\textbf{c}--\textbf{e}). Points (\textbf{c}--\textbf{e}) are bootstrap means. Their error bars span the 2.5th to the 97.5th percentile of 1{,}000 case or patient resamples. Boxes (\textbf{a}) span the 25th to 75th percentile, with median lines and whiskers to the most extreme value within 1.5 interquartile ranges. Heavy bars mark medians (\textbf{f}). Dotted lines mark no difference, and dashed lines mark the margin. Counts: 398 radiologist-level combinations of AI reader and finding, 3 to 143 per set (\textbf{a}, \textbf{f}); 32 findings (\textbf{b}); and one summary per set over 1 to 9 findings (\textbf{c}, \textbf{e}) or 1 to 16 (\textbf{d}). \textbf{a}, Difference in catch rate of each AI reader from a second annotator. \textbf{b}, Catch rates per finding, with the median over AI readers. \textbf{c}, Median over findings of the per-finding difference in \textbf{b}. \textbf{d}, The same over all AI readers. \textbf{e}, The same as \textbf{c} at the sensitivity-matched point, i.e., the annotators' pooled miss rate. \textbf{f}, Ratio of each AI reader's false positive rate (FPR) to that of the annotators at that point.}
\label{fig:after_human}
\end{figure*}

For each finding, we compared two types of second reader after an annotator: (i) another annotator of the dataset and (ii) a radiologist-level AI reader. Across the combinations of AI reader and finding, the difference in catch rate from a second annotator ranged from $-0.195$ to $+0.247$ (Fig.~\ref{fig:after_human}a). Per finding, the median catch rate of the AI readers was significantly lower than that of a second annotator in 5 VinDr-CXR findings and significantly higher in 3 findings of the NIH 810-image set and in cardiomegaly on the CheXpert test set (Fig.~\ref{fig:after_human}b).

Within each dataset, we summarized the comparison as the median over findings of the difference in median catch rate between AI second readers and second annotators. This difference ranged from $-0.046$ on VinDr-CXR to $+0.089$ on the NIH 810-image set (Table~\ref{tab:rules} and Fig.~\ref{fig:after_human}c). With FDR correction within each set, it was significant only on these two sets ($p_{\mathrm{FDR}} \leq 0.004$). Its lower confidence bound was above the non-inferiority margin of $-0.050$ on the NIH 810-image set, the CheXpert test set, and CQ500. With all AI readers instead of the radiologist-level ones, the difference was $-0.158$ on VinDr-CXR. AI second readers then met the non-inferiority criterion on the same three sets (Fig.~\ref{fig:after_human}d).

\begin{table}[!tbp]
\centering
\caption{Catch-rate differences between human and AI second readers on the seven sets with human pairs. The difference in catch rate is taken between an annotator and an AI second reader of another model family after an AI first reader, and between an AI second reader and a second annotator after a human first reader. Each difference is computed between the medians over pairs within each finding and then summarized as the median over findings. Values use the radiologist-level subset at the specificity-matched operating point and are given as mean $\pm$ standard deviation [95\% CI]. CIs span the 2.5th to 97.5th percentile of 1{,}000 case or patient bootstrap resamples. The Findings column counts findings with pairs of both types. After an AI first reader, the two-sided bootstrap $p$ value is corrected with the FDR over the seven sets and written $p_{\mathrm{FDR}}$. After a human first reader, Non-inferior marks a lower bound of the CI above $-0.050$.}
\label{tab:rules}
\footnotesize
\setlength{\tabcolsep}{3pt}
\begin{tabular*}{\textwidth}{@{\extracolsep{\fill}}lrrrrrl@{}}
\toprule
 & \multicolumn{3}{c}{\textbf{After an AI first reader}} & \multicolumn{3}{c}{\textbf{After a human first reader}} \\
\cmidrule(lr){2-4}\cmidrule(lr){5-7}
\textbf{Dataset} & \textbf{Findings} & \textbf{Difference} & \textbf{\boldmath$p_{\mathrm{FDR}}$} & \textbf{Findings} & \textbf{Difference} & \textbf{Non-inferior} \\
\midrule
VinDr-CXR & 3 & \begin{tabular}[c]{@{}r@{}}$+0.138 \pm 0.015$\\\relax[$+0.110$, $+0.168$]\end{tabular} & 0.004 & 9 & \begin{tabular}[c]{@{}r@{}}$-0.046 \pm 0.012$\\\relax[$-0.067$, $-0.021$]\end{tabular} & No \\[2pt]
NIH 1{,}962-image set & 1 & \begin{tabular}[c]{@{}r@{}}$+0.124 \pm 0.019$\\\relax[$+0.086$, $+0.160$]\end{tabular} & 0.004 & 2 & \begin{tabular}[c]{@{}r@{}}$-0.020 \pm 0.019$\\\relax[$-0.058$, $+0.016$]\end{tabular} & No \\[2pt]
NIH 810-image set & 6 & \begin{tabular}[c]{@{}r@{}}$-0.041 \pm 0.025$\\\relax[$-0.092$, $+0.007$]\end{tabular} & 0.103 & 6 & \begin{tabular}[c]{@{}r@{}}$+0.089 \pm 0.024$\\\relax[$+0.044$, $+0.139$]\end{tabular} & Yes \\[2pt]
REFLACX & 3 & \begin{tabular}[c]{@{}r@{}}$+0.121 \pm 0.069$\\\relax[$-0.019$, $+0.252$]\end{tabular} & 0.082 & 3 & \begin{tabular}[c]{@{}r@{}}$+0.029 \pm 0.061$\\\relax[$-0.088$, $+0.155$]\end{tabular} & No \\[2pt]
CheXpert test set & 6 & \begin{tabular}[c]{@{}r@{}}$+0.049 \pm 0.031$\\\relax[$-0.014$, $+0.114$]\end{tabular} & 0.082 & 6 & \begin{tabular}[c]{@{}r@{}}$+0.043 \pm 0.025$\\\relax[$-0.005$, $+0.091$]\end{tabular} & Yes \\[2pt]
CQ500 & 5 & \begin{tabular}[c]{@{}r@{}}$+0.167 \pm 0.059$\\\relax[$+0.052$, $+0.278$]\end{tabular} & 0.009 & 5 & \begin{tabular}[c]{@{}r@{}}$+0.055 \pm 0.049$\\\relax[$-0.038$, $+0.154$]\end{tabular} & Yes \\[2pt]
Gleason2019 & 1 & \begin{tabular}[c]{@{}r@{}}$+0.198 \pm 0.097$\\\relax[$-0.021$, $+0.368$]\end{tabular} & 0.082 & 1 & \begin{tabular}[c]{@{}r@{}}$+0.001 \pm 0.081$\\\relax[$-0.172$, $+0.160$]\end{tabular} & No \\[2pt]
\bottomrule
\end{tabular*}
\end{table}

At the sensitivity-matched operating point, where every AI reader matched the pooled miss rate of the annotators, the AI readers caught significantly more of the annotators' misses than a second annotator did only on VinDr-CXR and the NIH 1{,}962-image set ($p_{\mathrm{FDR}} \leq 0.006$; Fig.~\ref{fig:after_human}e). AI second readers met the non-inferiority criterion on all 5 chest radiography sets at this point. However, the median FPR of an AI reader was then 1.39 times that of the annotators on VinDr-CXR and 1.25 times that of the annotators on the NIH 1{,}962-image set (Fig.~\ref{fig:after_human}f). With each annotator fixed as the first reader, the radiologist-level AI readers caught significantly more of its misses than a second annotator only on the NIH 810-image set (Supplementary Fig.~\ref{sfig:fixed}a). We also repeated the comparison in 10 further analyses that changed the AI readers, their model families, the reference, the annotators, the labels, or the cases. In these analyses, the difference ranged from $-0.075$ to $+0.094$ (Supplementary Fig.~\ref{sfig:further}a).

\subsection*{The second reader after an AI reader}

\begin{figure*}[!tbp]
\centering
\includegraphics[width=\textwidth]{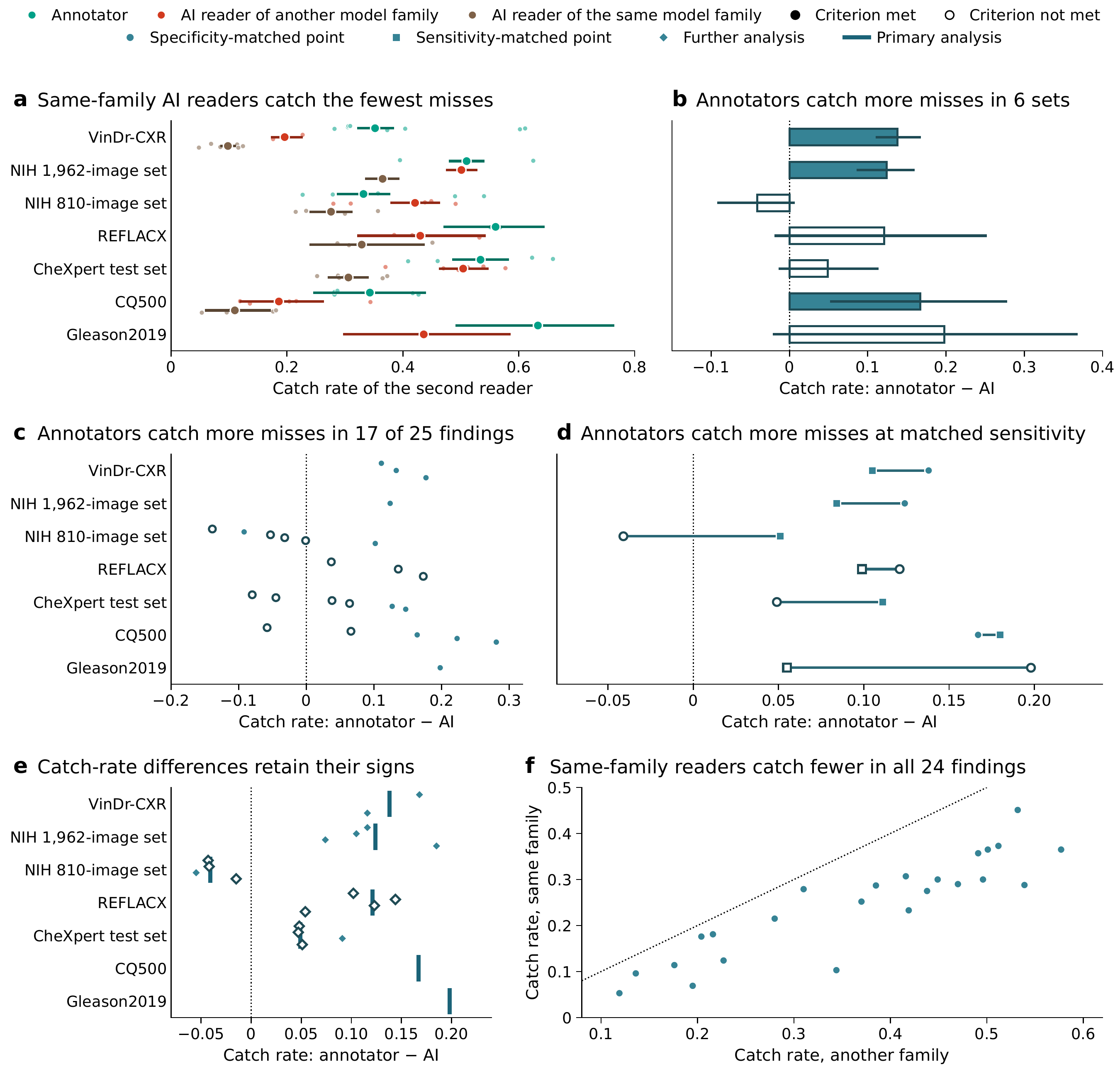}
\caption{Second readers after a radiologist-level AI reader in 32 findings of 7 sets. A positive catch-rate difference means that the annotator caught more misses than the AI second reader. Values use the specificity-matched point, except squares in \textbf{d}. Filled markers indicate $p_{\mathrm{FDR}}<0.05$ from two-sided bootstrap tests corrected over seven sets (\textbf{b}, circles in \textbf{d}) or within set and comparison (\textbf{c}, squares in \textbf{d}, \textbf{e}). Dotted lines mark 0 (\textbf{b}--\textbf{e}) or equal catch rates (\textbf{f}). Small dots in \textbf{a} are per-finding medians over pairs. Large markers (\textbf{a}) and bars (\textbf{b}) are bootstrap means of the medians over findings. Their whiskers span the 95\% CI, from the 2.5th to the 97.5th percentile of 1{,}000 case or patient resamples. Counts: 25 to 32 findings per second reader, with 1 to 390 pairs per finding (\textbf{a}); 7 sets with 1 to 6 findings each (\textbf{b}, \textbf{d}); 25 findings (\textbf{c}); 18 results of 10 analyses, excluding 7 equal to the primary analysis (\textbf{e}); and 24 findings (\textbf{f}). \textbf{a}, Catch rate per set. \textbf{b}, Catch-rate difference per set. \textbf{c}, Difference per finding. \textbf{d}, Differences at the two operating points. \textbf{e}, Differences after changing the AI readers, model families, reference, annotators, labels, or cases. \textbf{f}, Catch rates of the two AI second readers per finding.}
\label{fig:after_ai}
\end{figure*}

For each finding, we compared three types of second reader after a radiologist-level AI reader: (i) an annotator, (ii) an AI reader of another model family, and (iii) an AI reader of the same model family (Fig.~\ref{fig:after_ai}a). As after an annotator, we summarized the difference in catch rate between an annotator and an AI reader of another model family over findings (Table~\ref{tab:rules}). By point estimate, the annotator caught more of the misses in 6 of the 7 sets. With FDR correction over the seven sets, this difference was significant only on VinDr-CXR, the NIH 1{,}962-image set, and CQ500, where it ranged from $+0.124$ to $+0.167$ (Fig.~\ref{fig:after_ai}b). Per finding, the difference was significantly positive in 11 of the 25 findings with pairs of both types and significantly negative only for consolidation on the NIH 810-image set (Fig.~\ref{fig:after_ai}c).

At the sensitivity-matched point, annotators had a higher catch rate than AI second readers of another model family in all 7 sets. This difference was significant in 5 sets with FDR correction within each set, including the NIH 810-image set (Fig.~\ref{fig:after_ai}d). In the 18 results of the 10 further analyses that differ from the primary analysis, the difference kept its sign (Fig.~\ref{fig:after_ai}e). On VinDr-CXR and the NIH 1{,}962-image set, every result was significant. On the NIH 810-image set, the difference was significantly negative with the heads at $512 \times 512$ pixels. With each AI first reader fixed, the difference in the radiologist-level subset kept its sign in every set under all eight combinations of means and medians and was significant in 5 sets with medians throughout (Supplementary Fig.~\ref{sfig:fixed}b). With at least 5, 10, or 20 misses per first reader, no difference changed its sign after an AI reader or after an annotator (Supplementary Fig.~\ref{sfig:fixed}c and Supplementary Table~\ref{stab:miss_support}). Omitting any one dataset, or both NIH sets together, from the FDR correction over the sets did not change which of the remaining sets had a significant catch-rate difference after an AI first reader (Supplementary Note~\ref{snote:omission}).

By its median over findings, an AI reader of the same model family had the lowest catch rate of the three second readers in all 6 sets with pairs from one model family (Fig.~\ref{fig:after_ai}a). Each median is taken over the findings with pairs of its type. Per finding, an AI reader of the same model family had a lower catch rate than an AI reader of another model family in every finding with AI pairs of both types (Fig.~\ref{fig:after_ai}f).

\subsection*{Shared misses of AI pairs and human--AI pairs}

\begin{figure*}[!tbp]
\centering
\includegraphics[width=\textwidth]{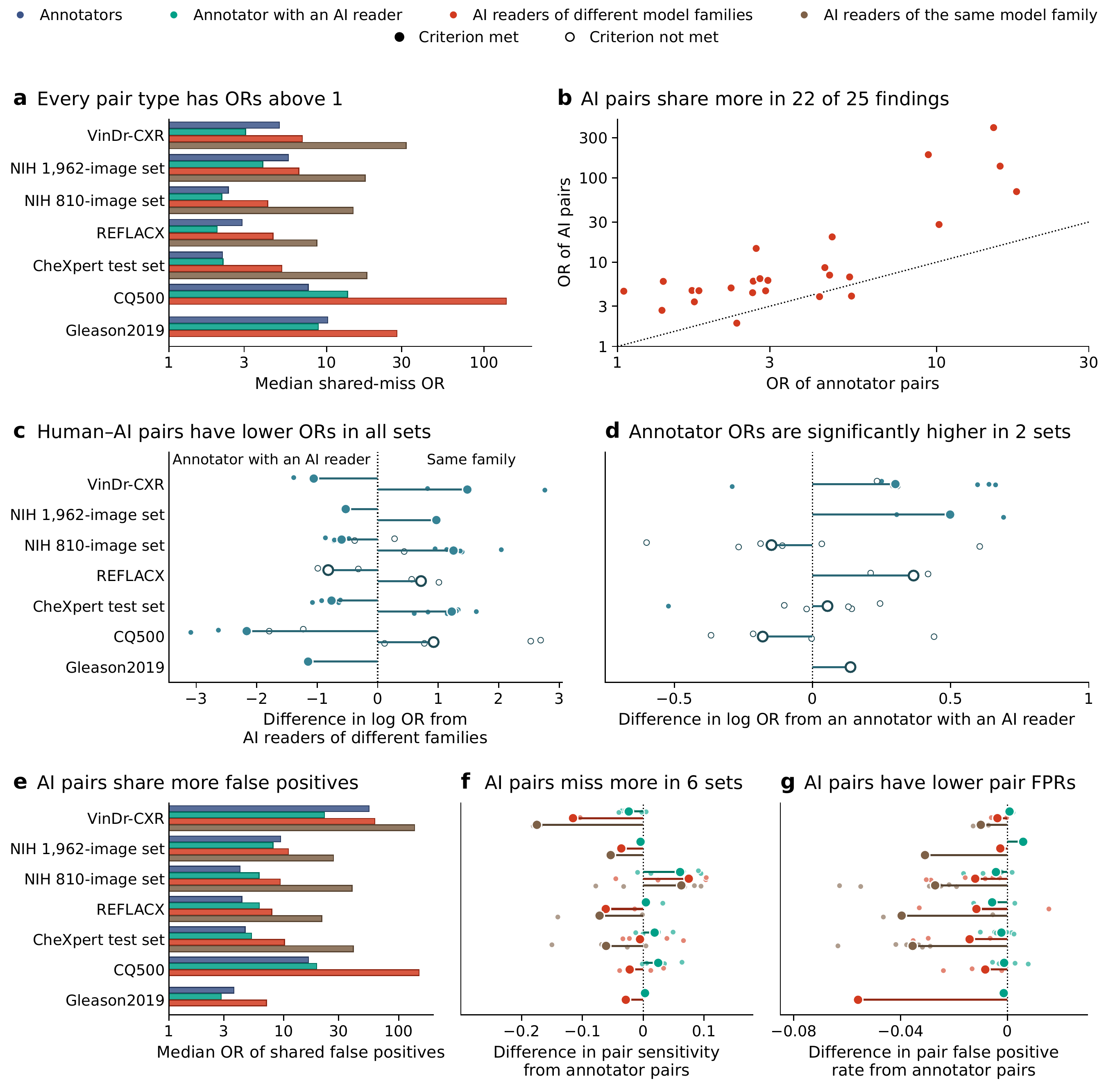}
\caption{Shared misses and double reading by pair type on 7 sets. Panels use radiologist-level readers. Filled markers indicate $p_{\mathrm{FDR}}<0.05$ from 1{,}000 two-sided case or patient bootstrap resamples, corrected within set and comparison (\textbf{c}, \textbf{d}). Small markers are findings, and stems end at medians over findings (\textbf{c}, \textbf{d}, \textbf{f}, \textbf{g}). Dotted lines mark 0 or equal ORs (\textbf{b}). Counts: 26 bars over 1 to 16 findings with at least 2 pairs each (\textbf{a}, \textbf{e}); 25 findings (\textbf{b}); 25 and 24 findings (\textbf{c}); 32 findings (\textbf{d}); and 19 medians over 1 to 6 findings (\textbf{f}, \textbf{g}). \textbf{a}, Median over findings of the shared-miss OR, on a logarithmic axis from 1, i.e., independence. \textbf{b}, OR of AI readers of different model families and of annotator pairs per finding. \textbf{c}, Difference in log OR of each pair type from two AI readers of different model families. \textbf{d}, Difference in log OR of annotator pairs from an annotator with an AI reader. \textbf{e}, Median over findings of the OR of shared false positives on the reference-negative cases. \textbf{f}, Difference in pair sensitivity, i.e., the share of positive cases called by at least one reader of a pair, from the annotator pair on the same finding. \textbf{g}, The same for the pair FPR.}
\label{fig:dependence}
\end{figure*}

In the radiologist-level subset, we compared the shared-miss OR of the four pair types within each finding (Fig.~\ref{fig:dependence}a). Compared finding by finding, two AI readers of different model families had a higher OR than two annotators in 22 of the 25 findings with pairs of both types (Fig.~\ref{fig:dependence}b). The OR of an annotator with an AI reader was lower than that of two AI readers of different model families in all 7 sets ($p_{\mathrm{FDR}} < 0.05$ in 6 of the 7, Fig.~\ref{fig:dependence}c). The log OR of two AI readers of the same model family exceeded that of two AI readers of different model families in all 6 sets with pairs from one model family ($p_{\mathrm{FDR}} < 0.05$ in 4 of the 6). Two annotators had a significantly higher OR than an annotator with an AI reader only on VinDr-CXR and the NIH 1{,}962-image set (Fig.~\ref{fig:dependence}d). In every further analysis and with each first reader fixed, the OR of an annotator with an AI reader was lower than that of two AI readers of different model families (Supplementary Note~\ref{snote:pairtypes}). In every further result with pairs from one model family, two AI readers of the same model family had a higher log OR than two AI readers of different model families. Two AI readers trained on no common dataset also had a higher OR than an annotator with an AI reader in all 5 chest radiography sets ($p_{\mathrm{FDR}} < 0.05$ in 4 of the 5, Supplementary Table~\ref{stab:confounds}). In this comparison, the training data of a head include the labels of VinDr-CXR on which it was fitted. With references formed only from the cases on which all drawn held-out annotators agreed, two AI readers of different model families also had a higher OR than an annotator with an AI reader on the NIH 810-image set, REFLACX, and the CheXpert test set ($p_{\mathrm{FDR}} < 0.05$ in all 3). With these references, two annotators had a lower OR than an annotator with an AI reader in all 3 sets ($p_{\mathrm{FDR}} \geq 0.126$).

To see what these shared misses mean for double reading, we compared each pair with the annotator pair on the same finding. Two AI readers of different model families also shared more false positives than an annotator with an AI reader and than two annotators in all 7 sets (Fig.~\ref{fig:dependence}e). Two AI readers of the same model family did so in every set with such pairs. The pair sensitivity is the share of positive cases called positive by at least one reader of a pair. The pair FPR is the same share among the negative cases. The pair sensitivity of an annotator with an AI reader differed from that of two annotators by a median of $-0.024$ to $+0.061$ across the sets (Fig.~\ref{fig:dependence}f). Their pair FPRs differed by a median of at most 0.006 in every set (Fig.~\ref{fig:dependence}g). Two AI readers of different model families had a lower median pair sensitivity than two annotators in 6 of the 7 sets, with a median difference of $-0.116$ on VinDr-CXR. Two AI readers of the same model family had a lower median pair sensitivity in 4 of the 5 sets with at least two such pairs in a finding. Both types of AI pair had a lower median pair FPR than two annotators in every set where they occurred. In all 3 sets with annotator groups of three, the share of positive cases missed by all three members of a group was higher for AI groups than for annotator groups (Supplementary Note~\ref{snote:groups}).

\subsection*{Training data and model families of AI readers}

\begin{figure*}[!tbp]
\centering
\includegraphics[width=\textwidth]{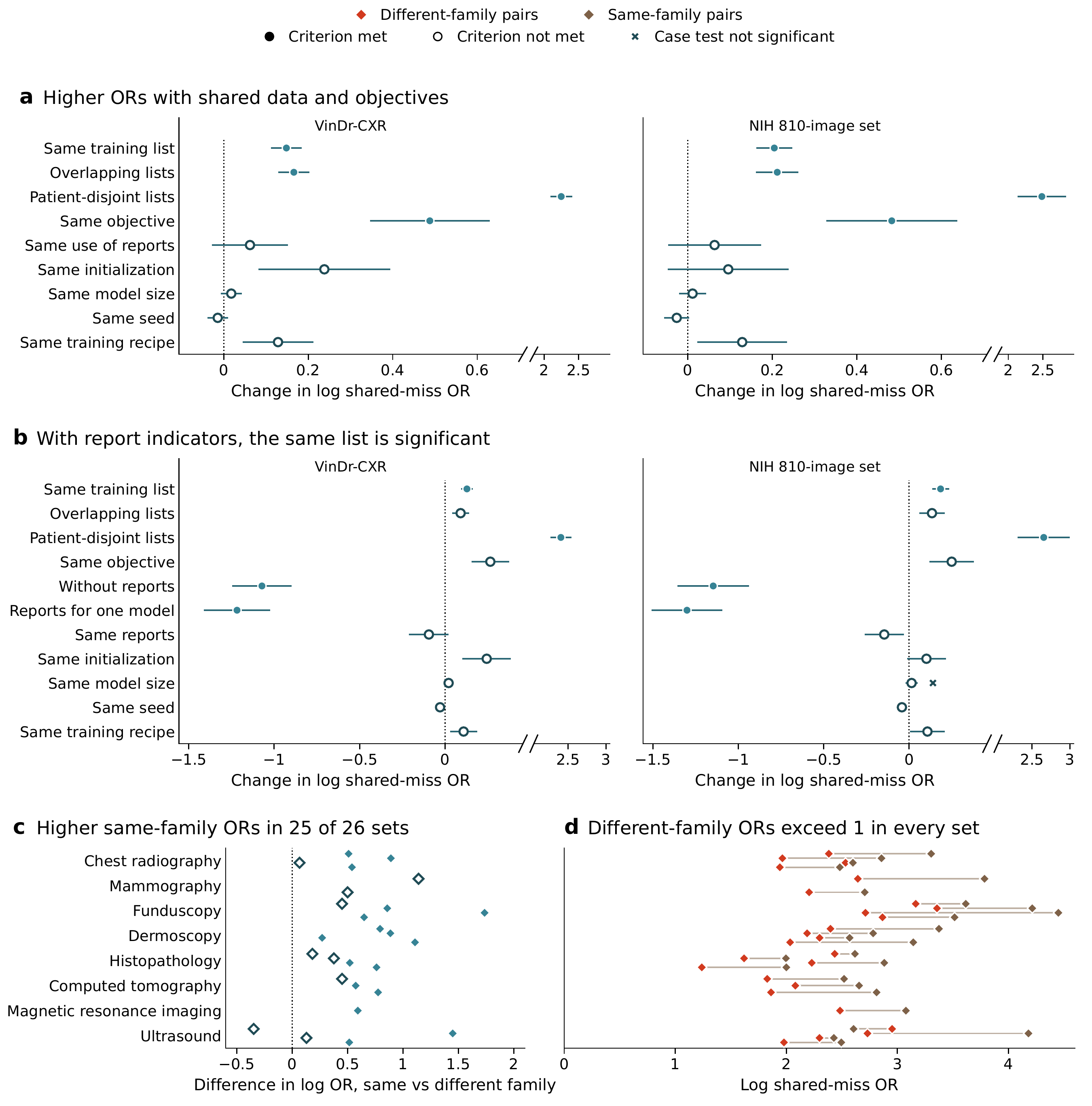}
\caption{Training factors in 79 chest radiograph models and model families of 38 generalist vision-language models. Markers in \textbf{a} and \textbf{b} are regression coefficients for the log shared-miss OR of a pair, pooled over findings, with whiskers of one delete-one-model jackknife standard error on each side. Filled markers indicate $p_{\mathrm{FDR}}<0.05$ in two-sided $t$ tests corrected by factor (\textbf{a}, \textbf{b}) or in 1{,}000 two-sided case or patient bootstrap resamples corrected over the 26 question sets (\textbf{c}). Crosses mark $p_{\mathrm{FDR}} \geq 0.05$ in two-sided tests over 1{,}000 case resamples with the models fixed (\textbf{b}). The patient-disjoint coefficients are drawn after a break of the axis. Data factors use a pair of a MIMIC-CXR~\cite{Johnson2019MIMICCXR} model and a TAIX-Ray~\cite{Truhn2026TAIXRay} model as the baseline. Dotted lines mark 0. Counts: 3{,}081 pairs per set (\textbf{a}, \textbf{b}) and 26 question sets of 1 to 5 findings (\textbf{c}, \textbf{d}). \textbf{a}, Coefficients of the shared training factors. \textbf{b}, The same with the use of reports coded by three indicators, whose baseline is a pair trained with different reports. \textbf{c}, Median over findings of the difference in log OR between same-family and different-family pairs per question set. \textbf{d}, Log OR by pair type, joined per question set, as medians over pairs and then over findings.}
\label{fig:cause}
\end{figure*}

To test whether shared training factors were associated with shared misses, we trained 79 chest radiograph models that differ in controlled training factors, including pairs that differ in one factor. We regressed the shared-miss log OR of every pair of these models on the factors shared by its two models (Fig.~\ref{fig:cause}a). The factors are the training data, the objective, the use of reports, the initialization, the model size, the seed, and the training recipe. Relative to a pair of a MIMIC-CXR model and a TAIX-Ray~\cite{Truhn2026TAIXRay} model, pairs trained on the same list of images had a log OR higher by 0.148 on VinDr-CXR and by 0.205 on the NIH 810-image set. Pairs trained on overlapping lists also had a higher log OR on both sets. Each of these four coefficients had $p_{\mathrm{FDR}} < 0.001$. Pairs trained on two patient-disjoint sets of MIMIC-CXR patients had the largest coefficients. Only four image-image contrastive models form such pairs. Pairs that shared the objective had a log OR higher by 0.488 on VinDr-CXR and by 0.483 on the NIH 810-image set ($p_{\mathrm{FDR}} \leq 0.004$). The associations with a shared initialization, model size, seed, training recipe, or use of reports were not significant ($p_{\mathrm{FDR}} \geq 0.278$).

With the use of reports coded by three indicators, the coefficients of the same training list and of the patient-disjoint lists were still significant on both sets (Fig.~\ref{fig:cause}b). The coefficient of the objective was then positive and not significant. Without the 5 randomly initialized models (74 models), and also without the models of the second recipe (52 models), the coefficient of the same training list was still positive and significant on both sets (Supplementary Fig.~\ref{sfig:training}a and b). The coefficient of the objective was significant in 3 of these 4 fits. With the three report indicators, the coefficient of the same training list was also significant in all 4 restricted fits (Supplementary Fig.~\ref{sfig:training}c and d). In the regressions per finding, the coefficients of the three data factors were positive in 20 to 24 of the 24 findings of the two sets (Supplementary Fig.~\ref{sfig:training}e). Among the pairs whose two models differ in one training factor only, the pairs that differ in the objective had the lowest median log OR over findings (Supplementary Fig.~\ref{sfig:training}f).

To examine whether the association with the model family extends beyond task-specific image models, we analyzed the answers of 38 open generalist vision-language models to yes-or-no questions from 30 question sets in 8 modalities. In 25 of the 26 question sets with pairs of both types, two models of the same model family had a higher log OR than two models of different model families ($p_{\mathrm{FDR}} < 0.05$ in 17 of the 26, Fig.~\ref{fig:cause}c). Two models of different model families also shared misses beyond chance in every finding of these sets (median log OR above 0, $p_{\mathrm{FDR}} \leq 0.012$; Fig.~\ref{fig:cause}d).

Choosing a complementary AI partner would be easier if shared misses could be predicted without labels. We tested three measures that need no labels: (i) the count of properties shared by two readers, (ii) the overlap of the nearest neighbors of their features on unlabeled images, and (iii) the correlation of their scores on these images. On VinDr-CXR, the two NIH sets, and the CheXpert test set, each measure correlated with the shared-miss log OR of AI pairs ($p_{\mathrm{FDR}} \leq 0.006$; Supplementary Note~\ref{snote:pairing} and Supplementary Fig.~\ref{sfig:pairing}a and b). Averaged over first readers and findings, the partner with the lowest nearest-neighbor overlap added 0.006 to 0.022 more to the pair sensitivity than a random partner did on VinDr-CXR, the NIH 810-image set, and the CheXpert test set. This gain was significant on all 3 sets when the cases were resampled, only on the NIH 810-image set when the findings were resampled ($p_{\mathrm{FDR}} = 0.006$), and on no set when the cases and the findings were resampled together (Supplementary Fig.~\ref{sfig:pairing}c and d). On VinDr-CXR, the AI pair chosen in this way detected fewer positive cases than a pair of annotators (difference in pair sensitivity $-0.113 \pm 0.015$ [$-0.142$, $-0.085$]; Supplementary Fig.~\ref{sfig:pairing}e and f). Its pair FPR differed from theirs by less than 0.030 (Supplementary Fig.~\ref{sfig:pairing}g).

\section*{Discussion}

We compared human and AI second readers on the existing annotations of 7 public datasets in chest radiography, head CT, and prostate pathology. In the primary analysis, we used radiologist-level AI readers thresholded at the annotators' FPR. After an annotator, a radiologist-level AI reader caught nearly as many of the misses as a second annotator. After an AI reader, however, an annotator caught more of the misses than a second AI reader of another model family in 6 of the 7 sets (significantly in 3). Two AI readers of different model families shared more misses than an AI reader and an annotator in all 7 sets (significantly in 6). In the chest radiography sets, the OR of an annotator with an AI reader was also lower than that of two AI readers trained on no common dataset in all 5 sets (significantly in 4). With references on which all held-out annotators agreed, it was lower than that of two AI readers of different model families in all 3 sets with such references (significantly in all 3). In double reading, the median pair sensitivity of an annotator with an AI reader was close to that of two annotators. That of two AI readers was lower in most sets.

Annotators also missed the same cases more often than expected under independence, even after the cases were grouped by how many other annotators called them positive. These shared misses are consistent with perceptual errors, the most common diagnostic errors in radiology, in which an abnormality visible in the image is not seen~\cite{Bruno2015Understanding}. Independent double reading of screening mammograms nevertheless detects more cancers than single reading~\cite{Taylor2008Computer}. So a second human reader adds detections despite correlated misses and is the benchmark for an AI second reader. Our catch rates after an annotator are consistent with the non-inferiority of an AI system as the second reader in mammography screening~\cite{McKinney2020International,Dembrower2023ScreenTrustCAD,Warren2026Arbitration}.

On VinDr-CXR, radiologist-level AI readers caught fewer of the annotators' misses than a second annotator, by a median of 0.046. An annotator and an AI reader shared fewer misses than two annotators on this set. At the sensitivity-matched point, the AI readers caught more of the annotators' misses than a second annotator. Their FPR was then higher than that of the annotators. Therefore, the contribution of an AI second reader depends on its operating point.

The prospective screening studies of AI each used a single AI system~\cite{Gommers2026MASAI,Eisemann2025PRAIM,Dembrower2023ScreenTrustCAD}. Therefore, these studies do not establish the performance of two AI systems reading together. In BreastScreen Norway, two AI models detected 92.4\% and 93.7\% of the 741 screen-detected cancers when the 11.1\% of examinations with the highest scores were called positive~\cite{Martiniussen2025Performance}. Either or both models identified 45 of the 208 interval cancers at the preceding screening. In a dermatology study, two dermatologists made more coincident errors relative to independence than two AI models did~\cite{Toups2023Ecosystem}. That comparison counted errors on benign and on malignant lesions. Neither study compared the shared misses of AI pairs with those of human--AI pairs. On natural images, the error consistency of convolutional networks is higher between two networks than between a network and a human~\cite{Geirhos2020Beyond}.

In the controlled models, pairs trained on images from the same source shared more misses in every regression pooled over findings. The association with a shared objective depended on how the use of reports was coded. Sharing training data makes the outcomes of models more homogeneous~\cite{Bommasani2022Picking}. Models trained on the radiographs of one source can also rely on shortcut features of that source~\cite{DeGrave2021AI}. Through such shortcuts, a shared source could make two models miss the same cases. The training objective also shapes how similar the representations of medical foundation models are~\cite{arasteh2026convergence}. Language models with a shared architecture or provider make more correlated errors~\cite{Kim2025Correlated}. Among our generalist vision-language models, two models of one model family likewise shared more misses than two models of different model families in nearly every question set.

The agreement of models on unlabeled data has been used to estimate their accuracy under distribution shift~\cite{Baek2022Agreement}. Label-free measures likewise correlated with how many misses two AI readers shared. Choosing the partner with the least predicted overlap added little to the pair sensitivity. On VinDr-CXR, the AI pair chosen in this way still detected fewer positive cases than two annotators. Learned deferral is another way to combine an AI system with a clinician. In breast cancer screening, a system that learns when to defer from an AI system to a clinician reduced false positives at the same false negative rate~\cite{Dvijotham2023CoDoC}.

This study has several limitations. First, our reference labels came from other dataset annotators, without clinical follow-up to confirm disease. However, all pair types were compared on the same datasets and findings and evaluated on annotators held out of each pair. Future work should measure catch rates in screening with double reading, where follow-up identifies the cancers missed by the readers. Second, none of the seven sets comes from mammography, the main setting of double reading. The public mammography datasets checked for this study release only final labels, as VinDr-Mammo~\cite{Nguyen2023VinDrMammo} does after double reading with arbitration. However, on the two mammography question sets with pairs of both types, two generalist models of one model family also shared more misses than two models of different model families. Future work should repeat the comparison on screening data with the reads of each radiologist. Third, the AI readers are research models and not commercial products cleared for clinical use. We used only public data and public models so that other groups can repeat the study. The readers nevertheless include heads on image encoders from Google, Meta, Microsoft, and OpenAI and seven models of the CheXpert leaderboard. Future work should compare cleared commercial products of several vendors on the same cases. Fourth, the catch rates depend on the operating point, which was set at the annotators' FPR. After an AI first reader, the difference in catch rate between an annotator and an AI reader of another model family changed its sign with the operating point on the NIH 810-image set. However, it remained significant on VinDr-CXR and the NIH 1{,}962-image set at the sensitivity-matched point and with inputs of $512 \times 512$ pixels. Future work should report catch rates at the recall rates of screening programs. Fifth, REFLACX has 109 images, and Gleason2019 has one finding. We used these small sets because few public datasets release several independent reads per case. Future work should add sets with several reads per case in more findings and modalities.

So an AI system could replace one reader of a double read more readily than a second AI system could replace the other. Researchers could compare shared misses on public datasets with individual expert annotations to select human and AI readers for clinical evaluation. A partner trained on images from another source could then be tested as the second AI reader.

\section*{Methods}

\subsection*{Ethics statement}

This study was conducted in accordance with the relevant guidelines and regulations. All data were previously collected, de-identified, and publicly released. Each dataset was used under the conditions of its release. The approval and the consent procedure reported for each dataset are given in Supplementary Note~\ref{snote:datasets}. No new patient data were generated and no participants were recruited. Therefore, this secondary analysis required no further ethics approval or informed consent. No re-identification was attempted.

\subsection*{Datasets}

Overall, we used 280{,}101 images from 34 public datasets in 8 imaging modalities. The images of the datasets that release patient identifiers came from 78{,}363 patients. The 7 sets with several human readers per case comprise 5 chest radiography sets, CQ500~\cite{chilamkurthy2018cq500} in head CT, and Gleason2019~\cite{nir2018automatic} in prostate pathology (Supplementary Table~\ref{stab:sets}). The chest radiography sets are VinDr-CXR~\cite{Nguyen2022VinDrCXR}, two sets of NIH ChestX-ray14~\cite{Wang2017ChestXray8} with expert labels, REFLACX~\cite{lanfredi2022reflacx} on radiographs of MIMIC-CXR~\cite{Johnson2019MIMICCXR}, and the CheXpert test set~\cite{Irvin2019Chexpert}. NIH ChestX-ray14 has expert labels for a set of $n = 1{,}962$ images~\cite{majkowska2020chest} and for a set of $n = 810$ images~\cite{Nabulsi2021Normal}. The human readers are the annotators of each set. A case is a radiograph in the chest radiography sets except the CheXpert test set, where a case is a study. A case is a scan in CQ500 and a tissue microarray core in Gleason2019. On VinDr-CXR, an annotator calls a finding on an image when the annotator drew at least one box of that finding on it. On REFLACX, an annotator calls a finding at a certainty of 3 or more on the scale of the dataset from 0 to 5. On the NIH 1{,}962-image set, an uncertain annotation (HEDGE) counts as absent. On Gleason2019, a pathologist calls Gleason pattern 4 or 5 on a core when the map of that pathologist contains it. The 29 CQ500 scans without a thick soft-tissue series and the 3 Gleason2019 cores without an image are used only in the statistics of annotator pairs. A finding is included in a statistic of pairs or of groups only with at least 30 distinct reference-positive cases under the reference of that statistic.

The chest radiography heads were fitted on the VinDr-CXR training split. The head CT readers were trained on the RSNA 2019 brain CT hemorrhage challenge data~\cite{flanders2020rsna}. Their checkpoints were chosen on BHSD~\cite{wu2023bhsd}, whose volumes are reconstructed from the same challenge data. Therefore, every study of the BHSD patients was removed from the training data. The pathology heads were fitted on the SICAPv2 patches~\cite{SilvaRodriguez2020SICAPv2}. The controlled models were trained on MIMIC-CXR and TAIX-Ray~\cite{Truhn2026TAIXRay}. The generalist vision-language models answered the questions of 30 question sets from 27 public datasets in 8 modalities (Supplementary Table~\ref{stab:qsets}; Supplementary Notes~\ref{snote:qsampling} and~\ref{snote:questions}). Supplementary Note~\ref{snote:datasets} describes each dataset with its release, its selection, and its labels.

\subsection*{AI readers}

\paragraph{Public chest radiograph models.} The eight TorchXRayVision models~\cite{Cohen2022TorchXRayVision} are seven DenseNet-121 models~\cite{Huang2017DenseNet} and one ResNet-50 model~\cite{He2016ResNet} (Supplementary Table~\ref{stab:readers}). The DenseNet-121 models were trained on NIH ChestX-ray14 (two models with different labels), PadChest~\cite{Bustos2020PadChest}, CheXpert, MIMIC-CXR (two models with different labels), and a combination of five datasets. The DenseNet-121 models read the stored $224 \times 224$ pixel images, and the ResNet-50 model reads the $512 \times 512$ pixel images. The pixel values are mapped from $[0, 255]$ to $[-1{,}024, 1{,}024]$, as the package requires. For a finding, the score is the maximum score among the model's trained outputs mapped to that finding. The package marks an untrained output by a missing operating threshold. A model abstains on a finding without a trained output. CheXzero~\cite{Tiu2022CheXzero} scores each finding zero-shot by comparing the image with the prompts ``[finding]'' and ``no [finding]''. Each of its 10 released checkpoints is one reader. The mean of their scores forms an eleventh reader. Each released checkpoint is named by its batch size, learning rate, training step, and validation AUROC. Therefore, the checkpoints with one batch size and one learning rate are taken as one training run and are not paired with each other. An ensemble is not paired with any of its members.

\paragraph{Heads on frozen image encoders.} A head is a logistic regression with balanced class weights on the standardized, L2-normalized features of one frozen encoder. The 10 encoders are RAD-DINO~\cite{PerezGarcia2025RadDino} (class token, 768 dimensions), BiomedCLIP~\cite{zhang2025biomedclip} (pooled, 512), MedSigLIP~\cite{Sellergren2025MedGemma} (pooled, 1{,}152), DINOv3 ViT-B~\cite{Simeoni2025DINOv3} (class token, 768), DINOv3 ViT-L (class token, 1{,}024), DINOv2 ViT-L~\cite{Oquab2024DINOv2} (class token, 1{,}024), SigLIP 2 ViT-L~\cite{Tschannen2025SigLIP2} (pooled, 1{,}024), CLIP ViT-L~\cite{Radford2021CLIP} (pooled, 768), BioViL-T~\cite{Bannur2023BiovilT} (image encoder, 128), and the vision encoder of MedGemma-1.5-4B~\cite{Sellergren2025MedGemma} (mean over tokens, 1{,}152). The stored $224 \times 224$ pixel images are passed to each encoder through the processor of its release. The L2 penalty per unit of the weighted mean loss is chosen from the grid from $10^{-6}$ to 100 in factors of 10. Every head is fitted with the Newton-Cholesky solver of scikit-learn, with a tolerance of $10^{-8}$ and up to 100 iterations. The penalty path is fitted from strongest to weakest, reusing the preceding solution. On VinDr-CXR, each head is cross-fitted on the four calibration folds of its evaluation fold, with the majority of the three reads of an image as its label. Its penalty is the grid value with the lowest mean class-balanced log loss over four inner heads, which are fitted on three of the four calibration folds and scored on the remaining fold. The thresholds of the head are chosen on these scores of the inner heads and are applied to the scores of the head itself. For the other chest radiography sets, each head is fitted on all 15{,}000 VinDr-CXR training images with the grid value of the lowest mean class-balanced log loss over the five outer heads. These sets are external to the heads. On the NIH 1{,}962-image set, the airspace opacity head is fitted on the VinDr-CXR reads that call lung opacity or consolidation. The fracture finding of this set is scored with the rib fracture head.

\paragraph{CheXpert leaderboard models.} The CheXpert test set labels were released with the study-level predictions of 10 leaderboard models for atelectasis, cardiomegaly, consolidation, edema, and pleural effusion. All 10 models were trained on the CheXpert training set~\cite{Irvin2019Chexpert}. Two models whose study scores have a median Spearman correlation of at least 0.999 over the five findings form one reader. Two readers with a median correlation of at least 0.98 form one model family. Both groupings are transitive. So two models that each meet a threshold with a third model join one group. Since 4 of the 10 models were rank-identical, the models form 7 readers of 4 model families (Table~\ref{tab:panel}). The other chest radiography readers read the 518 frontal images of the 500 studies. The score of a study is the maximum over its frontal images.

\paragraph{Head CT readers.} We trained five readers for intracranial hemorrhage and its five subtypes on the training studies of the RSNA 2019 data. They are CT-A with seeds 0 and 1, CT-B, CT-C, and CT-D with seed 0. CT-A is a DenseNet-121 initialized from ImageNet~\cite{Deng2009ImageNet} weights. Its three channels are the brain window (center 40 and width 80 Hounsfield units), the subdural window (80 and 200), and the bone window (600 and 2{,}800) of a $512 \times 512$ pixel slice. It was trained for four epochs with AdamW~\cite{loshchilov2019decoupled}, batches of 32, bfloat16 precision, and gradient clipping at a norm of 1. The learning rate was $10^{-4}$ times a warmup factor and a cosine factor. The warmup factor increased linearly to 1 over the first 1{,}000 steps, and the cosine factor decreased from 1 to 0 over all training steps. The weight decay was $10^{-4}$. The slices were flipped at random, rotated by up to 10 degrees, scaled by up to 10\%, and shifted by up to 5\%. The loss is the weighted cross-entropy of the challenge, in which the output for any hemorrhage has twice the weight of each subtype. Two seeds of CT-A form a pair of one model family. CT-D is a ConvNeXt-Tiny~\cite{Liu2022ConvNeXt} initialized from ImageNet-22k weights. Its three channels are three adjacent slices in the brain window. It was trained with the recipe of CT-A. The checkpoint of CT-A and of CT-D is the epoch with the highest mean slice AUROC over the six outputs on BHSD. CT-B is a head on the class token of DINOv3 ViT-B~\cite{Simeoni2025DINOv3}, computed on each slice in the brain window at $512 \times 512$ pixels. The features of a slice are averaged with those of its two neighbors. The penalty of CT-B was chosen on the BHSD slices. CT-C is a head on the 512-dimensional embedding of the CT-FM encoder~\cite{Pai2025CTFM}, computed on the whole volume after the reorientation specified by its release. Its input values from $-1{,}024$ to 2{,}048 Hounsfield units are mapped onto $[0, 1]$. BHSD contains no scan without hemorrhage. So the penalty of CT-C was chosen on five folds of the RSNA patients. The heads of CT-B and CT-C are fitted as the chest radiography heads are. For CT-A, CT-B, and CT-D, the score of a scan is the maximum over its slices.

\paragraph{Pathology readers.} The four pathology readers are heads on UNI2-h~\cite{Chen2024Uni} (class token, 1{,}536 dimensions), Virchow2~\cite{Zimmermann2024Virchow2} (class token, 1{,}280), CONCH~\cite{Lu2024Conch} (image encoder, 512), and Phikon-v2~\cite{Filiot2024PhikonV2} (class token, 1{,}024). They were fitted on the SICAPv2 patches of $512 \times 512$ pixels at 10x magnification. A patch is positive when it is labeled Gleason pattern 4 or 5. The penalty of a head was chosen on five folds of the SICAPv2 patients. A Gleason2019 core is resized from 40x to 10x magnification and cut into tiles of $512 \times 512$ pixels. A tile is kept when at least 25\% of its pixels are darker than 220 in at least one color channel. CONCH received each tile resized to $224 \times 224$ pixels and center-cropped. The other three encoders received the transform of their release. The score of a core is the maximum over its tiles.

\paragraph{Model families.} Two AI readers are of the same model family when one developer built them from one model series. The model families with more than one reader are the 8 TorchXRayVision models, the 10 CheXzero checkpoints with their ensemble, DINOv3 ViT-B with DINOv3 ViT-L, MedSigLIP with the MedGemma vision encoder, the 2 seeds of CT-A, and 2 model families of the leaderboard models. CT-A and CT-D are of different model families, although they were trained on the same data. Supplementary Table~\ref{stab:readers} lists the training data of every reader.

\subsection*{References and pair types}

The reference for each pair is formed from annotations by experts outside that pair. On VinDr-CXR, the NIH 1{,}962-image set, and CQ500, a case has three annotators. The third annotator of a case is the reference of a pair of the other two. The 22 images of the NIH 1{,}962-image set with only 2 reads are not used in the pairs. A pair with an AI reader is evaluated with each annotator outside the pair as the reference in turn. On the NIH 810-image set and REFLACX, the reference is the majority of three annotators outside the pair. On the CheXpert test set, it is the majority of five radiologists outside the pair. On Gleason2019, it is the majority of three pathologists outside the pair. Where only two pathologists remain, a draw counts only when they agree. The miss counts of a pair are summed over all of its references. Each pair and reference draw on a case contributes one observation, so a case can contribute several observations. In clinical terms, a ``miss'' is a negative call in a reference-positive observation, i.e., a false negative in statistical terms. All observations of a case remain together in the bootstrap.

The four pair types are two annotators, an annotator with an AI reader, two AI readers of different model families, and two AI readers of the same model family. For the annotator pairs of a set, the miss counts are summed over every pair of annotators of a case. For an AI reader with an annotator, they are summed over every annotator of a case as the partner.

\subsection*{Operating points and reader levels}

Every AI reader was thresholded per finding on calibration cases outside its evaluation fold. The cases of a set were split into five folds with random seed 0. The unit of the split was the patient, except for the image on VinDr-CXR, for which no patient identifier is available, the scan on CQ500, and the core on Gleason2019. The calibration cases of a fold are the cases of the other four folds. For a finding $f$, let $\bar{\alpha}_f$ be the pooled FPR of the annotators over their reference-negative calibration observations. Each observation pairs an annotator call with a reference drawn from the other annotators of that case. Let $w_{if}^{-}$ count the reference draws in which calibration case $i$ is negative for an AI reader, and let $\mathcal{N}_f$ contain the cases with $w_{if}^{-} > 0$ and an available score. For an AI reader $a$ with score $s_a$, the candidate thresholds are the finite scores of cases in $\mathcal{N}_f$ and $-\infty$. Its specificity-matched threshold is
\begin{equation}\label{eq:threshold}
t_{af} = \min \biggl\{ t : \frac{\sum_{i \in \mathcal{N}_f} w_{if}^{-} \mathbb{1}[s_a(i) > t]}{\sum_{i \in \mathcal{N}_f} w_{if}^{-}} \leq \bar{\alpha}_f \biggr\} .
\end{equation}
The reader calls a case when its score exceeds the threshold in Eq.~\ref{eq:threshold}. The sensitivity-matched threshold is the largest candidate threshold whose weighted sensitivity on the reference-positive calibration observations is at least the pooled annotator sensitivity. Its candidates are $-\infty$ and finite scores of cases with positive reference weight. On the CheXpert test set, the FPR of each of the eight radiologists is computed with the majority of every draw of five of the other seven radiologists as the reference.

An AI reader is included in the comparisons of pair types and of groups in a finding only when its mean AUROC over the calibration folds is at least 0.750. Such a reader is radiologist-level in a finding when its FPR at the sensitivity-matched threshold is at most twice the pooled annotator FPR on the full evaluation set, using the calls made outside each case's calibration folds. A reader with fewer than 20 distinct finite scores for a finding is not thresholded for that finding. The regressions over the controlled models include every model regardless of its calibration AUROC. On Gleason2019, the pathologists replace the radiologists in both rates.

\subsection*{Shared misses and catch rates}

For two readers $a$ and $b$ and a finding, let $m_a(i) = 1$ when reader $a$ misses reference-positive observation $i$ and $m_a(i) = 0$ otherwise. Let $n_{jk}$ count these observations with $m_a(i) = j$ and $m_b(i) = k$, for $j,k \in \{0,1\}$. Set $\delta = 0.5$ when any cell is 0 and $\delta = 0$ otherwise. The shared-miss OR is
\begin{equation}\label{eq:or}
\mathrm{OR}_{ab} = \frac{(n_{11} + \delta)(n_{00} + \delta)}{(n_{10} + \delta)(n_{01} + \delta)} .
\end{equation}
Two readers that miss independently have an OR of 1. The OR of shared false positives is Eq.~\ref{eq:or} applied to the false positives on the reference-negative cases. For the annotator pairs, we also report Scott's $\pi$ of their pooled calls. In the pooled annotator pairs, each observation of a pair contributes half of its weight in each order of the two annotators, so that the pooled OR and $\pi$ do not depend on this order. The same holds within the groups of cases of the difficulty analysis and for the shared false positives. The tables of named annotator pairs use the recorded identities of the annotators. The tests of independence for the annotator pairs and for the generalist models use the one-sided case bootstrap described below. The OR of a pair type in a finding is the median over its pairs. The value of an AI pair type in a set is the median over the findings with at least two pairs of that type. The value of the annotator pairs is the median of their pooled ORs over the findings. A difference between two pair types is formed per finding as the difference between the medians of their log ORs over pairs, in every finding with at least one pair of each type. Its summary is the median of these differences over findings. In the difficulty analysis, the cases were grouped by the number of other annotators who called them. The Mantel-Haenszel OR was pooled over these groups and tested with the same bootstrap of cases. When its numerator or its denominator was 0, 0.5 was added to every cell of each nonempty group. As a numerical control of the estimator, we shuffled the misses of one member of each pair other than the pooled annotator pairs among its reference-positive observations. Under these shuffles, the shared count follows a hypergeometric distribution, from which 1{,}000 draws were taken. On the tables with all expected cell counts of at least 5, the median permuted log OR was within one permutation standard deviation of 0 in every set.

The catch rate measures how many of the first reader's misses the second reader detects. For a first reader $a$ and a second reader $b$, with both sums over the reference-positive observations, it is
\begin{equation}\label{eq:catch}
c_{a \to b} = \frac{\sum_i m_a(i) \bigl(1 - m_b(i)\bigr)}{\sum_i m_a(i)} .
\end{equation}
We pool the two orders of a pair of AI readers in Eq.~\ref{eq:catch}. Each order is weighted by the misses of its first reader. In the bootstrap summaries over pair types, a catch rate with no misses in its denominator is omitted from the median over pairs in that resample. Let $B_1$ and $B_2$ be two types of second reader after the same type of first reader. Let $\mathcal{P}_B(f)$ contain the radiologist-level pairs of type $B$ in finding $f$. Their difference in catch rate on a finding is the difference between the medians of $c_{a \to b}$ over the pairs of the two types. Its summary over findings is
\begin{equation}\label{eq:contrast}
D = \operatorname*{median}_{f} \Bigl[ \operatorname*{median}_{(a,b) \in \mathcal{P}_{B_1}(f)} c_{a \to b} - \operatorname*{median}_{(a,b) \in \mathcal{P}_{B_2}(f)} c_{a \to b} \Bigr] .
\end{equation}
After an AI first reader, Eq.~\ref{eq:contrast} compares an annotator ($B_1$) with an AI reader of another model family ($B_2$). After a human first reader, we compare an AI reader ($B_1$) with a second annotator ($B_2$). An AI second reader after a human first reader was taken as non-inferior in a set when the lower bound of the 95\% CI of the catch-rate difference was above $-0.050$. The pair sensitivity is the share of positive cases called by at least one reader of a pair. The pair FPR is the same share among the negative cases. For double reading, the pair sensitivity and the pair FPR of each pair are compared with those of the annotator pair on the same finding. These differences and the ORs of shared false positives are summarized per pair type as the shared-miss ORs are. We also repeated the pair comparisons in CQ500 and Gleason2019 on the cases eligible for both pair types (Supplementary Note~\ref{snote:common}). We repeated both catch-rate comparisons after omitting each dataset in turn and both NIH sets together, with FDR correction of the comparison after an AI first reader over the six or five retained sets (Supplementary Note~\ref{snote:omission}). Supplementary Notes~\ref{snote:groups} and~\ref{snote:pairing} describe the groups of readers and the pairing rule.

\subsection*{Comparisons repeated with changed readers, references, labels, and cases}

We repeated the comparisons at the sensitivity-matched point. In 10 further analyses, we repeated them without the minimum AUROC and without the combinations of a reader and a set in which the set belongs to the training data of the public model or to the pretraining data of the image encoder of a head. We also repeated them on the $512 \times 512$ pixel images, with the five heads whose encoders accept larger inputs (RAD-DINO, MedSigLIP, SigLIP 2 ViT-L, BioViL-T, and the MedGemma vision encoder). One repeat used the 3{,}000-image VinDr-CXR subset with the four generalist models. Another repeat took the model families of the leaderboard models from their names. The NIH 810-image set and REFLACX were also analyzed with one held-out annotator as the reference. On the CheXpert test set, we also used the three benchmark radiologists of the release as the human readers and its ground truth as the reference. Last, we counted the HEDGE labels as present and analyzed the posteroanterior and the anteroposterior views of the NIH 1{,}962-image set separately. When an analysis changes the reads of the annotators, the AI readers keep the thresholds of the primary analysis.

On VinDr-CXR, the pair types were also compared separately on the cases with small and with large boxes. A reference-positive case has a small box when the largest box drawn by the reference annotator for the finding covers at most the median share of the image. This median is taken over all reads that marked the finding. A pair is included in a comparison only with at least 30 positive cases in it. A further result that equals the result of the primary analysis is counted once, in the primary analysis.

In a further comparison of pair types, we kept only the AI pairs whose two readers were trained on no common dataset, according to the training data documented for each reader (Supplementary Table~\ref{stab:readers}). The training data of a chest radiography head include VinDr-CXR, whose labels it was fitted on. The AI readers of CQ500 and of Gleason2019 were each trained on one shared dataset. So these sets have no such pairs. In another comparison, the reference of every pair counted a case only when all drawn held-out annotators agreed. Three annotators were drawn on the NIH 810-image set and REFLACX, and five on the CheXpert test set. Both comparisons use the radiologist-level subset, the specificity-matched point, and the bootstrap of the primary comparison.

\subsection*{Comparisons with a fixed first reader}
To compare second readers for the same first reader, we defined each unit as one first reader and one finding, using the cases read by every candidate second reader. After an AI first reader, each annotator of a case is scored in turn as the second reader, on a reference that excludes this annotator. Every AI second reader is scored on the same reference reads. After an annotator as the first reader, the references exclude the first reader and the annotator scored as the second reader. An AI second reader is scored on the same references. This comparison needs the identity of every annotator. Since REFLACX does not record these identities, it is included only in the comparison after an AI first reader. A unit needs at least 30 reference-positive cases.

The difference in catch rate is formed within each unit and summarized over second readers, first readers, and findings by all eight combinations of means and medians. The main summary uses medians throughout. We computed these comparisons in the radiologist-level subset and with all readers that output the finding. The 1{,}000 case or patient resamples are shared across units. A resample with an undefined rate is dropped after the whole statistic is formed. We repeated the comparisons with at least 5, 10, or 20 missed cases per unit. Supplementary Note~\ref{snote:pairtypes} describes the comparisons of shared-miss ORs with a fixed first reader. Supplementary Note~\ref{snote:thresholds} and Supplementary Table~\ref{stab:threshold_candidates} describe the comparisons with alternative sensitivity thresholds.

\subsection*{Training factors}

We trained 79 chest radiograph models with controlled training factors. All of them are vision transformers of the small or the base size. The models were trained with five objectives: (i) masked image modeling~\cite{Xie2022SimMIM}, (ii) self-distillation~\cite{Caron2021DINO}, (iii) image-image contrastive learning~\cite{Chen2020SimCLR}, (iv) image-report contrastive learning~\cite{Radford2021CLIP}, and (v) supervision on the labels of 13 findings. Of the 79 models, 35 were trained on a list of MIMIC-CXR training radiographs, 4 on 2 patient-disjoint sets of MIMIC-CXR training patients, 18 on the 31{,}942 training radiographs of a subset of 50{,}000 TAIX-Ray radiographs sampled by patient, with its labels in 3 forms, and 22 on a natural and a race-balanced list of MIMIC-CXR radiographs. On the list of MIMIC-CXR training radiographs, models of each objective were trained at both sizes with seeds 0, 1, and 2 from DINOv3 weights and once at the small size from random weights. The 22 models of the natural and the race-balanced lists were trained with a second training recipe. Its image-report models were trained on the natural reports, on reports scrubbed of demographic words, or on reports with a prepended demographic sentence. Every model read the $224 \times 224$ pixel images through a head on its frozen class token, fitted on VinDr-CXR as the chest radiography heads are.

The controlled vision transformers~\cite{Dosovitskiy2021ViT} were trained with two recipes. The first recipe used AdamW with a learning rate of $10^{-4}$ and a weight decay of 0.05. It trained each model for 20{,}000 optimizer updates, except the two models of the first patient-disjoint set, which were trained for 19{,}950. The learning rate rose linearly for 2{,}000 updates and then decayed by a cosine schedule. Each update accumulated two batches of 256 images, and each contrastive loss used one batch. Gradients were clipped at a norm of 1. The forward and backward passes used bfloat16 precision, while the model weights and the optimizer states used single precision. The training transformations were random resized crops to $224 \times 224$ pixels with an area fraction from 0.7 to 1.0, random horizontal flips, and ImageNet channel normalization.

Masked image modeling zeroed 75\% of the $16 \times 16$ pixel patches before encoding. A two-layer perceptron decoded each patch token, and mean squared error was computed only on the masked patches. Self-distillation used two independently augmented views, a 2{,}048-dimensional output, student and teacher temperatures of 0.1 and 0.04, teacher momentum of 0.996, and centering momentum of 0.9. Its three-layer projection head used linear layers of hidden width 512 and GELU activations, without a normalized bottleneck or a weight-normalized final layer. It used no multi-crop views. Image-image contrastive learning used a 128-dimensional projection and a temperature of 0.2. Its loss used both sets of augmented views, with the other view of the same image as the positive and the remaining views as negatives. Image-report contrastive learning trained both the image encoder and BiomedBERT, projected each to 256 dimensions, and used a temperature of 0.07 and the full text of each report, truncated to 256 tokens. Supervised training used binary cross-entropy, with a finding positive when present, negative when absent or not mentioned, and excluded when uncertain. The TAIX-Ray severity task instead used one softmax per finding with cross-entropy over its grades. The MIMIC-CXR list of the comparison of the five objectives retained images with at least one positive finding and a recorded report path. All five objectives read that same list. The models of the patient-disjoint sets were trained on two disjoint sets of patients, each with half of the patients of the MIMIC-CXR training set and without the filter of the comparison of the five objectives. Each TAIX-Ray label form used the same images as the other forms.

The second recipe trained each model for 50 epochs with AdamW, a learning rate of $10^{-4}$, weight decay of 0.05, and bfloat16 precision. Its natural list contained 180{,}300 images, and its race-balanced list contained 27{,}880. Image-image contrastive learning and supervised training accumulated two batches of 256 images per update. Image-report contrastive learning updated on each batch of 256. The learning rate scheduler advanced once per optimizer update, with a nominal budget of 50 times the number of batches per epoch, linear warmup over its first 10\%, and cosine decay thereafter. The objectives with accumulation completed about half of this schedule. Image-image contrastive learning used a symmetric cross-view loss over a batch-by-batch similarity matrix. The first recipe instead combined both views in one matrix. In the second recipe, image-image contrastive learning used a two-layer projection to 256 dimensions, a temperature of 0.1, random crop areas from 0.2 to 1.0, horizontal flips, and brightness and contrast jitter of strength 0.4 with probability 0.5. The other objectives used crop areas from 0.5 to 1.0 and horizontal flips. All images were resized to $224 \times 224$ pixels and normalized with the ImageNet channel statistics. Image-report contrastive learning trained a Bio\_ClinicalBERT text encoder with 256-dimensional image and text projections, a temperature of 0.07, and the full text of each report, truncated to 256 tokens. The second recipe did not clip gradients.

For every pair of these models, the shared factors are indicators of the same training list, overlapping lists, patient-disjoint lists of one source, the same objective, the same use of reports (including two models trained without reports), the same initialization, the same size, the same seed, and the same recipe. The baseline of the data factors is a pair of a TAIX-Ray model and a MIMIC-CXR model. Let $x_\ell(a,b)$ indicate factor $\ell$ for readers $a$ and $b$, $\beta_\ell$ be its coefficient, $\gamma_f$ be the fixed effect of finding $f$, and $\varepsilon_{ab,f}$ be the residual. The log OR of each pair and finding on VinDr-CXR and on the NIH 810-image set was regressed by ordinary least squares as
\begin{equation}\label{eq:factors}
\log \mathrm{OR}_{ab,f} = \gamma_f + \textstyle\sum_{\ell} \beta_\ell x_\ell(a, b) + \varepsilon_{ab,f} .
\end{equation}
Let $M$ be the number of models. Each coefficient in Eq.~\ref{eq:factors} has a delete-one-model jackknife standard error and a $t$ test with $M - 1$ degrees of freedom. The same regression was also fitted per finding, with an intercept in place of $\gamma_f$. The randomly initialized models use the vision transformer of timm, and the pretrained models use the DINOv3 implementation. So two models with the same initialization also share the implementation of the architecture. In the descriptive comparison, a one-factor pair differs in one factor only.

In the restricted training regressions, we left out the randomly initialized models and then also the models of the second recipe. We kept the same finding effects and jackknife in these fits. Their FDR correction is over the four fits for each factor. In a further regression, we replaced the use of reports by three indicators: (i) both models trained without reports, (ii) only one model trained with reports, and (iii) both models trained with the same reports. Its baseline is a pair of two models trained with different reports. We fitted it in all 79 models and in the 74 and the 52 models of the restricted fits. Its tests used the jackknife over models and 1{,}000 case resamples. Its FDR correction is over these six fits for each factor and each test.

\subsection*{Generalist vision-language models}

MedGemma-1.5-4B, MedGemma-27B~\cite{Sellergren2025MedGemma}, Qwen3.8-27B, and Gemma-4-31B~\cite{google2026gemma4} answered one yes-or-no question per finding on the first 3{,}000 VinDr-CXR training images by image identifier. Each question is ``Is there [finding] in this chest X-ray? Answer with a single word: Yes or No.'' and is sent with the stored $512 \times 512$ pixel image. The score is the probability of Yes renormalized over the Yes and No candidates of the first generated token. The analysis requires that at least 90\% of the questions of every finding have Yes or No among the candidates of that token. Every model met this requirement in every finding. On the other questions, the model abstains. A model with a thinking mode answered with the mode turned off. These four models were thresholded and paired as the other AI readers on the same folds.

We used the stored probabilities of Yes from 38 open-weight vision-language models without new inference (Supplementary Note~\ref{snote:questions}). The 38 models come from the Gemma~\cite{gemmateam2025gemma3,google2026gemma4}, MedGemma~\cite{Sellergren2025MedGemma}, InternVL~\cite{zhu2025internvl3,wang2025internvl35}, Qwen~\cite{bai2025qwen25vl,qwen2025qwen3vl}, Mistral~\cite{liu2026ministral3,mistral2026small4}, Lingshu~\cite{xu2025lingshu}, LLaVA-Med~\cite{llavamed}, and Nemotron families. A model built on another developer's model, such as LLaVA-Med on Mistral-7B, and a separately named series of one developer, such as MedGemma beside Gemma, each form a separate model family. Within each of the 30 question sets, the reference is the label of each question. Every model operates at an FPR of 0.100, set on five folds of the groups listed in Supplementary Table~\ref{stab:qsets}. The same groups are the bootstrap units. As for every AI reader, only models with a mean calibration AUROC of at least 0.750 are included in the pairs.

\subsection*{Statistical analysis}

We computed the mean and standard deviation of catch rates, sensitivities, FPRs, AUROCs, other proportions, and their differences over 1{,}000 bootstrap resamples, with the CI from the 2.5th to the 97.5th percentile. The resampling unit is the image on VinDr-CXR, the patient on the NIH sets and REFLACX, the study on the CheXpert test set, the scan on CQ500, and the core on Gleason2019. The resamples of a set, or of a subset of its cases, were drawn once with seed 0. Permutation tests also used seed 0. Every pair, finding, and reference of the set uses the same resamples. Medians of ORs and of observed-to-expected ratios are taken on the natural logarithmic scale. The $p$ value of a difference of metrics is the share of finite bootstrap estimates whose absolute deviation from the observed difference is at least the absolute observed difference. The tests of positive log ORs and their medians are one-sided. For these tests, the bootstrap distribution is centered at 0. Their $p$ value is the share of the centered bootstrap estimates that are at least the observed estimate. The smallest $p$ value of either bootstrap test is the reciprocal of the number of finite resamples (0.001 when all 1{,}000 are finite). A difference summarized over findings is resampled with the cases. The comparison of one-factor pairs is descriptive. All other tests are two-sided. The $p$ values are corrected for the FDR within families. The test threshold is $p_{\mathrm{FDR}}<0.05$. For ORs, each family contains the tests within one dataset, pair type, and analysis. Each comparison of pair types forms a family across the findings and their summary within a dataset. For the generalist models, each summary is instead corrected over the 26 question sets, since most question sets have one finding. For the comparisons with AI pairs trained on no common dataset and with unanimous references, each summary is corrected over the sets of its comparison. The catch-rate comparison after an AI first reader is corrected over the seven sets. The comparison of AI and annotator groups of three is corrected over the sets with both group types. Further families contain the regression coefficients for each factor, the correlations for each predictor, and the pairing-rule gains over a random partner within each set.

We specified the shared-miss ORs by pair type, the ORs of shared false positives, the difficulty analysis, the training factors, the four generalist models on the VinDr-CXR subset, and the pairing rule in the study protocol before the first analysis of the data. We also specified the further analyses at the sensitivity-matched point, without overlapping training data, on the $512 \times 512$ pixel images, on the VinDr-CXR subset, with one held-out annotator, with HEDGE labels counted as present, by view, and by box size. After a first analysis of the same data, we added the comparisons of catch rates after human and AI first readers and the non-inferiority margin of $-0.050$. We also added the comparisons of reader groups, the minimum AUROC of 0.750, the CheXpert test set, the reader CT-D, the 38 generalist models with stored scores, the held-out reference of the NIH 1{,}962-image set, and the minimum of 30 positive cases for groups. The further analyses of these additions were added with them. After the analyses above, we added the comparisons with a fixed first reader and their minimum miss counts, the matched OR comparisons, and the comparisons on common eligible cases. We also added the restricted training regressions and the regressions with three report indicators, the alternative sensitivity thresholds, and the resampling of cases for the pairing gains, the regression coefficients, and the predictor correlations. The individual and joint dataset-omission summaries were added after these analyses. The comparisons with AI pairs trained on no common dataset and with unanimous references were added after these summaries.

\section*{Data availability}

Every dataset of this study is an existing public release. None of their images or derived records is redistributed here.

\begingroup
\footnotesize
\sloppy
\vspace{0.4em}
\textbf{Chest radiography:}
\begin{itemize}
    \item VinDr-CXR~\cite{Nguyen2022VinDrCXR}, available from PhysioNet under credentialed access: \url{https://physionet.org/content/vindr-cxr/1.0.0/}.
    \item NIH ChestX-ray14~\cite{Wang2017ChestXray8}, the source of the example radiographs in Fig.~\ref{fig:overview} and of the ChestX-Det images, openly available: \url{https://nihcc.app.box.com/v/ChestXray-NIHCC}.
    \item The expert labels of NIH ChestX-ray14 for 1{,}962 images~\cite{majkowska2020chest} and for 810 images~\cite{Nabulsi2021Normal}, available from Google after registration: \url{https://docs.cloud.google.com/healthcare-api/docs/resources/public-datasets/nih-chest}.
    \item REFLACX~\cite{lanfredi2022reflacx}, available from PhysioNet after registration and acceptance of its data use agreement: \url{https://physionet.org/content/reflacx-xray-localization/1.0.0/}.
    \item MIMIC-CXR~\cite{Johnson2019MIMICCXR}, radiographs and reports, available from PhysioNet under credentialed access: \url{https://physionet.org/content/mimic-cxr-jpg/} and \url{https://physionet.org/content/mimic-cxr/}.
    \item CheXpert~\cite{Irvin2019Chexpert}, the test set, available from the Stanford AIMI portal after registration and acceptance of its terms: \url{https://aimi.stanford.edu/}.
    \item The labels and the leaderboard predictions of the CheXpert test set, openly available: \url{https://github.com/rajpurkarlab/cheXpert-test-set-labels}.
    \item TAIX-Ray~\cite{Truhn2026TAIXRay}, openly available: \url{https://huggingface.co/datasets/TLAIM/TAIX-Ray}.
    \item PadChest~\cite{Bustos2020PadChest}, on request: \url{https://bimcv.cipf.es/bimcv-projects/padchest/}.
    \item ChestX-Det~\cite{lian2021chestxdet}, openly available: \url{https://github.com/Deepwise-AILab/ChestX-Det-Dataset}.
\end{itemize}
\vspace{0.4em}
\textbf{CT:}
\begin{itemize}
    \item CQ500~\cite{chilamkurthy2018cq500}, openly available: \url{https://academictorrents.com/details/47e9d8aab761e75fd0a81982fa62bddf3a173831}.
    \item The BHX boxes of CQ500~\cite{reis2020bhx}, openly available from PhysioNet: \url{https://physionet.org/content/bhx-brain-bounding-box/1.1/}.
    \item The RSNA 2019 brain CT hemorrhage challenge data~\cite{flanders2020rsna}, available from RSNA after registration and acceptance of its research use agreement: \url{https://mira.rsna.org/dataset/1}.
    \item BHSD~\cite{wu2023bhsd}, openly available: \url{https://huggingface.co/datasets/Wendy-Fly/BHSD}.
    \item LIDC-IDRI~\cite{armato2011lidc}, openly available: \url{https://www.cancerimagingarchive.net/collection/lidc-idri/}.
\end{itemize}
\vspace{0.4em}
\textbf{Histopathology:}
\begin{itemize}
    \item Gleason2019~\cite{nir2018automatic}, after registration: \url{https://gleason2019.grand-challenge.org/}.
    \item SICAPv2~\cite{SilvaRodriguez2020SICAPv2}, openly available: \url{https://data.mendeley.com/datasets/9xxm58dvs3/2}.
    \item PatchCamelyon~\cite{Veeling2018PCam}, openly available: \url{https://github.com/basveeling/pcam}.
    \item CRC-VAL-HE-7K~\cite{Kather2018NCT}, openly available: \url{https://zenodo.org/records/1214456}.
    \item Camelyon17-WILDS~\cite{koh2021wilds,bandi2019camelyon17}, openly available: \url{https://wilds.stanford.edu/datasets/}.
\end{itemize}
\vspace{0.4em}
\textbf{Mammography:}
\begin{itemize}
    \item VinDr-Mammo~\cite{Nguyen2023VinDrMammo}, available from PhysioNet after registration and acceptance of its data use agreement: \url{https://physionet.org/content/vindr-mammo/1.0.0/}.
    \item CBIS-DDSM~\cite{lee2017cbisddsm}, openly available: \url{https://www.cancerimagingarchive.net/collection/cbis-ddsm/}.
    \item CMMD~\cite{cui2021cmmd}, openly available: \url{https://www.cancerimagingarchive.net/collection/cmmd/}.
\end{itemize}
\vspace{0.4em}
\begin{samepage}
\textbf{Funduscopy:}
\begin{itemize}
    \item DDR~\cite{li2019ddr}, openly available: \url{https://github.com/nkicsl/DDR-dataset}.
    \item APTOS 2019~\cite{Karthik2019APTOS}, after acceptance of the competition rules: \url{https://www.kaggle.com/competitions/aptos2019-blindness-detection}.
    \item Messidor-2~\cite{Decenciere2014Messidor,abramoff2013messidor2}, after registration and acceptance of its terms: \url{https://www.adcis.net/en/third-party/messidor2/}.
    \item IDRiD~\cite{Porwal2018Idrid}, after registration: \url{https://ieee-dataport.org/open-access/indian-diabetic-retinopathy-image-dataset-idrid}.
\end{itemize}
\end{samepage}
\vspace{0.4em}
\textbf{Dermoscopy and clinical photographs of the skin:}
\begin{itemize}
    \item ISIC 2019 and the lesion attributes of the ISIC 2018 challenge~\cite{Tschandl2018HAM10000,Codella2019ISIC,Combalia2019BCN20000,codella2019isic2018}, openly available: \url{https://challenge.isic-archive.com/data/}.
    \item Derm7pt~\cite{kawahara2019derm7pt}, on request: \url{https://derm.cs.sfu.ca/}.
    \item DDI~\cite{Daneshjou2022DDI}, after registration and acceptance of its terms: \url{https://ddi-dataset.github.io/}.
    \item Fitzpatrick17k~\cite{Groh2021Fitzpatrick17k}, openly available: \url{https://github.com/mattgroh/fitzpatrick17k}.
    \item PAD-UFES-20~\cite{pacheco2020padufes}, openly available: \url{https://data.mendeley.com/datasets/zr7vgbcyr2/1}.
\end{itemize}
\vspace{0.4em}
\textbf{Magnetic resonance imaging:}
\begin{itemize}
    \item BraTS 2021, the training data~\cite{baid2021brats}, after registration and acceptance of its terms: \url{https://www.synapse.org/brats2021}.
    \item PI-CAI, the public training and development data~\cite{saha2024picai}, openly available: \url{https://zenodo.org/records/6624726}.
    \item The lesion and gland masks of PI-CAI~\cite{saha2024picai,pooch2025picai,bosma2023picai}, openly available: \url{https://github.com/DIAGNijmegen/picai_labels}.
\end{itemize}
\vspace{0.4em}
\textbf{Ultrasound:}
\begin{itemize}
    \item BUS-BRA~\cite{gomezflores2024busbra}, openly available: \url{https://zenodo.org/records/8231412}.
    \item BUSI~\cite{aldhabyani2020busi}, openly available: \url{https://scholar.cu.edu.eg/?q=afahmy/pages/dataset}.
    \item BrEaST~\cite{pawlowska2024breast}, openly available: \url{https://www.cancerimagingarchive.net/collection/breast-lesions-usg/}.
\end{itemize}
\endgroup

\section*{Code availability}

The analysis code is publicly available at \url{https://github.com/tayebiarasteh/tandem}. The repository does not redistribute the model weights or the underlying datasets. Every pretrained model used in this study has open weights. Some of the released checkpoints require accepting their terms. For the leaderboard models, we used the predictions released with the CheXpert test set labels. Every other model ran on institutional infrastructure, without any cloud service or third-party application programming interface. All models were accessed and all experiments were run between September and November 2026. The pretrained models and the leaderboard predictions are available at the following links:

\begingroup
\footnotesize
\sloppy
\vspace{0.4em}
\begin{samepage}
\textbf{Public chest radiograph models:}
\begin{itemize}
    \item TorchXRayVision models: \url{https://github.com/mlmed/torchxrayvision}.
    \item CheXzero checkpoints: \url{https://github.com/rajpurkarlab/CheXzero}.
    \item CheXpert leaderboard predictions: \url{https://github.com/rajpurkarlab/cheXpert-test-set-labels}.
\end{itemize}
\end{samepage}
\vspace{0.4em}
\textbf{Image encoders of the heads:}
\begin{itemize}
    \item RAD-DINO: \url{https://huggingface.co/microsoft/rad-dino}.
    \item BiomedCLIP (image encoder): \url{https://huggingface.co/microsoft/BiomedCLIP-PubMedBERT_256-vit_base_patch16_224}.
    \item BioViL-T (image encoder): \url{https://huggingface.co/microsoft/BiomedVLP-BioViL-T}.
    \item MedSigLIP (image encoder): \url{https://huggingface.co/google/medsiglip-448}.
    \item MedGemma vision encoder: \url{https://huggingface.co/google/medgemma-1.5-4b-it}.
    \item SigLIP 2 ViT-L (image encoder): \url{https://huggingface.co/google/siglip2-large-patch16-512}.
    \item DINOv3 ViT-B: \url{https://huggingface.co/facebook/dinov3-vitb16-pretrain-lvd1689m}.
    \item DINOv3 ViT-L: \url{https://huggingface.co/facebook/dinov3-vitl16-pretrain-lvd1689m}.
    \item DINOv2 ViT-L: \url{https://huggingface.co/facebook/dinov2-large}.
    \item CLIP ViT-L (image encoder): \url{https://huggingface.co/openai/clip-vit-large-patch14}.
    \item CT-FM: \url{https://huggingface.co/project-lighter/ct_fm_feature_extractor}.
    \item UNI2-h: \url{https://huggingface.co/MahmoodLab/UNI2-h}.
    \item Virchow2: \url{https://huggingface.co/paige-ai/Virchow2}.
    \item CONCH (image encoder): \url{https://huggingface.co/MahmoodLab/CONCH}.
    \item Phikon-v2: \url{https://huggingface.co/owkin/phikon-v2}.
\end{itemize}
\vspace{0.4em}
\textbf{Starting checkpoints of the trained models:}
\begin{itemize}
    \item DenseNet-121 of CT-A: \url{https://huggingface.co/timm/densenet121.tv_in1k}.
    \item ConvNeXt-Tiny of CT-D: \url{https://huggingface.co/timm/convnext_tiny.fb_in22k}.
    \item DINOv3 ViT-S of the controlled models: \url{https://huggingface.co/facebook/dinov3-vits16-pretrain-lvd1689m}.
    \item DINOv3 ViT-B of the controlled models: \url{https://huggingface.co/facebook/dinov3-vitb16-pretrain-lvd1689m}.
\end{itemize}
\vspace{0.4em}
\textbf{Generalist vision-language models, including the four models of the VinDr-CXR subset:}
\begin{itemize}
    \item Qwen3-VL-2B: \url{https://huggingface.co/Qwen/Qwen3-VL-2B-Instruct}.
    \item Qwen3-VL-4B: \url{https://huggingface.co/Qwen/Qwen3-VL-4B-Instruct}.
    \item Qwen3-VL-8B: \url{https://huggingface.co/Qwen/Qwen3-VL-8B-Instruct}.
    \item Qwen3-VL-32B: \url{https://huggingface.co/Qwen/Qwen3-VL-32B-Instruct}.
    \item InternVL3.5-1B: \url{https://huggingface.co/OpenGVLab/InternVL3_5-1B}.
    \item InternVL3.5-2B: \url{https://huggingface.co/OpenGVLab/InternVL3_5-2B}.
    \item InternVL3.5-4B: \url{https://huggingface.co/OpenGVLab/InternVL3_5-4B}.
    \item InternVL3.5-8B: \url{https://huggingface.co/OpenGVLab/InternVL3_5-8B}.
    \item InternVL3.5-14B: \url{https://huggingface.co/OpenGVLab/InternVL3_5-14B}.
    \item Gemma-3-4B: \url{https://huggingface.co/google/gemma-3-4b-it}.
    \item Gemma-3-12B: \url{https://huggingface.co/google/gemma-3-12b-it}.
    \item Gemma-3-27B: \url{https://huggingface.co/google/gemma-3-27b-it}.
    \item Qwen3.5-4B: \url{https://huggingface.co/Qwen/Qwen3.5-4B}.
    \item Qwen3.5-9B: \url{https://huggingface.co/Qwen/Qwen3.5-9B}.
    \item Qwen3.5-27B: \url{https://huggingface.co/Qwen/Qwen3.5-27B}.
    \item Ministral-3-3B: \url{https://huggingface.co/mistralai/Ministral-3-3B-Instruct-2512-BF16}.
    \item Ministral-3-8B: \url{https://huggingface.co/mistralai/Ministral-3-8B-Instruct-2512-BF16}.
    \item Ministral-3-14B: \url{https://huggingface.co/mistralai/Ministral-3-14B-Instruct-2512-BF16}.
    \item InternVL3-1B: \url{https://huggingface.co/OpenGVLab/InternVL3-1B}.
    \item InternVL3-2B: \url{https://huggingface.co/OpenGVLab/InternVL3-2B}.
    \item InternVL3-8B: \url{https://huggingface.co/OpenGVLab/InternVL3-8B}.
    \item InternVL3-14B: \url{https://huggingface.co/OpenGVLab/InternVL3-14B}.
    \item Qwen2.5-VL-7B: \url{https://huggingface.co/Qwen/Qwen2.5-VL-7B-Instruct}.
    \item Qwen3.6-27B: \url{https://huggingface.co/Qwen/Qwen3.6-27B}.
    \item Qwen3.8-27B: \url{https://huggingface.co/Qwen/Qwen3.8-27B}.
    \item Gemma-4-31B: \url{https://huggingface.co/google/gemma-4-31B-it}.
    \item MedGemma-1.5-4B: \url{https://huggingface.co/google/medgemma-1.5-4b-it}.
    \item MedGemma-27B: \url{https://huggingface.co/google/medgemma-27b-it}.
    \item Lingshu-I-8B: \url{https://huggingface.co/lingshu-medical-mllm/Lingshu-I-8B}.
    \item LLaVA-Med-7B: \url{https://huggingface.co/microsoft/llava-med-v1.5-mistral-7b}; public conversion: \url{https://huggingface.co/chaoyinshe/llava-med-v1.5-mistral-7b-hf}.
    \item Qwen3.8-Flash-Next: \url{https://huggingface.co/nvidia/Qwen3.8-Flash-Next-NVFP4}.
    \item Gemma-4-26B: \url{https://huggingface.co/google/gemma-4-26B-A4B-it}.
    \item Gemma-4-E4B: \url{https://huggingface.co/google/gemma-4-E4B-it}.
    \item Mistral-Small-3.2-24B: \url{https://huggingface.co/mistralai/Mistral-Small-3.2-24B-Instruct-2506}.
    \item Mistral-Small-4-119B-A6B: \url{https://huggingface.co/mistralai/Mistral-Small-4-119B-2603-NVFP4}.
    \item Qwen3.6-35B-A3B: \url{https://huggingface.co/Qwen/Qwen3.6-35B-A3B}.
    \item Nemotron-3-Nano-Omni-30B-A3B: \url{https://huggingface.co/nvidia/Nemotron-3-Nano-Omni-30B-A3B-Reasoning-BF16}.
    \item Qwen3.5-122B-A10B: \url{https://huggingface.co/Qwen/Qwen3.5-122B-A10B-FP8}.
\end{itemize}
\endgroup
The model runs used Python~3.11 with PyTorch~2.9, torchvision~0.24, and transformers~5.13. The pretrained models were loaded with timm~1.0, OpenCLIP~3.3, TorchXRayVision~1.0, hi-ml-multimodal~0.2, MONAI~1.6, and Lighter Zoo~0.1. The CT scans were read with pydicom~3.0 and SimpleITK~2.5. The statistics used Python~3.11 with NumPy~2.4, SciPy~1.17, pandas~2.3, scikit-learn~1.4, and PyYAML~6.0. The models on the serving system of our institution ran under vLLM on NVIDIA RTX PRO 6000 graphics processing units and were accessed with the OpenAI Python client~2.26 and httpx~0.28. The other models were trained and run on a single NVIDIA L40S graphics processing unit with 48 GB of memory and Intel Xeon Silver 4310 processors.

\section*{Acknowledgements}

STA is supported by the German Research Foundation (DFG; 585806541), the German Federal Ministry of Research, Technology and Space (ARISTOTLE, 01ZU2602B), and the Excellence Strategy of the German Federal Government, the L\"ander, and RWTH ERS (START\_526-26). SN is supported by the DFG (701010997, 517243167). DT is supported by the German Federal Ministry of Research, Technology and Space (TRANSFORM LIVER, 031L0312C; DECIPHER-M, 01KD2420B), the DFG (515639690), and the European Union (Horizon Europe, ODELIA, GA 101057091; ERC Starting Grant SAGMA, GA 101222556). The funders had no role in the design of the study, in the collection, analysis, and interpretation of the data, in the writing of the manuscript, or in the decision to submit it for publication.

\section*{Author contributions}

The formal and statistical analyses were conducted by STA and DT. The original draft was written by STA. STA developed the code. The experiments were performed by STA. SN and DT provided clinical expertise. STA and DT provided technical expertise. The study was defined by STA. All authors read the manuscript and agreed to the submission of this paper.

\section*{Competing interests}

STA received honoraria for lectures from RWTH International Academy gGmbH, Germany and is on the editorial boards of Communications Medicine and of European Radiology Experimental, and on the trainee editorial board of Radiology: Artificial Intelligence. DT received honoraria for lectures from Bayer, GE, Roche, AstraZeneca, and Philips and holds shares in StratifAI GmbH, Germany, and in Synagen GmbH, Germany. The authors declare no other competing financial or non-financial interests.

\section*{Declaration of AI-assisted tools in writing}

During the preparation of this work, the authors used Claude Opus 5.5 and GPT-6 Astra for language polishing and to search for and check some of the related work and sources. Moreover, Claude Opus 5.5 was used as a coding assistant when writing the source code (Python) for experiments as well as the source code (Python) for drawing the graphical figures. After using these tools, the authors reviewed and edited the content as needed and take full responsibility for the content of the publication.

\bibliographystyle{splncs04}
\bibliography{bibliography}

\clearpage
\setcounter{table}{0}
\setcounter{figure}{0}
\setcounter{equation}{0}
\renewcommand{\tablename}{Supplementary Table}
\renewcommand{\figurename}{Supplementary Fig.}
\floatname{algorithm}{Supplementary Algorithm}
\renewcommand{\thealgorithm}{\arabic{algorithm}}
\renewcommand{\theequation}{S\arabic{equation}}
\renewcommand{\theHequation}{S\arabic{equation}}
\newcounter{snote}\setcounter{snote}{0}

\section*{Supplementary information}

Supplementary Note~\ref{snote:omission} reports the comparisons after omitting each dataset and both NIH sets together. Supplementary Notes~\ref{snote:pairtypes} to~\ref{snote:pairing} report the further comparisons between pair types, the groups of readers, and the pairing rule. Supplementary Note~\ref{snote:datasets} describes the datasets and their approvals. Supplementary Notes~\ref{snote:qsampling} and~\ref{snote:questions} describe the sampling, questions, and scores of the generalist models. Supplementary Notes~\ref{snote:common} and~\ref{snote:thresholds} report the comparisons on common eligible cases and with alternative sensitivity thresholds. Supplementary Fig.~\ref{sfig:operating} presents the shared misses of annotator pairs and the operating points of the artificial intelligence (AI) readers. Supplementary Fig.~\ref{sfig:fixed} presents the comparisons with a fixed first reader. Supplementary Fig.~\ref{sfig:further} contains the further comparisons and the groups of readers. Supplementary Figs.~\ref{sfig:training} and~\ref{sfig:pairing} contain the further training regressions and the pairing rule. A summary of findings appears in Supplementary Table~\ref{stab:summary}. Supplementary Table~\ref{stab:sets} describes the seven datasets with several human readers per case. Supplementary Tables~\ref{stab:findings} and~\ref{stab:levels} list the findings and the levels of the chest radiography readers. Supplementary Table~\ref{stab:miss_support} lists the misses of each first reader in the comparisons with a fixed first reader. Supplementary Table~\ref{stab:confounds} reports the comparisons of pair types with AI pairs trained on no common dataset and with unanimous references. Supplementary Tables~\ref{stab:qsets} and~\ref{stab:readers} list the question sets and training data of the AI readers. Supplementary Table~\ref{stab:threshold_candidates} describes the alternative sensitivity thresholds.

\refstepcounter{snote}
\section*{Supplementary Note \thesnote: Comparisons after omitting a dataset}
\label{snote:omission}

We checked whether omitting a dataset changed which of the remaining sets met the statistical criteria. We repeated the summaries after omitting each of the 7 sets in turn. After an AI first reader, we compared the catch rates of an annotator and an AI reader of another model family. After a human first reader, we compared the catch rates of an AI reader and a second annotator. The differences, reader selections, and confidence intervals within the remaining sets were unchanged. For each omission, we recomputed the Benjamini-Hochberg false discovery rate (FDR) correction of the comparison after an AI first reader over the remaining six sets. We also omitted both NIH annotation sets~\cite{majkowska2020chest,Nabulsi2021Normal} together and recomputed this correction over the remaining five sets. The comparison after a human first reader retained the criterion that the lower confidence bound exceed the non-inferiority margin.

No omission changed the decision of a remaining set under either criterion. After an AI first reader, VinDr-CXR~\cite{Nguyen2022VinDrCXR}, the NIH 1{,}962-image set, and CQ500~\cite{chilamkurthy2018cq500} were significant under every omission that retained them. No other set was significant under any omission. With both NIH sets omitted, all five differences after an AI first reader were positive, and VinDr-CXR and CQ500 were significant. After a human first reader, the CheXpert test set~\cite{Irvin2019Chexpert} and CQ500 met the non-inferiority criterion.

\refstepcounter{snote}
\section*{Supplementary Note \thesnote: Pair types in the further analyses}
\label{snote:pairtypes}

We repeated the comparisons of the shared-miss odds ratio (OR) between pair types in the 10 further analyses, which changed the AI readers, their model families, the reference, the annotators, the labels, or the cases. We also repeated them at the sensitivity-matched point, in the difficulty analysis, and on the VinDr-CXR cases split by box size. In all 30 results that differ from the primary analysis, the OR of an annotator with an AI reader was lower than that of two AI readers of different model families ($p_{\mathrm{FDR}} < 0.05$ in 23 of the 30, Supplementary Fig.~\ref{sfig:further}b). The log OR of two AI readers of the same model family exceeded that of two AI readers of different model families in all 29 results with pairs from one model family ($p_{\mathrm{FDR}} < 0.05$ in 26 of the 29). In these results, two annotators had a significantly higher OR than an annotator with an AI reader only on VinDr-CXR and the NIH 1{,}962-image set, as in the primary analysis. Their OR was significantly lower on the NIH 810-image set with one held-out annotator as the reference (Supplementary Fig.~\ref{sfig:further}c).

In the matched OR comparisons, we fixed the first reader and compared its shared-miss OR with an annotator and with an AI reader on the same cases and reference weights. Each named annotator in the partner role has a separate component. The references of a component exclude its annotator. After an annotator as the first reader, they also exclude the first reader. After an AI first reader, the AI partners are of another model family. A component needs 30 positive cases and at least 1, 5, or 10 misses of the first reader. The log OR is computed within each component before the comparison. We summarized the comparisons by all 16 combinations of means and medians over AI partners, components, first readers, and findings. The same 1{,}000 resamples were used throughout. The tests are two-sided and corrected over the sets for each subset, comparison, minimum, and summary.

In the radiologist-level subset, the log OR after an AI first reader was lower with an annotator than with an AI reader of another model family in all 6 sets with annotator identities ($p_{\mathrm{FDR}} < 0.05$ in 5 of the 6, Supplementary Fig.~\ref{sfig:fixed}e). This difference had the same sign under all 16 combinations of means and medians and with at least 1, 5, or 10 misses of the first reader. After an annotator as the first reader, the log OR was higher with a second annotator than with an AI reader in 5 of the 6 sets ($p_{\mathrm{FDR}} < 0.05$ in 2 of the 6, Supplementary Fig.~\ref{sfig:fixed}d).

\refstepcounter{snote}
\section*{Supplementary Note \thesnote: Groups of readers}
\label{snote:groups}

An annotator group contains the same two or three identified people across cases. Each group is evaluated on the cases read by all of its members, with their reads excluded from the reference. The annotators of REFLACX~\cite{lanfredi2022reflacx} are anonymous. So only AI groups are formed on REFLACX. An AI group contains two or three AI readers of as many different model families, each above the minimum area under the receiver operating characteristic curve (AUROC) in the finding. Each model family is represented by its reader with the highest calibration AUROC in the finding. AI groups of three were formed on the NIH 810-image set, REFLACX, the CheXpert test set, and Gleason2019~\cite{nir2018automatic}. Annotator groups of three were formed on the same sets except REFLACX. In a set, the annotator groups and the AI groups of one size use the same reference. For groups of two, it is the reference of the pairs. For groups of three, it is the majority of five radiologists outside the group on the CheXpert test set and two agreeing annotators outside the group on the other sets.

For a group $G$ with $n$ reference-positive observations, let $m_a(i) = 1$ when member $a$ misses observation $i$ and 0 otherwise. Let $\delta_G = 0.5$ when no observation is missed by every member or a member misses none, and let $\delta_G = 0$ otherwise. Both sums are taken over these observations. The share missed by every member, $S_G$, and the share expected if the members missed independently, $I_G$, are
\begin{equation}\label{eq:systemic}
S_G = \frac{\delta_G + \sum_i \prod_{a \in G} m_a(i)}{n + 2\delta_G} , \qquad I_G = \prod_{a \in G} \frac{\delta_G + \sum_i m_a(i)}{n + 2\delta_G} .
\end{equation}
The correction in Eq.~\ref{eq:systemic} is applied to the full sample and separately within each bootstrap resample. The observed-to-expected ratio $S_G / I_G$ is 1 when the members miss independently. The shares and the log ratio of a type of group are medians over its groups and then over findings. Annotator groups and AI groups are compared on the findings that have groups of both types. For groups of three, we summarize the difference in log ratio between AI and annotator groups as the median over the shared findings. The groups of readers were repeated at the sensitivity-matched point, without the minimum AUROC, and with the model families from the model names.

\begin{figure*}[p]
\centering
\includegraphics[width=\textwidth]{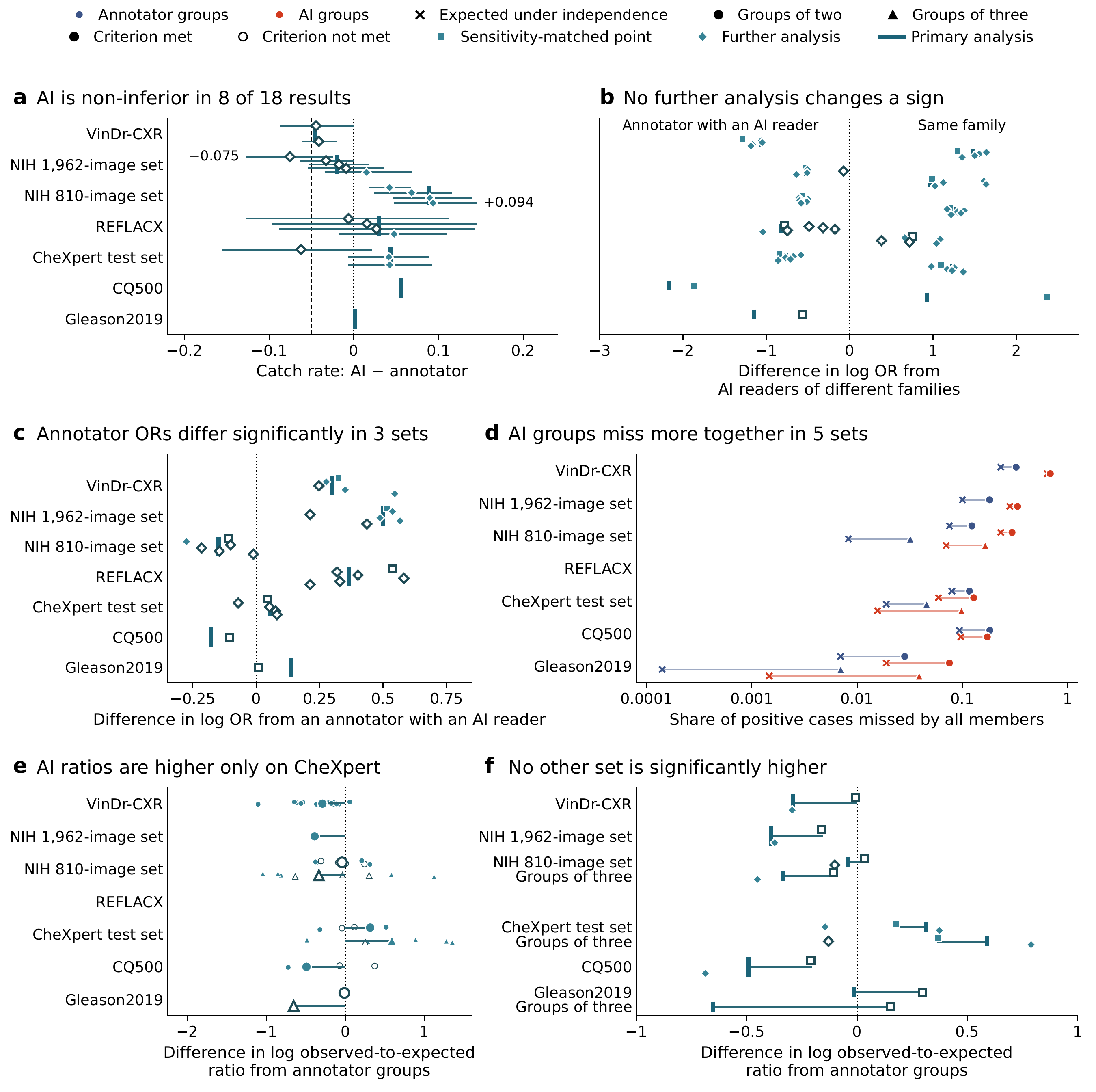}
\caption{Further reader comparisons and groups of readers on 7 sets. Filled markers indicate a lower confidence bound above the margin of $-0.050$ (\textbf{a}) or $p_{\mathrm{FDR}}<0.05$ in two-sided bootstrap tests corrected within set, analysis, and comparison (\textbf{b}, \textbf{c}) or group size (\textbf{e}, \textbf{f}), with groups of three in \textbf{e} corrected across sets. Squares mark sensitivity-matched results, diamonds mark other analyses, and dark bars mark the primary analysis. Results equal to the primary analysis are omitted. Whiskers in \textbf{a} span the 95\% confidence interval over 1{,}000 case or patient resamples. Small markers in \textbf{e} are findings, with stems to their medians. Dotted lines mark 0, and dashes mark the margin. Counts: 18 results (\textbf{a}); 30 and 29 results of 13 analyses (\textbf{b}); 30 results (\textbf{c}); 38 and 15 findings for groups of two and three (\textbf{d}, \textbf{e}); and 18 results (\textbf{f}). \textbf{a}, Catch-rate difference between AI and annotator second readers after a human first reader. \textbf{b}, Difference in log shared-miss OR of each pair type from two AI readers of different model families. \textbf{c}, Difference in log OR of two annotators from an annotator with an AI reader. \textbf{d}, Median share of positive cases missed by every member of a group, beside its expectation under independence, for groups of two (circles) and three (triangles). \textbf{e}, Difference between AI and annotator groups in the log ratio of observed to expected share. \textbf{f}, The same difference in the further analyses, with links from sensitivity-matched results to the primary bars.}
\label{sfig:further}
\end{figure*}

The median share of positive cases missed by every member was higher for the AI groups in 5 of the 6 sets with annotator groups of two and in all 3 sets with annotator groups of three (Supplementary Fig.~\ref{sfig:further}d). The share expected if the members missed independently is the product of their miss rates. It was also higher for the AI groups of two in every set except the CheXpert test set. The observed-to-expected ratio of the two shares was above 1 for both types of group in every set and group size. It was higher for the AI groups only on the CheXpert test set, where the difference in log ratio was $+0.313$ for groups of two ($p_{\mathrm{FDR}} = 0.002$) and $+0.588$ for groups of three ($p_{\mathrm{FDR}} = 0.003$; Supplementary Fig.~\ref{sfig:further}e). For groups of two, it was significantly lower for the AI groups on VinDr-CXR, the NIH 1{,}962-image set, and CQ500. In the further analyses, it was significantly higher for the AI groups again only on the CheXpert test set. At the sensitivity-matched point, it was significantly lower for the AI groups in no set (Supplementary Fig.~\ref{sfig:further}f).

\refstepcounter{snote}
\section*{Supplementary Note \thesnote: Pairing rule}
\label{snote:pairing}

The sensitivity gain of a pair is the difference between its pair sensitivity and the sensitivity of its more sensitive member on all cases. We computed three predictors of shared misses without the labels of the evaluation sets of the pairing rule. The count of shared properties is the number of properties shared by the two readers among their model family, the training data of the public model or of the image encoder of a head, and their training objective. The nearest-neighbor overlap is the mutual nearest-neighbor overlap of their L2-normalized features with 10 nearest neighbors~\cite{Huh2024Platonic} on the first 2{,}500 VinDr-CXR test images. The score correlation is the Spearman correlation of their scores on the same images. The predictors are computed for the findings of the VinDr-CXR test split. A finding without a counterpart there has no predictor. For head computed tomography (CT), the predictors were computed from the scan scores on the 192 BHSD~\cite{wu2023bhsd} scans. The nearest-neighbor overlap is undefined there, since only CT-C has a feature vector per scan. Each predictor was correlated with the log OR by the Spearman correlation over the combinations of an AI pair and a finding. Its standard error is the delete-one-reader jackknife standard error, in which all pairs of one reader are removed at a time. For $M$ readers, its two-sided $p$ value uses a $t$ distribution with $M-1$ degrees of freedom. A correlation has no test when a delete-one-reader estimate is undefined.

The rule uses the predictor with the largest absolute correlation on VinDr-CXR, in the direction of its sign $\sigma$. For a first reader $a$ and a finding $f$, let $\mathcal{L}_{af}$ be the candidate partners, i.e., the AI readers of any model family that are radiologist-level in $f$, $\hat{d}_{ab}$ the predicted dependence of $a$ and $b$, and $g_{ab}$ the sensitivity gain of their pair. The chosen partner $b^{\ast}$ and its gain over a random partner $\Delta g_{af}$, i.e., over the mean gain of the candidates, are
\begin{equation}\label{eq:rule}
b^{\ast}(a, f) = \operatorname*{arg\,min}_{b \in \mathcal{L}_{af}} \sigma \hat{d}_{ab} , \qquad \Delta g_{af} = g_{a b^{\ast}} - \frac{1}{|\mathcal{L}_{af}|} \sum_{b \in \mathcal{L}_{af}} g_{ab} .
\end{equation}
We applied Eq.~\ref{eq:rule} only with at least two candidate partners. The first reader can be at any level. The gains over a random partner of a first reader are averaged over its findings and resampled by finding. The pooled value is the average over all first readers and findings. A first reader with a single finding is not tested. The rule was fitted on VinDr-CXR and applied unchanged to the NIH 810-image set and the CheXpert test set. For the chosen AI pair of a finding, the first reader is the radiologist-level reader with the highest calibration AUROC. The second reader is its partner of another model family, chosen by the rule. On CQ500, where the counts of shared properties tie, the tie is broken by the score correlation. The chosen pair was compared with the annotator pairs on the same finding by its pair sensitivity and its pair false positive rate.

For the pairing gains, we also resampled the cases alone and the cases and the findings together. The predictor, the candidate partners, and the chosen partner were fixed. In the second scheme, the same resample of cases is applied to every sampled finding. The more sensitive member of a pair was either fixed on all cases or chosen again in each resample. The FDR family contains the pooled tests and the tests per first reader within each set, resampling scheme, and choice of the member. We also tested the correlations of the predictors with 1{,}000 case resamples, with the predictors and the readers fixed. These tests were corrected over the sets for each predictor.

Each predictor correlated with the shared-miss log OR of AI pairs on VinDr-CXR, the two NIH sets, and the CheXpert test set (Spearman's $\rho$ from 0.288 to 0.872, $p_{\mathrm{FDR}} \leq 0.006$; Supplementary Fig.~\ref{sfig:pairing}a). By point estimate, the score correlation had the highest $\rho$ on every set except VinDr-CXR, where it had the lowest. On CQ500, the score correlation was not significant ($p_{\mathrm{FDR}} = 0.336$). For its head CT readers, the shared properties reduce to the model family. Their correlation could not be tested by the jackknife. With the cases resampled instead of the readers, all 14 correlations were significant ($p_{\mathrm{FDR}} = 0.001$ for each). On VinDr-CXR, the nearest-neighbor overlap had the strongest correlation. So the rule chose partners by this overlap (Supplementary Fig.~\ref{sfig:pairing}b). On CQ500, over 5 findings, the confidence interval of the difference in pair sensitivity between the chosen AI pair and a pair of annotators included 0 ($-0.010 \pm 0.019$ [$-0.049$, $+0.027$]; Supplementary Fig.~\ref{sfig:pairing}e--g).

\refstepcounter{snote}
\section*{Supplementary Note \thesnote: Datasets}
\label{snote:datasets}

\subsection*{Sets with several human readers per case}

VinDr-CXR~\cite{Nguyen2022VinDrCXR} contains 18{,}000 chest radiographs from Hospital 108 and Hanoi Medical University Hospital in Vietnam, 15{,}000 in its training split and 3{,}000 in its test split. It was approved by the institutional review boards of the two hospitals, which waived individual patient consent. Each training image was read by 3 of 17 radiologists, who drew boxes of 22 local labels and assigned 6 global labels. A read whose only entry is No finding is negative for every finding. The test split has the consensus boxes of five radiologists, without their identities. Its consensus labels are the reference of the VinDr-CXR question set of the generalist models (Supplementary Table~\ref{stab:qsets}). Its first 2{,}500 images, without their labels, are the images of the label-free predictors of the pairing rule. The study uses 16 findings of VinDr-CXR (Supplementary Table~\ref{stab:findings}). The public chest radiograph models output 10 of them, and the heads output all 16.

NIH ChestX-ray14~\cite{Wang2017ChestXray8} contains 112{,}120 frontal chest radiographs with patient identifiers and view positions. The NIH Clinical Center released them after all personally identifiable information had been removed. The first set of expert labels~\cite{majkowska2020chest} is for 1{,}962 test images. Each image was read by 3 of 11 board-certified radiologists, except 22 images with 2 reads. A read labels airspace opacity, pneumothorax, nodule or mass, and fracture as yes, no, or hedge. The release includes the identity of each reader and an adjudicated label. The second set~\cite{Nabulsi2021Normal} is for 810 test images. Each of them was read by 5 radiologists for normal or abnormal and for the 14 findings of the dataset. The 810 images are the posteroanterior views among the 1{,}962. The two sets label images of NIH ChestX-ray14 and add no new patient data. On three images, one radiologist appears twice, and the two reads differ only in airspace opacity. For these images, we retained the radiologist's agreed calls and excluded the airspace opacity call. The readers of each image decided its adjudicated label. Therefore, the adjudicated label is not the reference of any pair that contains one of these readers. On the NIH 810-image set, nodule and mass are one finding.

REFLACX~\cite{lanfredi2022reflacx} contains the reports and certainty labels of 5 radiologists for 109 MIMIC-CXR~\cite{Johnson2019MIMICCXR} radiographs, 59 in its first phase and 50 in its second. Its eye-tracking collection was exempted from approval by the institutional review board of the University of Utah, which required no informed consent. MIMIC-CXR was approved by the institutional review board of Beth Israel Deaconess Medical Center, which waived individual patient consent. A label has a certainty from 0 to 5. A finding counts as called at a certainty of 3 or more, i.e., the level of the agreement analysis of the authors of the dataset. Cardiomegaly, consolidation, atelectasis, pneumothorax, and nodule or mass are labeled on all 109 images. Pleural effusion, pleural thickening, and fibrosis are labeled on the 59 images of the first phase. The release names no radiologist. Therefore, the five reads of an image are exchangeable. REFLACX is not used in the comparisons with a fixed annotator.

The CheXpert test set~\cite{Irvin2019Chexpert} contains 500 studies of 500 patients from Stanford Hospital, with 518 frontal and 150 lateral images. CheXpert was approved by the institutional review board of Stanford Hospital, which waived individual patient consent for the de-identified data. Each study was labeled by 8 board-certified radiologists for the 14 labels of CheXpert. The released ground truth is the majority of five of them. The other three are the benchmark radiologists of the release. The study uses 6 of these labels (Supplementary Table~\ref{stab:findings}). The leaderboard models output all of them except lung opacity.

CQ500~\cite{chilamkurthy2018cq500} contains 491 head CT scans from the Centre for Advanced Research in Imaging, Neurosciences and Genomics in New Delhi, India. The scans were obtained retrospectively and fully anonymized. Therefore, its source study was exempt from approval by an institutional review board. Each scan was read by three radiologists for intracranial hemorrhage, its subtypes, fracture, chronic bleed, mass effect, and midline shift. The AI readers read the 462 scans with a thick soft-tissue series without contrast. The RSNA 2019 labels contain no mass effect and no midline shift. So these findings are used only in the statistics of annotator pairs.

Gleason2019~\cite{nir2018automatic} contains tissue microarray cores of radical prostatectomy specimens, each with the annotation maps of up to six pathologists. The source collection was approved by the Clinical Research Ethics Board of the University of British Columbia. The patients consented to research use of their data, which were de-identified~\cite{Nir2019Comparison}. The study uses the finding Gleason pattern 4 or 5 on the 247 cores with at least one map. Of these cores, 244 have an image. A core has the maps of 1 to 6 pathologists. No pathologist annotated every core.

\subsection*{Training data of the AI readers}

The training release of the RSNA 2019 brain CT hemorrhage challenge~\cite{flanders2020rsna} contains 752{,}803 slices of 21{,}744 head CT studies of 18{,}938 patients. Each slice is labeled for any hemorrhage and for five subtypes. Each contributing institution secured the approval of its institutional review board and its compliance officers. The data were fully de-identified. BHSD~\cite{wu2023bhsd} consists of 192 volumes reconstructed from these data, with masks of the five subtypes. SICAPv2~\cite{SilvaRodriguez2020SICAPv2} contains patches of $512 \times 512$ pixels at 10x magnification from 182 whole-slide images of 155 prostate biopsies of 95 patients. Each patch is labeled non-cancerous or Gleason pattern 3, 4, or 5. The patients of SICAPv2 signed informed consent. The controlled models were trained on MIMIC-CXR and on TAIX-Ray~\cite{Truhn2026TAIXRay}. TAIX-Ray was approved by the ethics committee of the Faculty of Medicine of RWTH Aachen University, which waived individual patient consent.

\subsection*{Sources of the question sets}

The 30 question sets of Supplementary Table~\ref{stab:qsets} were drawn from 27 public datasets. VinDr-Mammo~\cite{Nguyen2023VinDrMammo} was approved by the institutional review boards of Hanoi Medical University Hospital and Hospital 108, which waived individual patient consent. PadChest~\cite{Bustos2020PadChest} was approved by an institutional research committee. ChestX-Det~\cite{lian2021chestxdet} adds annotations to images of NIH ChestX-ray14 and no new patient data. The images of ISIC 2019~\cite{Tschandl2018HAM10000,Codella2019ISIC,Combalia2019BCN20000} come from HAM10000 and BCN20000. HAM10000 was approved by the ethics committees of the Medical University of Vienna and of the University of Queensland. BCN20000 was approved at Hospital Clínic de Barcelona with informed consent. The lesion attributes of the ISIC 2018 challenge~\cite{codella2019isic2018} add no new patient data. DDI~\cite{Daneshjou2022DDI} was approved by the Stanford institutional review board under protocols 36050 and 61146. PAD-UFES-20~\cite{pacheco2020padufes} was approved by the ethics committee of the Federal University of Espírito Santo (500002/478) and by the Brazilian Plataforma Brasil (4.007.097). Its data were collected with patient consent. Fitzpatrick17k~\cite{Groh2021Fitzpatrick17k} and Derm7pt~\cite{kawahara2019derm7pt} take their images from dermatology atlases. For CRC-VAL-HE-7K~\cite{Kather2018NCT}, the ethics committee of Heidelberg University approved the use of the samples of the tissue bank of the National Center for Tumor Diseases, whose patients gave informed consent. Ethics Board II of University Medical Center Mannheim approved the use of the samples of its pathology archive and waived consent. The slides of PatchCamelyon~\cite{Veeling2018PCam,bejnordi2017camelyon16} and of Camelyon17-WILDS~\cite{koh2021wilds,bandi2019camelyon17} were collected with the approval of the local ethics committee of Radboud University Medical Center (2016-2761), which waived informed consent~\cite{litjens2018camelyon}. LIDC-IDRI~\cite{armato2011lidc} was collected with the approval of the local institutional review board of each of its seven institutions. PI-CAI~\cite{saha2024picai} was approved by the review board of each of its centers, which exempted the retrospective use of de-identified data from informed consent. Its expert lesion masks~\cite{saha2024picai,pooch2025picai} and automatic whole-gland masks~\cite{bosma2023picai} add no new patient data. BUS-BRA~\cite{gomezflores2024busbra} was approved by the Research Ethics Committee of the National Institute of Cancer in Rio de Janeiro (protocol 38/2001). For BUSI~\cite{aldhabyani2020busi}, Baheya Hospital in Cairo granted permission to use the images for research. BrEaST~\cite{pawlowska2024breast} was approved by the Bioethics Committee at the Lower Silesian Chamber of Medicine (2/BNR/2022), which waived written informed consent. For CBIS-DDSM~\cite{lee2017cbisddsm}, the developers of the original DDSM obtained the necessary patient consents. The other sources are CMMD~\cite{cui2021cmmd}, BraTS 2021~\cite{baid2021brats}, DDR~\cite{li2019ddr}, APTOS 2019~\cite{Karthik2019APTOS}, IDRiD~\cite{Porwal2018Idrid}, and Messidor-2~\cite{Decenciere2014Messidor,abramoff2013messidor2}. The remaining question sets come from VinDr-CXR, TAIX-Ray, BHSD, and CQ500, which are described above. The questions of BHSD and CQ500 ask about single slices. A positive CQ500 slice contains a box of BHX~\cite{reis2020bhx}, which adds no new patient data.

\refstepcounter{snote}
\section*{Supplementary Note \thesnote: Sampling of the question sets}
\label{snote:qsampling}

The labels of the question sets are those released with their datasets, without a new reading. A group is a patient, a study, a lesion, a slide, or a volume. In a dataset without patient identifiers, each image forms a separate group. The questions of VinDr-CXR, VinDr-Mammo, TAIX-Ray, PatchCamelyon, CBIS-DDSM, and the frontal radiographs of PadChest come from the test splits of these datasets. The questions of DDR come from its validation and test splits. For ISIC 2019, BHSD, LIDC-IDRI, BraTS 2021, BUS-BRA, and the RUMC center of PI-CAI, the sorted identifiers of the groups were shuffled with seed 0 and split into two sets of equal size. The questions come from the first set. Every other set draws from all eligible images of its dataset. The two sets of Camelyon17-WILDS draw from hospitals 1 and 2. The PCNN and ZGT set of PI-CAI draws from these two centers. Only the gradable images of Messidor-2, the dermoscopic images of Derm7pt, and the images of Fitzpatrick17k with a known skin type were used. The dermatologist review of the Fitzpatrick17k release marks some labels as wrong. The images with such labels were left out.

For each finding, the positives and then the negatives were drawn without replacement with seed 0 using the stored sampling labels. Let $n_{+}$ and $n_{-}$ count the eligible positives and negatives that remain within the limit per group, and let $n_{\max}$ be the maximum number of images per class. Each class received $n = \min(n_{\max}, n_{+}, n_{-})$ images. The maximum $n_{\max}$ is 200 in the sets of VinDr-CXR, VinDr-Mammo, DDR, ISIC 2019, PatchCamelyon, CRC-VAL-HE-7K, BHSD, LIDC-IDRI, BraTS 2021, and BUS-BRA, in the RUMC set of PI-CAI, and in the lesion set of BUSI. In these sets, at most two images of each class per finding come from the same group. In the other sets, apart from DDI and Fitzpatrick17k, $n_{\max}$ is 100 and the limit is one image. In BHSD and LIDC-IDRI, up to three positive slices per finding come from the same group. In PatchCamelyon and Camelyon17-WILDS, up to 10 patches per label come from the same slide. The DDI set contains every malignant image of each skin tone group (Fitzpatrick types I--II, III--IV, and V--VI), together with the same number of benign images. The Fitzpatrick17k set contains 100 malignant and 100 benign images in each of these groups. Outside CT and magnetic resonance imaging (MRI), each split of a dataset gave as many negatives as positives had been drawn from it.

In CT and MRI, every question shows one axial slice. A BHSD slice is a positive of a hemorrhage type when it contains voxels of that type. The positive slices of a volume are chosen in decreasing order of mask area, with any two of them at least two slices apart. The negatives are head slices without hemorrhage of any type, taken from volumes without a drawn positive of that type. From each CQ500 scan, the noncontrast series with a soft-tissue kernel and slices of at least 3~mm was used. A CQ500 slice is a positive of a hemorrhage type when it has a hand-drawn BHX box of that type and at least one of the three radiologists read its scan as hemorrhage. Its negatives come from scans that have no box and no reading of hemorrhage by any radiologist. In LIDC-IDRI, the positives are nodules of at least 3~mm with outlines by at least three readers. Each nodule is represented by the slice where its 50\% consensus outline is largest. The negatives come from scans in which no reader marked a nodule of at least 3~mm. The brain tumor questions of BraTS 2021 show fluid-attenuated inversion recovery slices. Such a slice is positive when tumor labels occupy 1\% or more of its brain area. A negative slice has no tumor label and comes from a patient without a drawn positive. The questions on a contrast-enhancing tumor show contrast-enhanced T1-weighted slices. These slices are positive when the enhancing label occupies 0.2\% or more of their brain area and negative when they show necrosis or edema without enhancing tumor. For two slices drawn for both findings, the enhancing tumor question also showed the fluid-attenuated inversion recovery slice. In PI-CAI, each connected region of clinically significant cancer in the expert lesion masks is represented by the T2-weighted slice where its cross-section is largest. The negatives are gland slices of examinations without clinically significant cancer. Each prostate slice is cropped to a square whose side is twice the longer side of the bounding box of the gland. Except for the contrast-enhancing tumor, each CT and MRI set drew as many negatives as positives from every decile of the slices that contain the organ. A decile short of negatives was completed from the nearest decile.

The negatives of VinDr-Mammo come from breasts with a Breast Imaging Reporting and Data System category of 1 and from breasts with a category of 3 to 5 and a different annotated finding. The sets of CBIS-DDSM and CMMD contain no normal mammograms. For a mass, their negatives are images with calcifications and no mass. For calcifications, their negatives are images with a mass and no calcifications. Benign lesions are the negatives of a malignant lesion in BUS-BRA, BrEaST, and the malignant lesion set of BUSI. The negatives of the lesion set of BUSI are its normal images. Referable diabetic retinopathy means grade 2 or higher, with grades 0 and 1 as negatives. In DDR, these questions show only images without lesion masks. A DDR image with lesion masks is positive for a lesion type when its mask of that type is nonempty and negative when that mask is empty. Images of grade 1 without lesion masks are further negatives. For microaneurysms, these further negatives have grade 0 instead. Malignant skin lesions are melanomas, basal cell carcinomas, and squamous cell carcinomas. Actinic keratoses are negative. In ISIC 2019 and PAD-UFES-20, the questions were drawn with actinic keratoses among the positives. Their reference labels follow the source diagnoses. So the malignancy questions of ISIC 2019 have 181 positives and 219 negatives, of which 19 are actinic keratoses. Those of PAD-UFES-20 have 71 positives and 129 negatives, of which 29 are actinic keratoses and the others are nevi and seborrheic keratoses. For each diagnosis of ISIC 2019, the images of every other class are the negatives. The attribute questions of ISIC 2019 show images that have a mask of the attribute from the ISIC 2018 challenge. An image with an empty mask is a negative. For Derm7pt, the images of the other diagnoses are the negatives of a melanoma, and the images without an attribute are the negatives of that attribute. In TAIX-Ray, a positive is positive in the binary label of its finding, and a negative has grade 0 of that finding (on both sides for pleural effusion). An image of ChestX-Det with diffuse nodules was excluded from the negatives of a nodule or mass. The negatives of a tissue class of CRC-VAL-HE-7K are the tiles of every other class except background.

\refstepcounter{snote}
\section*{Supplementary Note \thesnote: Questions of the generalist models}
\label{snote:questions}

Each of the 38 generalist vision-language models answered one question per image and finding of the 30 question sets. The question is ``Is there [finding] in this [image type]? Answer with a single word: Yes or No.'' For MRI, the image types are brain MRI image, contrast-enhanced brain MRI image, and prostate MRI image. The other image types are chest X-ray, mammogram, retinal fundus photograph, dermoscopy image, clinical photograph of the skin, lymph node histopathology image, head CT image, chest CT image, and breast ultrasound image. Mammograms were sent at $1{,}024 \times 1{,}024$ pixels. Every other image was sent at $512 \times 512$ pixels. A colorectal tile is labeled by its dominant tissue. Its question is ``Does this colorectal histopathology image mainly show [finding]? Answer with a single word: Yes or No.''

The findings are ``cardiomegaly'', ``pleural effusion'', ``a lung nodule or mass'', and ``pleural thickening'' in chest radiographs; ``a mass'' and ``suspicious calcifications'' in mammograms; ``hard exudates'', ``retinal hemorrhages'', ``microaneurysms'', ``soft exudates'', and ``referable diabetic retinopathy'' in fundus photographs; ``a melanoma'', ``a basal cell carcinoma'', ``a malignant skin lesion'', ``a pigment network'', ``globules'', ``milia-like cysts'', ``streaks'', and ``dots and globules'' in images of the skin; ``metastatic tumor tissue'', ``tumor epithelium'', ``normal colon mucosa'', ``lymphocytes'', and ``cancer-associated stroma'' in histopathology images; ``intraparenchymal hemorrhage'', ``subdural hemorrhage'', ``subarachnoid hemorrhage'', ``intraventricular hemorrhage'', and ``a lung nodule'' in CT images; ``a brain tumor'', ``a contrast-enhancing tumor'', and ``clinically significant prostate cancer'' in MRI images; and ``a malignant lesion'' and ``a lesion'' in ultrasound images.

Decoding was greedy at temperature 0 with up to 10 new tokens. An answer that could not be parsed was generated again with up to 64 new tokens. At every generated position, the 20 most probable tokens were returned with their log-probabilities. Let $p_{\mathrm{tok}}(w \mid q)$ be the probability of token $w$ at the first generated position for question $q$, with $p_{\mathrm{tok}}(w \mid q) = 0$ for a token outside the 20 returned tokens. Let $\mathcal{T}_{\mathrm{Yes}}$ and $\mathcal{T}_{\mathrm{No}}$ be the sets of the tokens Yes and No in their three capitalizations, with and without a leading space. When neither set contains a returned token, the score $s(q)$ is 0.5. Otherwise, it is
\begin{equation}\label{eq:pyes}
s(q) = \frac{\sum_{w \in \mathcal{T}_{\mathrm{Yes}}} p_{\mathrm{tok}}(w \mid q)}{\sum_{w \in \mathcal{T}_{\mathrm{Yes}}} p_{\mathrm{tok}}(w \mid q) + \sum_{w \in \mathcal{T}_{\mathrm{No}}} p_{\mathrm{tok}}(w \mid q)} .
\end{equation}
The four models evaluated with the human readers use the token renormalization of Eq.~\ref{eq:pyes}, but abstain when both token sets are absent.

\refstepcounter{snote}
\section*{Supplementary Note \thesnote: Comparisons on common eligible cases}
\label{snote:common}

We repeated the pair comparisons on the cases eligible for both the AI pair and the pooled annotator pair. On CQ500, the annotator pairs had 491 scans and the AI pairs had 462. On Gleason2019, the held-out reference was available for the annotator pairs on 241 cores and for the AI pairs on 244 cores with an image. We kept the thresholds and the reader selections of the primary analysis, restricted each pair and its annotator comparator to their common cases, and drew the same 1{,}000 case resamples. The bootstrap means of the differences in pair sensitivity between the AI pairs and the annotator pairs changed by at most 0.011 on CQ500 and 0.001 on Gleason2019. The differences in pair false positive rate changed by at most 0.003 on CQ500 and 0.006 on Gleason2019. For an AI reader after an annotator, the difference in catch rate from a second annotator changed by at most 0.014 on CQ500 and did not change on Gleason2019.

\refstepcounter{snote}
\section*{Supplementary Note \thesnote: Alternative sensitivity thresholds}
\label{snote:thresholds}

\begin{figure*}[p]
\centering
\includegraphics[width=\textwidth]{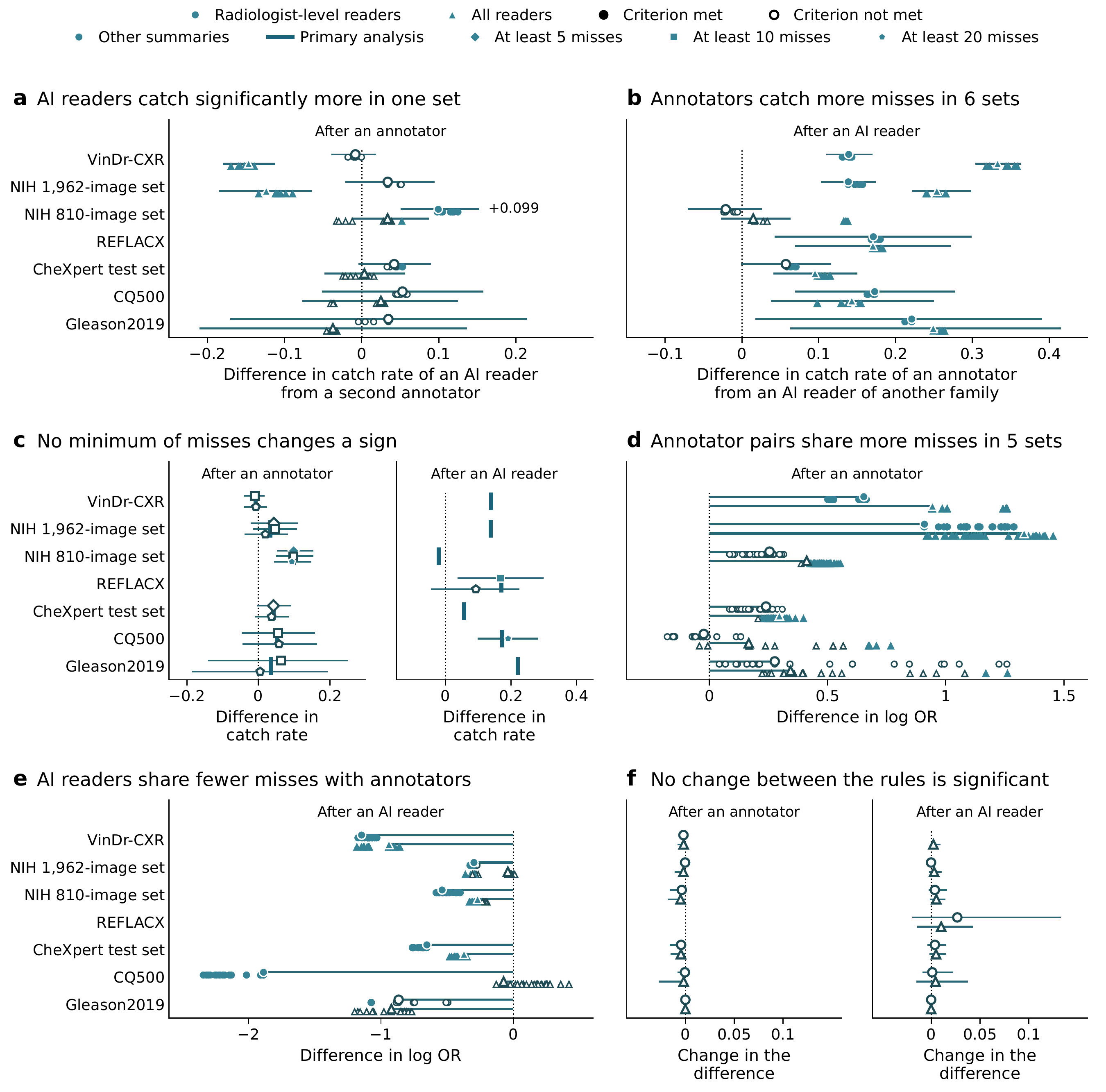}
\caption{Comparisons with a fixed first reader on 7 sets with human pairs. Large markers are medians over partners, first readers, and findings, as bootstrap means (\textbf{a}--\textbf{c}, \textbf{f}) or values (\textbf{d}, \textbf{e}). Whiskers span the 2.5th to 97.5th percentile of finite estimates from 1{,}000 case or patient resamples. Two-sided tests over these resamples use FDR correction over the sets. Filled markers indicate $p_{\mathrm{FDR}}<0.05$. Small markers are the other summaries by means or medians (\textbf{a}, \textbf{b}) and these summaries with at least 1, 5, or 10 misses of the first reader (\textbf{d}, \textbf{e}). Dotted lines mark 0. REFLACX is included only after an AI reader. Counts: 3 to 330 combinations of first reader and finding (\textbf{a}, \textbf{b}, \textbf{f}), 17 results (\textbf{c}), and 18 to 1{,}536 combinations with a named annotator (\textbf{d}, \textbf{e}). \textbf{a}, Difference in catch rate of an AI reader from a second annotator. \textbf{b}, Difference in catch rate of an annotator from an AI reader of another model family. \textbf{c}, Radiologist-level differences with at least 5, 10, or 20 misses per first reader. Results that repeat a drawn result are omitted. \textbf{d}, Matched difference in log OR of a second annotator from an AI reader. \textbf{e}, The same for an annotator from an AI reader of another model family. \textbf{f}, Change of the difference at the sensitivity-matched point with all calibration scores as threshold candidates, without 10 cross-fitted VinDr-CXR heads. A constant change has no test.}
\label{sfig:fixed}
\end{figure*}

We also compared the sensitivity-matched thresholds with an alternative whose candidates are all finite calibration scores (Supplementary Table~\ref{stab:threshold_candidates}). Both rules attain the target sensitivity on the calibration cases. The 10 heads cross-fitted on VinDr-CXR are not included, since their calibration scores come from their inner heads and are not among the stored operating points. The heads that read $512 \times 512$ pixel images are not included either. So 969 combinations of a reader and a finding with a sensitivity-matched threshold remain. The alternative changes 3{,}205 fold thresholds, 12{,}681 calls, and 24 radiologist-level labels, of which none belongs to a combination with an AUROC of at least 0.750 and 30 reference-positive cases. We compared the catch-rate comparisons under the two rules on the same units and resamples, with the level of each reader fixed (Supplementary Fig.~\ref{sfig:fixed}f). No difference between the two rules was significant in the 25 summaries with medians throughout. For a change between the rules, we withheld the interval when both percentile bounds were zero, the mean lay outside them, and at least 95\% of finite resamples were zero. We retained the mean and standard deviation. This rule applied to 14 summaries of individual findings and to no summary over findings.

\clearpage

\begin{figure*}[p]
\centering
\includegraphics[width=\textwidth]{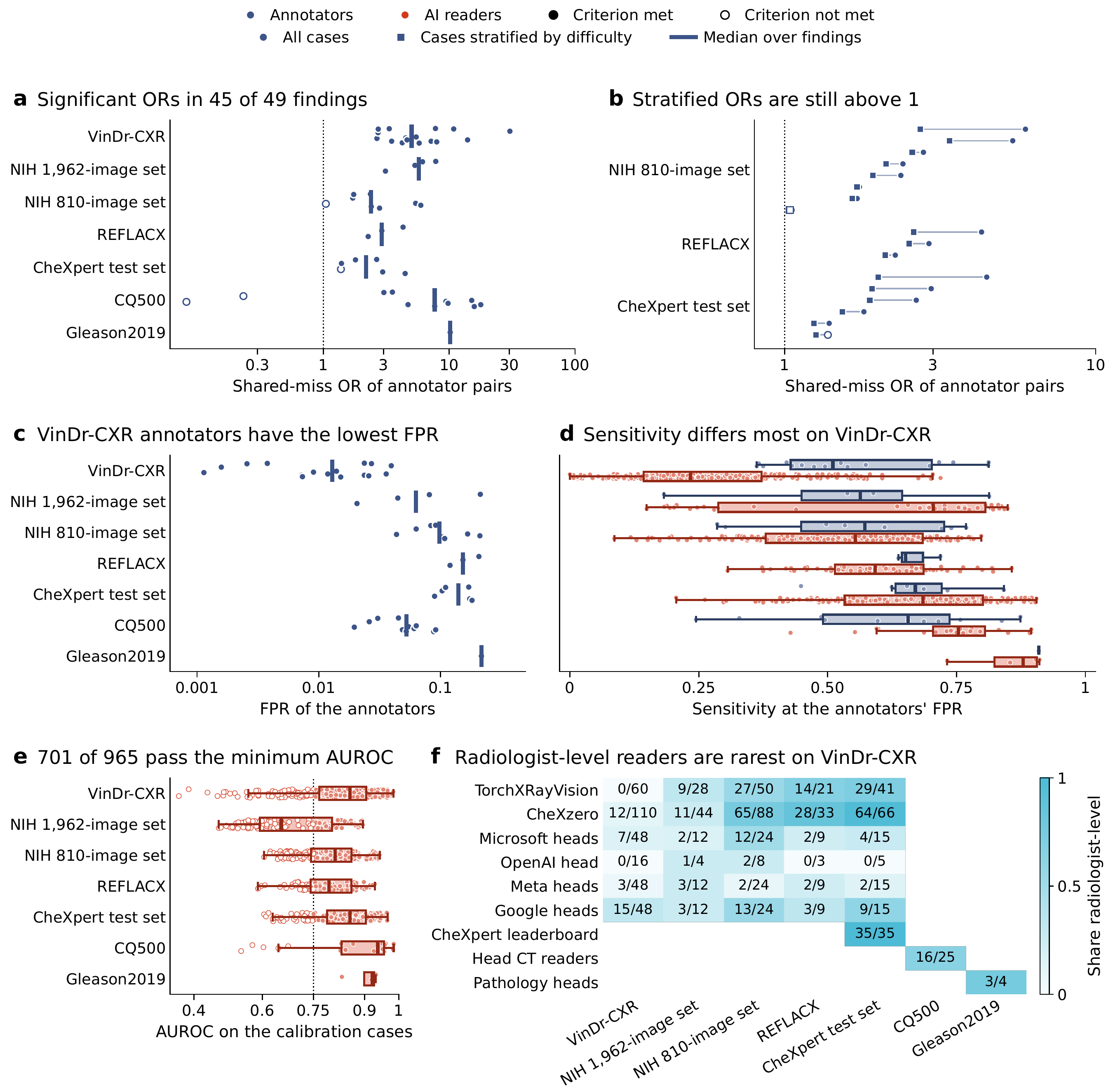}
\caption{Shared misses of annotator pairs and operating points of the artificial intelligence (AI) readers on 7 sets with human pairs~\cite{Nguyen2022VinDrCXR,majkowska2020chest,Nabulsi2021Normal,lanfredi2022reflacx,Irvin2019Chexpert,chilamkurthy2018cq500,nir2018automatic}. The tests (\textbf{a}, \textbf{b}) are one-sided bootstrap tests over 1{,}000 case or patient resamples, with false discovery rate (FDR) correction within each set and analysis. A filled marker indicates $p_{\mathrm{FDR}} < 0.05$ (\textbf{a}, \textbf{b}) or an area under the receiver operating characteristic curve (AUROC) of at least 0.750 (\textbf{e}). Boxes (\textbf{d}, \textbf{e}) span the 25th to 75th percentile, with median lines and whiskers to the most extreme value within 1.5 interquartile ranges. Heavy bars mark medians over findings (\textbf{a}, \textbf{c}). Counts: 49 findings (\textbf{a}, \textbf{c}); 17 findings (\textbf{b}); 49 findings and the 701 combinations of AI reader and finding above the minimum AUROC (\textbf{d}); and 965 combinations (\textbf{e}, \textbf{f}). \textbf{a}, Shared-miss odds ratio (OR) of the annotator pairs per finding, with the dotted line at independence. \textbf{b}, OR before and after stratification by the number of other annotators calling a case positive. \textbf{c}, False positive rate (FPR) of the annotators per finding, i.e., the specificity-matched operating point. \textbf{d}, Sensitivity at that point. \textbf{e}, AUROC of each AI reader on its calibration cases, with the dotted line at the minimum of 0.750. \textbf{f}, Radiologist-level combinations of reader and finding per reader group (Table~\ref{tab:panel}) and set, with their share as the cell color. An AI reader is radiologist-level when its FPR at the annotators' sensitivity is at most twice their FPR. CT, computed tomography.}
\label{sfig:operating}
\end{figure*}

\clearpage

\clearpage

\clearpage

\begin{figure*}[p]
\centering
\includegraphics[width=\textwidth]{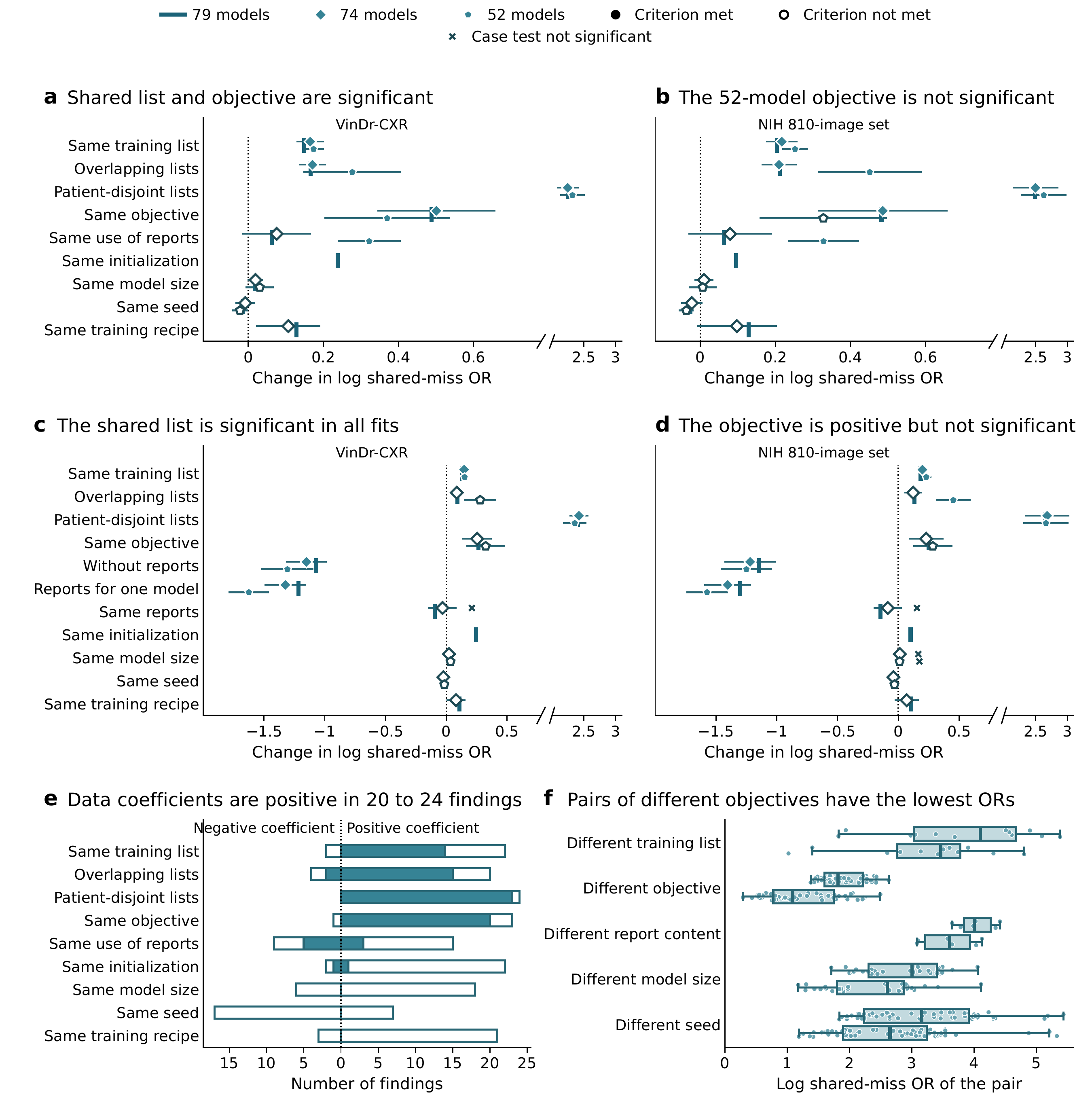}
\caption{Further training regressions in the 79 chest radiograph models. Markers in \textbf{a}--\textbf{d} are coefficients for the log shared-miss OR, with whiskers of one delete-one-model jackknife standard error on each side. Dark ticks mark the fits of all 79 models in Fig.~\ref{fig:cause}a (\textbf{a}, \textbf{b}) and Fig.~\ref{fig:cause}b (\textbf{c}, \textbf{d}). Filled markers and bars indicate $p_{\mathrm{FDR}}<0.05$ in two-sided $t$ tests with FDR correction over the fits of a factor. Crosses mark $p_{\mathrm{FDR}} \geq 0.05$ in two-sided tests over 1{,}000 case resamples with the models fixed (\textbf{c}, \textbf{d}). Factors without a marker are not estimable in that fit. Patient-disjoint coefficients are drawn after an axis break. Dotted lines mark 0. Boxes (\textbf{f}) span the 25th to 75th percentile of pairs, with median lines and whiskers to the most extreme pair within 1.5 interquartile ranges. Counts: 74 and 52 models (\textbf{a}--\textbf{d}), 24 findings (\textbf{e}), and 157 one-factor pairs per set (\textbf{f}). \textbf{a}, VinDr-CXR fits without the 5 randomly initialized models and without the second recipe. \textbf{b}, The same on the NIH 810-image set. \textbf{c}, The fits of 74 and 52 models on VinDr-CXR with three indicators for the use of reports. \textbf{d}, The same on the NIH 810-image set. \textbf{e}, Findings with a negative or positive coefficient in the regressions per finding. \textbf{f}, Median log OR over findings of the pairs that differ in one training factor, with the upper box for VinDr-CXR and the lower box for the NIH 810-image set.}
\label{sfig:training}
\end{figure*}

\clearpage

\begin{figure*}[p]
\centering
\includegraphics[width=\textwidth]{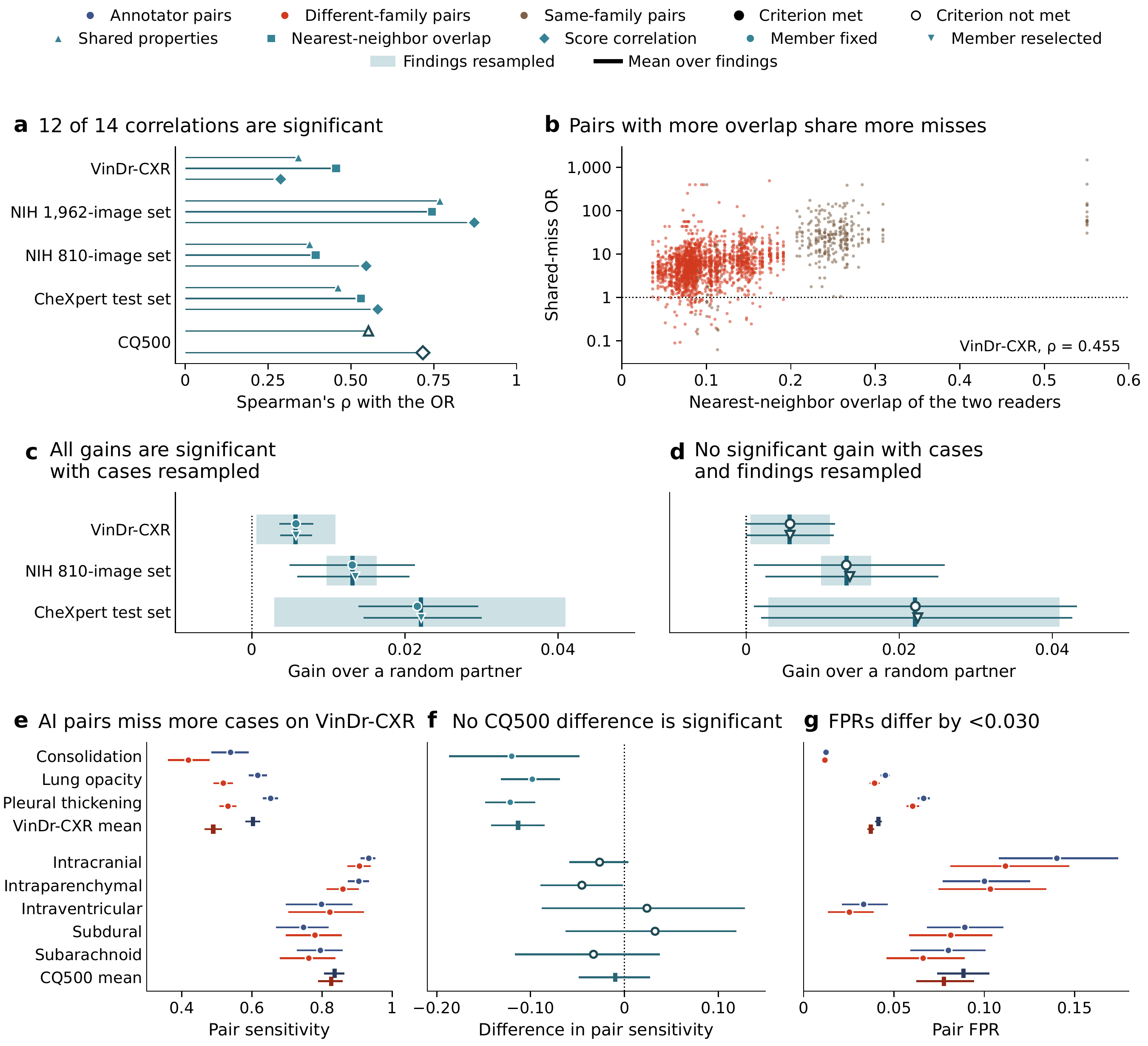}
\caption{Pairing rule on 5 sets. Filled markers indicate $p_{\mathrm{FDR}}<0.05$ in two-sided tests, with $t$ statistics of the delete-one-reader jackknife and FDR correction by predictor (\textbf{a}) or with 1{,}000 bootstrap resamples and FDR correction within each set, scheme, and member rule (\textbf{c}, \textbf{d}) or within set and comparison (\textbf{f}). Points in \textbf{c}--\textbf{g} are bootstrap means. Their whiskers span the 95\% confidence interval over 1{,}000 resamples. Shaded bands and dark bars (\textbf{c}, \textbf{d}) are the interval and the mean with the findings resampled. Counts: 14 correlations over 30 to 2{,}241 combinations of AI pair and finding (\textbf{a}); 2{,}129 combinations (\textbf{b}); 100 to 129 combinations of first reader and finding (\textbf{c}, \textbf{d}); and 3 VinDr-CXR and 5 CQ500 findings, with their set means (\textbf{e}--\textbf{g}). \textbf{a}, Spearman's $\rho$ of each predictor with the shared-miss OR. Shared properties are the model family, training data, and objective. \textbf{b}, Nearest-neighbor overlap~\cite{Huh2024Platonic} and shared-miss OR on VinDr-CXR. \textbf{c}, Pooled gain over a random partner, i.e., the difference between the sensitivity gain of the chosen partner and the mean gain of all candidates, with the cases resampled. The more sensitive member is fixed or chosen again per resample. \textbf{d}, The same with the cases and the findings resampled together. \textbf{e}, Pair sensitivity of the chosen AI pair and of an annotator pair. \textbf{f}, Difference in pair sensitivity between the two pairs. \textbf{g}, Pair FPR of the two pairs. CQ500 rows are hemorrhage types.}
\label{sfig:pairing}
\end{figure*}

\clearpage

\begingroup
\makeatletter
\setlength{\@fptop}{0pt}
\makeatother
\begin{table}[t]
\centering
\caption{Summary of the findings, grouped by the two additions of the study and the analyses that support them. AI, artificial intelligence; AUROC, area under the receiver operating characteristic curve; FDR, false discovery rate; FPR, false positive rate; OR, odds ratio.}
\label{stab:summary}
{\scriptsize
\hyphenpenalty=10000\exhyphenpenalty=10000
\setlength{\tabcolsep}{3pt}
\begin{tabularx}{\textwidth}{@{}>{\hsize=0.59\hsize\linewidth=\hsize\raggedright\arraybackslash}X>{\hsize=0.90\hsize\linewidth=\hsize\raggedright\arraybackslash}X>{\hsize=1.53\hsize\linewidth=\hsize\raggedright\arraybackslash}X>{\hsize=0.98\hsize\linewidth=\hsize\raggedright\arraybackslash}X@{}}
\toprule
\textbf{Analysis} & \textbf{Comparison} & \textbf{Values} & \textbf{Interpretation} \\
\midrule
\multicolumn{4}{@{}l}{\textbf{Human and AI second readers, with radiologist-level AI readers at the specificity-matched point}} \\
After a human & AI reader and second annotator after an annotator & From $-0.046$ to $+0.089$ and non-inferior in 3 sets. With each annotator fixed, significantly higher only on the NIH 810-image set & An AI second reader catches nearly as many of an annotator's misses as a second annotator. \\
After AI & Annotator and AI reader of another model family after an AI reader & Positive in 6 of the 7 sets and significant in 3 (from $+0.124$ to $+0.167$). With each AI reader fixed, significant in 5 sets & In most sets, an annotator catches more of an AI reader's misses than a second AI reader does. \\
Same model family & AI reader of the same model family after an AI reader & Lowest catch rate in all 6 sets with pairs from one model family & After an AI reader, a second AI reader of the same model family catches the fewest misses. \\
Pair types & Annotator with an AI reader and two AI readers of different model families & Lower OR for the annotator with an AI reader in all 7 sets (significantly in 6) and in every result of the further analyses, also with each first reader fixed & AI readers have a higher shared-miss OR with each other than with annotators. \\
Model family & Two AI readers of the same and of different model families & Higher OR for the same model family in all 6 sets and in every further result with pairs from one model family & Two AI readers of the same model family share more misses than two AI readers of different model families. \\
Double reading & Pairs with an AI reader and annotator pairs on the same finding & Median difference in pair sensitivity between an annotator with an AI reader and two annotators from $-0.024$ to $+0.061$. Lower pair sensitivity for different-family AI pairs in 6 of the 7 sets. Higher OR of shared false positives and lower pair FPR for both AI pair types in every set with such pairs & An annotator with an AI reader detects about as many positive cases as two annotators. Two AI readers detect fewer in most sets. \\
\midrule
\multicolumn{4}{@{}l}{\textbf{Training data and model families}} \\
Training factors & Shared factors of the pairs of 79 controlled models & Shared list of images $+0.148$ and shared objective $+0.488$ on VinDr-CXR. The list is significant in every pooled fit. The objective is significant in 5 of the 6 fits with one report indicator and in none with three & Two chest radiograph models trained on images from one source share more misses. \\
Generalist models & Pairs among the 38 models from the same and from different model families & Higher OR for the same model family in 25 of the 26 question sets (significantly in 17) & Two generalist models of one model family share more misses than two models of different model families. \\
\midrule
\multicolumn{4}{@{}l}{\textbf{Supporting analyses}} \\
Annotator pairs & Two annotators & OR above 1 in 47 of the 49 findings, with $p_{\mathrm{FDR}} < 0.05$ in 45 & In most findings, annotators miss the same cases more often than independent readers. \\
Difficulty & OR before and after stratifying by the calls of the other annotators & Lower after stratifying in all 17 findings and above 1 in every finding & Annotators still miss the same cases more often than independent readers. \\
Operating points & AI readers above the minimum AUROC and annotators at the FPR of the annotators & Median sensitivity of 0.234 for the AI readers and 0.510 for the annotators on VinDr-CXR & On VinDr-CXR, where the annotators make the fewest false positives, the AI readers are less sensitive than the annotators. \\
Groups & AI groups and annotator groups of three readers & Share missed by all three members higher for AI groups in all 3 sets with annotator groups of three & Cases missed by all three readers are more common in AI groups. \\
Pairing rule & Partner with the lowest nearest-neighbor overlap and a random partner & Mean gain over first readers and findings from $+0.006$ to $+0.022$, significant on the NIH 810-image set with findings resampled & Choosing the second AI reader by its predicted dependence adds little sensitivity. \\
Chosen AI pair & Chosen AI pair and an annotator pair & Difference in pair sensitivity of $-0.113$ on VinDr-CXR & On VinDr-CXR, the chosen AI pair detects fewer positive cases than an annotator pair. \\
\bottomrule
\end{tabularx}
}
\end{table}

\clearpage

\begin{table}[t]
\centering
\caption{The 7 public datasets with several human readers per case. Rows are grouped by imaging modality. Country is the country of the source hospitals. The human readers are the annotators of each dataset, radiologists in chest radiography and head computed tomography (CT) and pathologists on Gleason2019. The Readers per case column lists the number of annotators of a case and, where the set has more, their total. The reference of a pair is held out of the pair. It is the third annotator of a case or the majority of three or five annotators outside the pair. On Gleason2019, a draw of two held-out pathologists counts only when the two pathologists agree. The Findings column counts findings with at least 30 cases positive by the reference. The 810 images of the second NIH set are the posteroanterior views among the 1{,}962.}
\label{stab:sets}
{\scriptsize
\setlength{\tabcolsep}{4pt}
\begin{tabular*}{\textwidth}{@{\extracolsep{\fill}}lllllrr@{}}
\toprule
\textbf{Dataset} & \textbf{Country} & \textbf{Cases} & \begin{tabular}[b]{@{}l@{}}\textbf{Readers}\\\textbf{per case}\end{tabular} & \begin{tabular}[b]{@{}l@{}}\textbf{Reference}\\\textbf{of a pair}\end{tabular} & \textbf{Findings} & \begin{tabular}[b]{@{}r@{}}\textbf{AI}\\\textbf{readers}\end{tabular} \\
\midrule
\multicolumn{7}{@{}l}{\textbf{Chest radiography}} \\
VinDr-CXR & Vietnam & 15{,}000 images & 3 of 17 & Third annotator & 16 & 29 \\
NIH 1{,}962-image set & United States & 1{,}962 images & 3 of 11 & Third annotator & 4 & 29 \\
NIH 810-image set & United States & 810 images & 5 & Majority of three & 8 & 29 \\
REFLACX & United States & 109 images & 5 & Majority of three & 3 & 29 \\
CheXpert test set & United States & 500 studies & 8 & Majority of five & 6 & 36 \\
\midrule
\multicolumn{7}{@{}l}{\textbf{Head CT}} \\
CQ500 & India & 491 scans & 3 & Third annotator & 11 & 5 \\
\midrule
\multicolumn{7}{@{}l}{\textbf{Prostate pathology}} \\
Gleason2019 & Canada & 247 cores & 1 to 6 of 6 & Majority of three & 1 & 4 \\
\bottomrule
\end{tabular*}
}
\end{table}

\clearpage

\begin{table}[t]
\centering
\caption{Findings of the 7 sets with human pairs. Majority-positive cases were called positive by more than half of their annotators. Reference-positive cases are the distinct cases positive by the reference of an annotator pair. The 7 findings with fewer than 30 reference-positive cases are not listed. They are pulmonary fibrosis on the NIH 810-image set; nodule or mass, pleural effusion, pleural thickening, pneumothorax, and pulmonary fibrosis on REFLACX; and epidural hemorrhage on CQ500. Scott's $\pi$ is the agreement of the annotator pairs. The AI readers are counted when they output the finding, when their calibration AUROC is at least 0.750, and when they are radiologist-level in it. A dash marks a finding without AI readers.}
\label{stab:findings}
{\scriptsize
\hyphenpenalty=10000\exhyphenpenalty=10000
\setlength{\tabcolsep}{4pt}
\renewcommand{\arraystretch}{0.92}
\begin{tabular*}{\textwidth}{@{\extracolsep{\fill}}>{\raggedright\arraybackslash}p{3.3cm}rrrrrr@{}}
\toprule
\begin{tabular}[b]{@{}l@{}}\textbf{Finding}\end{tabular} & \begin{tabular}[b]{@{}r@{}}\textbf{Majority-}\\\textbf{positive}\end{tabular} & \begin{tabular}[b]{@{}r@{}}\textbf{Reference-}\\\textbf{positive}\end{tabular} & \begin{tabular}[b]{@{}r@{}}\textbf{Scott's}\\\textbf{\boldmath$\pi$}\end{tabular} & \begin{tabular}[b]{@{}r@{}}\textbf{AI}\\\textbf{readers}\end{tabular} & \begin{tabular}[b]{@{}r@{}}\textbf{AUROC}\\\textbf{\boldmath$\geq$0.750}\end{tabular} & \begin{tabular}[b]{@{}r@{}}\textbf{Radiologist-}\\\textbf{level}\end{tabular} \\
\midrule
\multicolumn{7}{@{}l}{\textbf{VinDr-CXR}} \\
Cardiomegaly & 1{,}817 & 2{,}316 & 0.787 & 28 & 26 & 1 \\
Pleural effusion & 634 & 1{,}038 & 0.702 & 28 & 26 & 2 \\
Consolidation & 121 & 353 & 0.355 & 28 & 26 & 6 \\
Atelectasis & 62 & 187 & 0.363 & 28 & 11 & 1 \\
Pneumothorax & 58 & 96 & 0.743 & 28 & 22 & 0 \\
Nodule or mass & 409 & 841 & 0.524 & 28 & 13 & 0 \\
Lung opacity & 547 & 1{,}331 & 0.404 & 27 & 25 & 17 \\
Pleural thickening & 882 & 2{,}010 & 0.456 & 25 & 18 & 5 \\
Infiltration & 245 & 613 & 0.438 & 25 & 21 & 2 \\
Pulmonary fibrosis & 1{,}017 & 1{,}621 & 0.674 & 25 & 14 & 0 \\
Aortic enlargement & 2{,}346 & 3{,}098 & 0.776 & 10 & 10 & 1 \\
Calcification & 177 & 458 & 0.411 & 10 & 10 & 0 \\
Interstitial lung disease & 152 & 397 & 0.467 & 10 & 10 & 0 \\
Other lesion & 362 & 1{,}154 & 0.351 & 10 & 10 & 2 \\
Rib fracture & 41 & 90 & 0.525 & 10 & 9 & 0 \\
Mediastinal shift & 85 & 150 & 0.572 & 10 & 10 & 0 \\
\midrule
\multicolumn{7}{@{}l}{\textbf{NIH 1{,}962-image set}} \\
Airspace opacity & 1{,}069 & 1{,}308 & 0.601 & 29 & 28 & 28 \\
Pneumothorax & 165 & 319 & 0.544 & 28 & 12 & 0 \\
Nodule or mass & 233 & 519 & 0.458 & 28 & 1 & 1 \\
Fracture & 20 & 120 & 0.161 & 27 & 0 & 0 \\
\midrule
\multicolumn{7}{@{}l}{\textbf{NIH 810-image set}} \\
Cardiomegaly & 41 & 87 & 0.328 & 28 & 26 & 21 \\
Pleural effusion & 202 & 268 & 0.574 & 28 & 28 & 19 \\
Consolidation & 151 & 279 & 0.276 & 28 & 27 & 27 \\
Atelectasis & 261 & 391 & 0.313 & 28 & 20 & 20 \\
Pneumothorax & 125 & 149 & 0.655 & 28 & 20 & 0 \\
Nodule or mass & 168 & 232 & 0.537 & 28 & 4 & 0 \\
Pleural thickening & 39 & 131 & 0.168 & 25 & 13 & 13 \\
Infiltration & 31 & 96 & 0.151 & 25 & 21 & 21 \\
\midrule
\multicolumn{7}{@{}l}{\textbf{REFLACX}} \\
Atelectasis & 34 & 52 & 0.315 & 28 & 10 & 10 \\
Cardiomegaly & 29 & 40 & 0.556 & 28 & 24 & 14 \\
Consolidation & 28 & 42 & 0.425 & 28 & 25 & 25 \\
\midrule
\multicolumn{7}{@{}l}{\textbf{CheXpert test set}} \\
Atelectasis & 152 & 236 & 0.420 & 35 & 21 & 21 \\
Cardiomegaly & 126 & 212 & 0.323 & 35 & 26 & 26 \\
Consolidation & 19 & 67 & 0.245 & 35 & 32 & 31 \\
Edema & 68 & 127 & 0.415 & 25 & 24 & 23 \\
Pleural effusion & 99 & 154 & 0.525 & 35 & 31 & 25 \\
Lung opacity & 247 & 303 & 0.587 & 27 & 23 & 17 \\
\midrule
\multicolumn{7}{@{}l}{\textbf{CQ500}} \\
Intracranial hemorrhage & 205 & 246 & 0.783 & 5 & 4 & 3 \\
Intraparenchymal hemorrhage & 134 & 173 & 0.775 & 5 & 4 & 3 \\
Intraventricular hemorrhage & 28 & 47 & 0.696 & 5 & 4 & 3 \\
Subdural hemorrhage & 53 & 97 & 0.542 & 5 & 4 & 4 \\
Subarachnoid hemorrhage & 60 & 100 & 0.638 & 5 & 4 & 3 \\
Chronic bleed & 19 & 44 & 0.298 & -- & -- & -- \\
Fracture & 39 & 84 & 0.437 & -- & -- & -- \\
Calvarial fracture & 34 & 74 & 0.451 & -- & -- & -- \\
Other fracture & 12 & 37 & 0.219 & -- & -- & -- \\
Mass effect & 127 & 180 & 0.670 & -- & -- & -- \\
Midline shift & 65 & 116 & 0.595 & -- & -- & -- \\
\midrule
\multicolumn{7}{@{}l}{\textbf{Gleason2019}} \\
Gleason pattern 4 or 5 & 167 & 183 & 0.612 & 4 & 4 & 3 \\
\bottomrule
\end{tabular*}
}
\end{table}

\clearpage

\begin{table}[t]
\centering
\caption{AI readers of the 5 chest radiography sets, except the 7 leaderboard readers of the CheXpert test set. Each cell is the median of the calibration AUROC of the reader over the analyzed findings among its outputs. The analyzed findings are those with at least 30 reference-positive cases. The numbers in parentheses are the counts of the findings in which the reader is radiologist-level and in which its calibration AUROC, i.e., the mean AUROC over the calibration folds, is at least 0.750. A dash marks a set in which the reader outputs no analyzed finding.}
\label{stab:levels}
{\scriptsize
\hyphenpenalty=10000\exhyphenpenalty=10000
\setlength{\tabcolsep}{3pt}
\begin{tabular*}{\textwidth}{@{\extracolsep{\fill}}>{\raggedright\arraybackslash}p{3.75cm}rrrrr@{}}
\toprule
\begin{tabular}[b]{@{}l@{}}\textbf{Reader}\end{tabular} & \begin{tabular}[b]{@{}r@{}}\textbf{VinDr-CXR}\end{tabular} & \begin{tabular}[b]{@{}r@{}}\textbf{NIH 1{,}962}\end{tabular} & \begin{tabular}[b]{@{}r@{}}\textbf{NIH 810}\end{tabular} & \begin{tabular}[b]{@{}r@{}}\textbf{REFLACX}\end{tabular} & \begin{tabular}[b]{@{}r@{}}\textbf{CheXpert}\end{tabular} \\
\midrule
\multicolumn{6}{@{}l}{\textbf{TorchXRayVision models~\cite{Cohen2022TorchXRayVision}, by their released weights}} \\
densenet121-res224-all & 0.794 (0/6) & 0.717 (1/2) & 0.828 (6/7) & 0.861 (3/3) & 0.883 (6/6) \\
densenet121-res224-nih & 0.588 (0/0) & 0.644 (1/1) & 0.755 (3/4) & 0.798 (1/2) & 0.734 (1/2) \\
densenet121-res224-rsna & 0.638 (0/0) & 0.821 (1/1) & -- & -- & 0.802 (0/1) \\
densenet121-res224-pc & 0.677 (0/2) & 0.625 (1/1) & 0.806 (5/5) & 0.782 (2/2) & 0.790 (4/5) \\
densenet121-res224-chex & 0.776 (0/5) & 0.677 (1/1) & 0.829 (4/5) & 0.860 (3/3) & 0.847 (6/6) \\
densenet121-res224-mimic\_nb & 0.764 (0/5) & 0.613 (1/1) & 0.806 (2/5) & 0.769 (1/2) & 0.819 (6/6) \\
densenet121-res224-mimic\_ch & 0.758 (0/4) & 0.607 (1/1) & 0.826 (2/4) & 0.783 (2/3) & 0.823 (5/6) \\
resnet50-res512-all & 0.655 (0/1) & 0.797 (2/3) & 0.808 (5/7) & 0.781 (2/3) & 0.751 (1/3) \\
\midrule
\multicolumn{6}{@{}l}{\textbf{CheXzero checkpoints~\cite{Tiu2022CheXzero}, by batch size, learning rate, and training step}} \\
64, $5 \times 10^{-5}$, 16{,}000 & 0.835 (1/7) & 0.662 (1/1) & 0.838 (6/7) & 0.859 (3/3) & 0.893 (6/6) \\
64, $5 \times 10^{-5}$, 18{,}000 & 0.801 (1/6) & 0.677 (1/2) & 0.841 (6/7) & 0.875 (3/3) & 0.897 (6/6) \\
64, $5 \times 10^{-5}$, 22{,}000 & 0.842 (1/6) & 0.667 (1/2) & 0.845 (6/7) & 0.877 (2/2) & 0.899 (6/6) \\
64, $1 \times 10^{-4}$, 16{,}000 & 0.844 (2/7) & 0.685 (1/2) & 0.836 (6/7) & 0.872 (3/3) & 0.890 (6/6) \\
64, $1 \times 10^{-4}$, 17{,}000 & 0.838 (1/8) & 0.676 (1/2) & 0.826 (6/7) & 0.852 (2/2) & 0.893 (6/6) \\
64, $1 \times 10^{-4}$, 35{,}000 & 0.828 (2/7) & 0.721 (1/2) & 0.839 (5/6) & 0.877 (3/3) & 0.893 (6/6) \\
64, $2 \times 10^{-4}$, 23{,}000 & 0.809 (0/6) & 0.680 (1/2) & 0.842 (6/7) & 0.870 (2/2) & 0.891 (5/5) \\
128, $5 \times 10^{-5}$, 22{,}000 & 0.821 (1/7) & 0.668 (1/1) & 0.836 (6/7) & 0.862 (2/2) & 0.880 (6/6) \\
128, $2 \times 10^{-4}$, 8{,}000 & 0.821 (1/7) & 0.671 (1/1) & 0.830 (6/7) & 0.844 (2/2) & 0.892 (5/5) \\
128, $2 \times 10^{-4}$, 15{,}000 & 0.827 (1/9) & 0.664 (1/1) & 0.852 (6/7) & 0.855 (3/3) & 0.869 (6/6) \\
Ensemble of the 10 checkpoints & 0.858 (1/9) & 0.699 (1/2) & 0.858 (6/7) & 0.876 (3/3) & 0.906 (6/6) \\
\midrule
\multicolumn{6}{@{}l}{\textbf{Heads on frozen image encoders}} \\
BiomedCLIP~\cite{zhang2025biomedclip} & 0.871 (2/15) & 0.700 (1/1) & 0.792 (4/5) & 0.768 (1/2) & 0.780 (3/4) \\
BioViL-T~\cite{Bannur2023BiovilT} & 0.888 (1/16) & 0.667 (1/1) & 0.810 (5/6) & 0.742 (1/1) & 0.835 (1/3) \\
RAD-DINO~\cite{PerezGarcia2025RadDino} & 0.933 (4/16) & 0.724 (0/1) & 0.813 (3/6) & 0.704 (0/0) & 0.731 (0/0) \\
CLIP ViT-L~\cite{Radford2021CLIP} & 0.856 (0/16) & 0.594 (1/1) & 0.688 (2/3) & 0.687 (0/0) & 0.659 (0/0) \\
DINOv2 ViT-L~\cite{Oquab2024DINOv2} & 0.859 (0/16) & 0.603 (1/1) & 0.706 (1/3) & 0.789 (1/2) & 0.783 (1/3) \\
DINOv3 ViT-B~\cite{Simeoni2025DINOv3} & 0.872 (2/16) & 0.639 (1/1) & 0.708 (0/2) & 0.742 (0/1) & 0.726 (0/1) \\
DINOv3 ViT-L & 0.873 (1/16) & 0.615 (1/1) & 0.696 (1/3) & 0.800 (1/2) & 0.754 (1/3) \\
MedSigLIP~\cite{Sellergren2025MedGemma} & 0.927 (6/16) & 0.785 (1/2) & 0.869 (6/8) & 0.790 (1/2) & 0.867 (4/4) \\
MedGemma vision encoder & 0.925 (8/16) & 0.770 (1/2) & 0.861 (5/7) & 0.749 (1/1) & 0.855 (4/4) \\
SigLIP 2 ViT-L~\cite{Tschannen2025SigLIP2} & 0.870 (1/16) & 0.623 (1/1) & 0.716 (2/3) & 0.785 (1/2) & 0.693 (1/1) \\
\bottomrule
\end{tabular*}
}
\end{table}

\clearpage

\begin{table}[t]
\centering
\caption{Misses of the first readers in the comparisons with a fixed first reader. A unit is a first reader and a finding on its common reference reads. Radiologist-level is the subset of the primary analysis, and All readers includes every reader that outputs the finding. Misses lists the minimum, the median, and the maximum number of distinct missed cases over the units. Every unit has at least 30 reference-positive cases. Finite is the number of the 1{,}000 case or patient resamples with a defined summary. REFLACX is included only after an AI first reader.}
\label{stab:miss_support}
{\scriptsize
\hyphenpenalty=10000\exhyphenpenalty=10000
\setlength{\tabcolsep}{4pt}
\begin{tabular*}{\textwidth}{@{\extracolsep{\fill}}llrrrr@{}}
\toprule
\textbf{Set} & \textbf{Subset} & \textbf{Units} & \textbf{Findings} & \textbf{Misses (minimum/median/maximum)} & \textbf{Finite} \\
\midrule
\multicolumn{6}{@{}l}{\textbf{After an AI reader}} \\
VinDr-CXR & Radiologist-level & 28 & 3 & 241/918.5/1{,}396 & 1{,}000 \\
VinDr-CXR & All readers & 330 & 16 & 73/635/2{,}020 & 1{,}000 \\
NIH 1{,}962-image set & Radiologist-level & 28 & 1 & 281/379.5/528 & 1{,}000 \\
NIH 1{,}962-image set & All readers & 112 & 4 & 113/295.5/749 & 1{,}000 \\
NIH 810-image set & Radiologist-level & 121 & 6 & 35/91/189 & 1{,}000 \\
NIH 810-image set & All readers & 218 & 8 & 35/102/265 & 1{,}000 \\
REFLACX & Radiologist-level & 49 & 3 & 9/18/28 & 1{,}000 \\
REFLACX & All readers & 84 & 3 & 9/22/39 & 1{,}000 \\
CheXpert test set & Radiologist-level & 143 & 6 & 27/53/138 & 1{,}000 \\
CheXpert test set & All readers & 192 & 6 & 27/63.5/178 & 1{,}000 \\
CQ500 & Radiologist-level & 16 & 5 & 15/38/50 & 1{,}000 \\
CQ500 & All readers & 25 & 5 & 15/41/207 & 1{,}000 \\
Gleason2019 & Radiologist-level & 3 & 1 & 26/26/33 & 1{,}000 \\
Gleason2019 & All readers & 4 & 1 & 26/29.5/56 & 1{,}000 \\
\midrule
\multicolumn{6}{@{}l}{\textbf{After an annotator}} \\
VinDr-CXR & Radiologist-level & 44 & 9 & 6/143.5/1{,}185 & 998 \\
VinDr-CXR & All readers & 76 & 16 & 6/66.5/1{,}185 & 997 \\
NIH 1{,}962-image set & Radiologist-level & 19 & 2 & 1/34/337 & 636 \\
NIH 1{,}962-image set & All readers & 29 & 4 & 1/34/337 & 635 \\
NIH 810-image set & Radiologist-level & 30 & 6 & 3/60/250 & 950 \\
NIH 810-image set & All readers & 40 & 8 & 3/50.5/250 & 950 \\
CheXpert test set & Radiologist-level & 48 & 6 & 4/53/186 & 984 \\
CheXpert test set & All readers & 48 & 6 & 4/53/186 & 984 \\
CQ500 & Radiologist-level & 15 & 5 & 8/31/50 & 1{,}000 \\
CQ500 & All readers & 15 & 5 & 8/31/50 & 1{,}000 \\
Gleason2019 & Radiologist-level & 6 & 1 & 7/15/31 & 998 \\
Gleason2019 & All readers & 6 & 1 & 7/15/31 & 998 \\
\bottomrule
\end{tabular*}
}
\end{table}

\clearpage

\begin{table}[t]
\centering
\caption{Comparisons of the shared-miss OR between pair types with AI pairs trained on no common dataset and with unanimous references. Each value is the median over findings of the difference in median log OR between the first and the second pair type, in the radiologist-level subset at the specificity-matched point. Two AI readers share no training dataset when their documented training data have no dataset in common, with the labels of VinDr-CXR counted for every head. Since the AI readers of CQ500 and of Gleason2019 were each trained on one shared dataset, these sets have no such pairs. A unanimous reference counts a case only when all drawn held-out annotators agree, 3 on the NIH 810-image set and REFLACX and 5 on the CheXpert test set. The $p$ values are from two-sided bootstrap tests with FDR correction over the sets of each comparison.}
\label{stab:confounds}
{\scriptsize
\hyphenpenalty=10000\exhyphenpenalty=10000
\setlength{\tabcolsep}{4pt}
\begin{tabular*}{\textwidth}{@{\extracolsep{\fill}}lrrr@{}}
\toprule
\textbf{Dataset} & \textbf{Findings} & \begin{tabular}[b]{@{}r@{}}\textbf{Difference}\\\textbf{in log OR}\end{tabular} & \textbf{\boldmath$p_{\mathrm{FDR}}$} \\
\midrule
\multicolumn{4}{@{}l}{\textbf{Annotator with an AI reader compared with AI pairs trained on no common dataset}} \\
VinDr-CXR & 2 & $-1.349$ & 0.001 \\
NIH 1{,}962-image set & 1 & $-0.469$ & 0.001 \\
NIH 810-image set & 5 & $-0.679$ & 0.001 \\
REFLACX & 3 & $-0.436$ & 0.278 \\
CheXpert test set & 6 & $-0.666$ & 0.001 \\
\midrule
\multicolumn{4}{@{}l}{\textbf{Annotator with an AI reader compared with different-family AI pairs, unanimous reference}} \\
NIH 810-image set & 6 & $-0.674$ & 0.012 \\
REFLACX & 1 & $-1.812$ & 0.021 \\
CheXpert test set & 5 & $-0.939$ & 0.006 \\
\midrule
\multicolumn{4}{@{}l}{\textbf{Two annotators compared with an annotator with an AI reader, unanimous reference}} \\
NIH 810-image set & 6 & $-0.484$ & 0.185 \\
REFLACX & 1 & $-1.648$ & 0.126 \\
CheXpert test set & 5 & $-0.363$ & 0.185 \\
\midrule
\multicolumn{4}{@{}l}{\textbf{Same-family AI pairs compared with different-family AI pairs, unanimous reference}} \\
NIH 810-image set & 6 & $+1.447$ & 0.003 \\
REFLACX & 1 & $+0.081$ & 0.935 \\
CheXpert test set & 5 & $+1.125$ & 0.012 \\
\bottomrule
\end{tabular*}
}
\end{table}

\clearpage

\begin{table}[t]
\centering
\caption{The 30 question sets of the 38 generalist vision-language models. Groups are the units of calibration and bootstrap resampling. Counts of groups are across findings within each set. Where a source has two sets, their counts follow the order of the questions in the last column. For Camelyon17-WILDS~\cite{koh2021wilds,bandi2019camelyon17}, the counts refer to hospitals 1 and 2. In ISIC 2019~\cite{Tschandl2018HAM10000,Codella2019ISIC,Combalia2019BCN20000}, images without a lesion identifier form separate groups.}
\label{stab:qsets}
{\scriptsize
\setlength{\tabcolsep}{4pt}
\begin{tabularx}{\textwidth}{@{}>{\raggedright\arraybackslash}p{2.5cm}>{\raggedright\arraybackslash}p{2.3cm}c>{\raggedright\arraybackslash}p{2.4cm}>{\raggedright\arraybackslash}X@{}}
\toprule
\textbf{Modality} & \textbf{Source} & \textbf{Sets} & \textbf{Group (count)} & \textbf{Findings (questions)} \\
\midrule
Chest radiography & VinDr-CXR test split & 1 & Image (1{,}065) & Cardiomegaly (400), nodule or mass (352), pleural effusion (222), pleural thickening (338) \\
 & ChestX-Det & 1 & Image (723) & Cardiomegaly (200), nodule or mass (200), pleural effusion (200), pleural thickening (200) \\
 & PadChest & 1 & Patient (757) & Cardiomegaly (200), nodule or mass (200), pleural effusion (200), pleural thickening (200) \\
 & TAIX-Ray & 1 & Patient (392) & Cardiomegaly (200), pleural effusion (200) \\
\midrule
Mammography & VinDr-Mammo & 1 & Study (378) & Calcification (210), mass (400) \\
 & CMMD & 1 & Patient (385) & Calcification (200), mass (200) \\
 & CBIS-DDSM & 1 & Patient (269) & Calcification (200), mass (200) \\
\midrule
Funduscopy & DDR & 1 & Image (1{,}151) & Hard exudates (400), hemorrhages (400), microaneurysms (400), referable diabetic retinopathy (400), soft exudates (256) \\
 & APTOS 2019 & 1 & Image (200) & Referable diabetic retinopathy (200) \\
 & IDRiD & 1 & Image (200) & Referable diabetic retinopathy (200) \\
 & Messidor-2 & 1 & Patient (199) & Referable diabetic retinopathy (200) \\
\midrule
\shortstack[l]{Dermoscopy and\\clinical photographs} & ISIC 2019 & 1 & Lesion or image (1{,}799) & Basal cell carcinoma (400), globules (400), malignant (400), melanoma (400), milia-like cyst (400), pigment network (400) \\
 & Derm7pt & 1 & Case (589) & Dots and globules (200), melanoma (200), pigment network (200), streaks (200) \\
 & PAD-UFES-20 & 1 & Patient (198) & Malignant (200) \\
 & DDI & 1 & Image (342) & Malignant (342) \\
 & Fitzpatrick17k & 1 & Image (600) & Malignant (600) \\
\midrule
Histopathology & CRC-VAL-HE-7K & 1 & Tile (1{,}378) & Cancer stroma (400), lymphocytes (400), normal mucosa (400), tumor epithelium (400) \\
 & PatchCamelyon & 1 & Slide (109) & Metastatic tumor (400) \\
 & Camelyon17-WILDS & 2 & Patient (8 and 9) & Metastatic tumor (200 per hospital set) \\
\midrule
CT & BHSD & 1 & Volume (96) & Intraparenchymal (168), intraventricular (178), subarachnoid (184), and subdural hemorrhage (174) \\
 & CQ500 slices & 1 & Scan (378) & Intraparenchymal (200), intraventricular (78), subarachnoid (200), and subdural hemorrhage (164) \\
 & LIDC-IDRI & 1 & Patient (174) & Lung nodule (268) \\
\midrule
\shortstack[l]{Magnetic resonance\\imaging} & BraTS 2021 & 1 & Subject (473) & Brain tumor (400), enhancing tumor (400) \\
 & PI-CAI & 2 & Patient (217 and 198) & Clinically significant prostate cancer (248 and 200) \\
\midrule
Ultrasound & BUS-BRA & 1 & Patient (320) & Malignant lesion (400) \\
 & BUSI & 2 & Image (266 and 200) & Lesion (266), malignant lesion (200) \\
 & BrEaST & 1 & Case (196) & Malignant lesion (196) \\
\bottomrule
\end{tabularx}
}
\end{table}

\clearpage

\begin{table}[t]
\centering
\caption{Training data of the AI readers of the sets with human pairs. For a chest radiography head, the training data are those of its frozen image encoder. Every chest radiography head was fitted on the 15{,}000 VinDr-CXR training images. A head CT or pathology head is listed with the data of its fit. A reader whose training data include an evaluation set is left out of that set in the analysis without overlapping training data. The leaderboard models read only the CheXpert test set.}
\label{stab:readers}
{\scriptsize
\setlength{\tabcolsep}{4pt}
\begin{tabularx}{\textwidth}{@{}>{\raggedright\arraybackslash}p{3.6cm}>{\raggedright\arraybackslash}p{2.4cm}>{\raggedright\arraybackslash}X@{}}
\toprule
\textbf{Reader} & \textbf{Developer} & \textbf{Training data} \\
\midrule
\multicolumn{3}{@{}l}{\textbf{Chest radiography, end to end}} \\
TorchXRayVision DenseNet-121, combination & TorchXRayVision & NIH ChestX-ray14 (with the labels of the NIH, of Majkowska et al., and of the RSNA), PadChest, CheXpert, MIMIC-CXR, and Open-I \\
TorchXRayVision DenseNet-121, two models & TorchXRayVision & NIH ChestX-ray14 \\
TorchXRayVision DenseNet-121 & TorchXRayVision & PadChest \\
TorchXRayVision DenseNet-121 & TorchXRayVision & CheXpert \\
TorchXRayVision DenseNet-121, two models & TorchXRayVision & MIMIC-CXR, with two label sets \\
TorchXRayVision ResNet-50 & TorchXRayVision & PadChest, NIH ChestX-ray14, and VinDr-CXR \\
CheXzero, 10 checkpoints and their ensemble & Rajpurkar Lab & MIMIC-CXR \\
\midrule
\multicolumn{3}{@{}l}{\textbf{Chest radiography, heads on frozen encoders}} \\
RAD-DINO & Microsoft & MIMIC-CXR, CheXpert, NIH ChestX-ray14, PadChest, and BRAX \\
BiomedCLIP & Microsoft & PMC-15M \\
BioViL-T & Microsoft & MIMIC-CXR \\
MedSigLIP & Google & MIMIC-CXR, Slake-VQA, PAD-UFES-20, SCIN, TCGA, CAMELYON, PMC-OA, and Mendeley Digital Knee X-Ray \\
MedGemma vision encoder & Google & The data of MedSigLIP, NIH ChestX-ray14, and Chest ImaGenome \\
SigLIP 2 ViT-L & Google & WebLI \\
DINOv3 ViT-B and ViT-L & Meta & LVD-1689M \\
DINOv2 ViT-L & Meta & LVD-142M \\
CLIP ViT-L & OpenAI & OpenAI WIT \\
\midrule
\multicolumn{3}{@{}l}{\textbf{Chest radiography, CheXpert leaderboard}} \\
Seven readers of 10 models & Leaderboard teams & CheXpert training set \\
\midrule
\multicolumn{3}{@{}l}{\textbf{Head CT and prostate pathology}} \\
CT-A (two seeds) and CT-D & This study & RSNA 2019 training studies \\
CT-B & This study & Head on DINOv3 ViT-B, fitted on the RSNA 2019 training studies \\
CT-C & This study & Head on CT-FM~\cite{Pai2025CTFM}, fitted on the RSNA 2019 training studies \\
UNI2-h~\cite{Chen2024Uni} and CONCH~\cite{Lu2024Conch} & Mahmood Lab & Heads fitted on the SICAPv2 patches \\
Virchow2~\cite{Zimmermann2024Virchow2} & Paige & Head fitted on the SICAPv2 patches \\
Phikon-v2~\cite{Filiot2024PhikonV2} & Owkin & Head fitted on the SICAPv2 patches \\
\bottomrule
\end{tabularx}
}
\end{table}

\clearpage

\begin{table}[t]
\centering
\caption{Alternative sensitivity-matched thresholds. The candidates of the alternative rule are all finite calibration scores. The candidates of the primary analysis are the scores of reference-positive cases. Both rules attain the target sensitivity on the calibration cases. The columns count the included combinations of a reader and a finding, the changed fold thresholds, the changed calls, and the changed radiologist-level labels. The last two columns report the largest decrease of the bootstrap mean sensitivity and FPR over the included combinations. The 10 heads cross-fitted on VinDr-CXR are not included, since their calibration scores come from their inner heads and are not among the stored operating points. The heads that read $512 \times 512$ pixel images are not included either.}
\label{stab:threshold_candidates}
{\scriptsize
\hyphenpenalty=10000\exhyphenpenalty=10000
\setlength{\tabcolsep}{3pt}
\begin{tabular*}{\textwidth}{@{\extracolsep{\fill}}lrrrrrr@{}}
\toprule
\textbf{Set} & \textbf{Tested} & \begin{tabular}[b]{@{}r@{}}\textbf{Thresholds}\\\textbf{changed}\end{tabular} & \begin{tabular}[b]{@{}r@{}}\textbf{Calls}\\\textbf{changed}\end{tabular} & \begin{tabular}[b]{@{}r@{}}\textbf{Level}\\\textbf{changes}\end{tabular} & \begin{tabular}[b]{@{}r@{}}\textbf{Sensitivity}\\\textbf{decrease}\end{tabular} & \begin{tabular}[b]{@{}r@{}}\textbf{FPR}\\\textbf{decrease}\end{tabular} \\
\midrule
\multicolumn{7}{@{}l}{\textbf{All included combinations of a reader and a finding}} \\
VinDr-CXR & 170 & 752 & 6{,}195 & 0 & 0.040 & 0.048 \\
NIH 1{,}962-image set & 112 & 366 & 688 & 0 & 0.036 & 0.019 \\
NIH 810-image set & 243 & 747 & 1{,}215 & 1 & 0.213 & 0.065 \\
REFLACX & 218 & 819 & 4{,}210 & 23 & 0.692 & 0.979 \\
CheXpert test set & 192 & 436 & 244 & 0 & 0.085 & 0.032 \\
CQ500 & 30 & 77 & 126 & 0 & 0.200 & 0.114 \\
Gleason2019 & 4 & 8 & 3 & 0 & 0.000 & 0.028 \\
\midrule
\multicolumn{7}{@{}l}{\textbf{Combinations with an AUROC of at least 0.750 and at least 30 reference-positive cases}} \\
VinDr-CXR & 102 & 424 & 2{,}656 & 0 & 0.040 & 0.022 \\
NIH 1{,}962-image set & 41 & 72 & 56 & 0 & 0.011 & 0.006 \\
NIH 810-image set & 159 & 408 & 336 & 0 & 0.047 & 0.022 \\
REFLACX & 59 & 124 & 74 & 0 & 0.100 & 0.066 \\
CheXpert test set & 157 & 334 & 164 & 0 & 0.085 & 0.025 \\
CQ500 & 20 & 39 & 28 & 0 & 0.030 & 0.015 \\
Gleason2019 & 4 & 8 & 3 & 0 & 0.000 & 0.028 \\
\bottomrule
\end{tabular*}
}
\end{table}
\clearpage
\endgroup

\end{document}